%% file: main.tex
\RequirePackage{fix-cm}
\documentclass[letterpaper,10pt,conference]{ieeeconf}
\IEEEoverridecommandlockouts
\usepackage{amsmath,amssymb,mathtools}
\usepackage{booktabs,multirow,tabularx}
\usepackage{graphicx}
\newsavebox{\resulttablebox}
\newcommand{\fitwidth}[2][\linewidth]{%
  \sbox{\resulttablebox}{#2}%
  \ifdim\wd\resulttablebox>#1\relax
    \resizebox{#1}{!}{\usebox{\resulttablebox}}%
  \else\usebox{\resulttablebox}\fi}
\usepackage{xcolor}
\usepackage{colortbl}
\makeatletter
\newcommand{\captionof}[1]{\def\@captype{#1}\caption}
\makeatother
\usepackage{comment}
\usepackage{microtype}
\usepackage{xspace}
\makeatletter
\let\NAT@parse\undefined
\makeatother
\usepackage[numbers,sort&compress]{natbib}
\usepackage{hyperref}
\usepackage[capitalize]{cleveref}
\crefname{appendix}{Appendix}{Appendices}
\Crefname{appendix}{Appendix}{Appendices}
\usepackage{tikz}
\usepackage{pgfplots}
\usepackage{balance}
\usepackage{placeins}
\usepackage{pdflscape}
\usetikzlibrary{arrows.meta,positioning,fit,calc,backgrounds}
\pgfplotsset{compat=1.17}

\definecolor{sapblue}{HTML}{176B87}
\definecolor{saporange}{HTML}{E85D04}
\definecolor{sapgreen}{HTML}{2A9D8F}
\definecolor{sapgray}{HTML}{5F6B76}
\definecolor{saplight}{HTML}{EEF3F5}

\newcommand{\methodlong}{\textsc{Spatially Aligned Policy}\xspace}
\newcommand{\method}{\textsc{SAP}\xspace}
\newcommand{\para}[1]{\par\smallskip\noindent\textbf{#1}\xspace}
\newcommand{\tcp}{\mathrm{EEF}}
\newcommand{\se}{\mathrm{SE}(3)}

\hypersetup{
    colorlinks=true,
    linkcolor=sapblue,
    citecolor=sapblue,
    urlcolor=sapblue,
}

\title{\LARGE\bfseries Action-Free Spatial Supervision Boosts Hand-Eye Generalization}
\author{Yingrui Huang$^{*}$, Jiaguo Tian$^{*}$, Junkai Yang, Bingyi Kang, Minghuan Liu$^{*\dagger}$\\ Shanghai Innovation Institute\\ {\small $^{*}$Equal contribution \quad $^{\dagger}$Corresponding author}}

\begin{document}
\bstctlcite{IEEErefcontrol}
\makeatletter
\g@addto@macro\@maketitle{%
  \vspace{-6pt}%
  \begin{center}%
    \includegraphics[width=\textwidth]{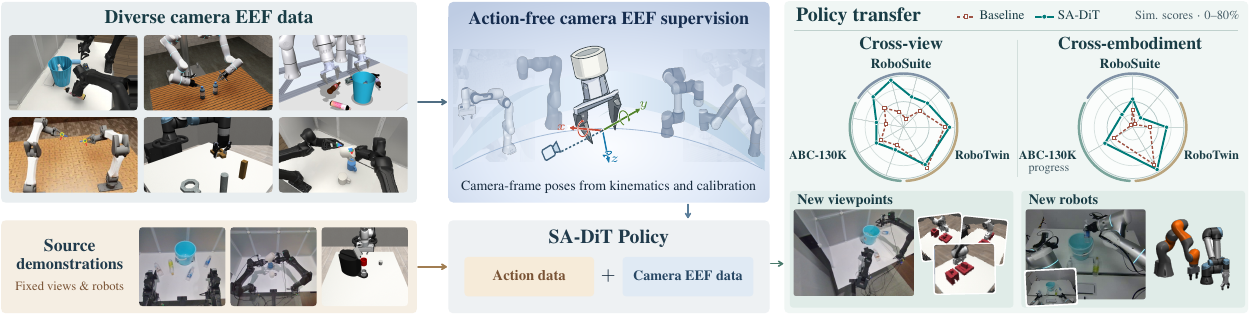}%
    \vspace{-5pt}%
    \captionof{figure}{\textbf{Action-free camera-frame end-effector (camera EEF) supervision enables transfer across views and embodiments.} Source demonstrations provide action labels. Rendering across views, embodiments and scenes supplies camera EEF supervision from robot kinematics and camera calibration. Each radar spoke shows success on one simulated task (mean progress for ABC-130K cross-embodiment transfer).}%
    \label{fig:teaser}%
  \end{center}%
  \vspace{-8pt}%
}
\makeatother
\maketitle
\setcounter{figure}{1}
\thispagestyle{empty}
\pagestyle{empty}

\begin{abstract}
Visuomotor policies learn to predict robot actions from visual observations, but the spatial correspondence between the observed scene and end-effector actions is often left implicit by behavior cloning. We present Spatially Aligned Policy (SAP), which explicitly grounds visual representations in the robot's spatial configuration through action-free camera-frame end-effector (camera EEF) pose supervision. SAP uses a shared visual representation to predict the camera EEF pose and condition an action expert that predicts action chunks from visual features and proprioception. Crucially, camera EEF labels can be obtained independently of robot action demonstrations: robot kinematics and camera geometry in high-fidelity simulation provide spatial supervision for rendered images from additional viewpoints and target embodiments. This allows SAP to learn spatially grounded representations beyond the views and embodiments covered by action demonstrations, while requiring only RGB images and proprioception at deployment, without depth perception or camera calibration. Across four RoboSuite tasks, SAP improves held-out-view success by 31\% and target-embodiment success by 15\% compared with visuomotor baselines; on two RoboTwin tasks spanning five embodiments, SAP raises mean novel-embodiment success from 47.3\% to 64.6\% with action demonstrations from Aloha alone. Experiments on three bimanual tasks further demonstrate consistent improvements under viewpoint shifts in simulation and on real robots. SAP also enables transfer from YAM to Flexiv using target-embodiment camera EEF supervision without target-robot action demonstrations, improving 11\% mean task progress compared with the behavior cloning baseline.
\end{abstract}

\section{Introduction}

Visuomotor policies are increasingly trained across tasks, environments, and robot embodiments~\citep{brohan2022rt1,brohan2023rt2,oneill2023openx,kim2024openvla}. Scaling these policies remains constrained by the cost of collecting robot demonstrations, which often involves robot execution, human supervision, and repeated scene resets. This raises a complementary question: \emph{what action-relevant knowledge can be learned from observations without paired action labels?} We focus on the spatial correspondence between visual observations and end-effector actions.

We consider action chunks expressed relative to the current end-effector frame (\cref{eq:relative-chunk}). This representation reduces dependence on robot-specific joint parameterizations, but learning these actions from images still requires relating the observed scene to the end-effector's spatial configuration. Standard behavior cloning supervises action prediction while leaving this correspondence implicit. With a fixed camera and robot, a policy may exploit recurring visual correlations without explicitly learning their geometric relationship. Such correlations can become unreliable when the camera viewpoint or robot morphology changes, motivating visual representations with explicit geometric supervision (\cref{fig:tcp-bridge}).

\methodlong (\method) is a visuomotor policy whose auxiliary pose head and action expert share the visual representation $z_t$. For each arm, the pose head predicts the \emph{camera-frame end-effector pose} (hereafter abbreviated as \emph{camera EEF}), defined as the 6-DoF pose of the gripper's fingertip reference frame expressed in the observing camera's coordinate system, while the action expert combines $z_t$ with proprioception to predict an action chunk:
\begin{equation}
z_t = f_\theta(I_t),\quad
\hat{y}^{\mathrm{cam}}_{\tcp,t} = g_\phi(z_t),\quad
\hat{A}_t = \pi_\psi(z_t, s_t).
\label{eq:spatial-bridge}
\end{equation}
Here $I_t$ denotes the RGB observations and $s_t$ the proprioceptive state. Concretely, each arm's camera EEF target $y^{\mathrm{cam}}_{\tcp,t}=(\mathbf{u},\mathbf{p},\mathbf{r},v)\in\mathbb{R}^{12}$ consists of its 3D position $\mathbf{p}\in\mathbb{R}^3$ and continuous 6D rotation~\citep{zhou2019rotation6d} $\mathbf{r}\in\mathbb{R}^6$ in the camera frame, its normalized 2D image projection $\mathbf{u}\in[0,1]^2$, and a binary in-frame visibility flag $v\in\{0,1\}$ (predicted per arm for single-arm and bimanual robots alike).

We compute camera EEF labels from robot kinematics and camera geometry from high-fidelity simulation rendering. For cross-view training, we render the same robot state from additional cameras to obtain camera EEF labels beyond the views with action demonstrations. For cross-embodiment transfer, rendered images supply camera EEF labels for the target embodiments, while all action demonstrations come from the source embodiment. Both data streams are illustrated in \cref{fig:data-overview}. At deployment, \method takes only RGB images and proprioception, \emph{without depth perception or camera calibration}.

On four RoboSuite tasks, \method raises held-out-view success from 30\% to 61\% and target-embodiment success from 12.3\% to 27.3\%. For cross-embodiment transfer, we evaluate across RoboSuite, RoboTwin~\citep{chen2025robotwin2}, and YAM-to-Flexiv on ABC-130K: on two RoboTwin tasks with action demonstrations confined to Aloha, \method increases mean novel-embodiment success across four target robots from 47.3\% to 64.6\%. On three bimanual ABC-130K tasks, \method also improves held-out-view success over the baseline in both simulation and the real world, and transfers from YAM to real dual-arm Flexiv without Flexiv action demonstrations, reaching 45\% mean progress on \textsc{PutBottleinBin} compared with 34\% for the baseline. \Cref{fig:teaser} illustrates both forms of transfer on hardware.

Our main contributions are:
\begin{itemize}
\item We use camera EEF poses as a training signal for visual features, so rendered images can supervise the policy across views and embodiments without paired action labels.
\item We design a spatial trunk that fuses external and wrist-camera features. Its tokens support camera EEF prediction during training and condition a flow-matching action expert that predicts end-effector commands.
\item We demonstrate cross-view and cross-embodiment transfer in simulation and on hardware with action supervision confined to the training views or the source embodiment, respectively. On two RoboSuite tasks, \method uses half as many action demonstrations as a matched control trained without camera EEF supervision and achieves higher success on held-out views.
\end{itemize}

\section{Related Work}

\para{Generalist robot policies and VLAs.}
Diffusion Policy~\citep{chi2023diffusion} and ACT~\citep{zhao2023act} established generative and action-chunking policies for visuomotor and bimanual control, while RT-1~\citep{brohan2022rt1}, RT-2~\citep{brohan2023rt2}, Octo~\citep{octo2024}, OpenVLA~\citep{kim2024openvla}, $\pi_0$~\citep{black2024pi0}, $\pi_{0.5}$~\citep{intelligence2025pi05visionlanguageactionmodelopenworld}, RDT-1B~\citep{liu2025rdt1b}, GR00T N1~\citep{bjorck2025gr00tn1}, and MolmoAct2~\citep{fang2026molmoact2} scale vision-language or diffusion-transformer backbones for generalist manipulation. Open X-Embodiment~\citep{oneill2023openx}, CrossFormer~\citep{doshi2024crossformer}, and HPT~\citep{wang2024hpt} further pool heterogeneous robot datasets into shared policies. While these systems highlight the value of scaling models and datasets, they still learn low-level spatial grounding primarily from action-labeled trajectories. In contrast, we examine whether the bridge between image observations and action coordinates can be learned from camera views and embodiments that carry pose labels without action demonstrations.

\para{3D representations and spatial VLAs for manipulation.}
PerAct~\citep{shridhar2022peract}, Act3D~\citep{gervet2023act3d}, RVT~\citep{goyal2023rvt}, and RVT-2~\citep{rvt2} lift RGB-D observations into 3D voxel grids, feature fields, or virtual multi-view projections for 6-DoF keypose prediction. 3D Diffuser Actor~\citep{ke2024diffuseractor}, DP3~\citep{ze2024dp3}, Equivariant Diffusion Policy~\citep{wang2024equivariant}, ReKep~\citep{huang2024rekep}, PPI~\citep{yang2025ppi}, and ManiGaussian~\citep{lu2024manigaussian} condition policies on explicit 3D scene features, keypoints, equivariant geometry, or dynamic Gaussian splats, while Render and Diffuse~\citep{vosylius2024render} aligns image and action spaces via iterative virtual rendering during diffusion. Recent 3D-aware VLAs---SpatialVLA~\citep{qu2025spatialvla}, BridgeVLA~\citep{li2025bridgevla}, and PointVLA~\citep{li2025pointvla}---likewise inject 3D positional encodings, multi-view projections, or point-cloud adapters into VLA backbones. Rather than requiring explicit 3D inputs or test-time rendering, \method uses camera EEF pose solely as an auxiliary training target and operates on RGB images at test time.

\para{Viewpoint robustness and cross-embodiment transfer.}
One line of work bridges viewpoint and embodiment gaps through image-space visual translation or augmentation. Mirage~\citep{chen2024mirage} and Shadow~\citep{lepert2024shadow} mask or cross-paint target robots into source-robot appearance at test time, whereas RoVi-Aug~\citep{chen2024roviaug} uses generative diffusion models offline to augment robot morphologies and camera viewpoints. While effective when appearance translation is accurate, these approaches either incur test-time visual translation overhead or rely on generative edits that can distort fine contact geometry.

\para{Camera-frame actions and calibration-free viewpoint transfer.}
A closely related geometric line expresses policy actions directly in the camera coordinate frame---or conditions execution on camera geometry---to align observations with control across novel viewpoints. OC-VLA~\citep{zhang2026ocvla} and OC-VLA++~\citep{zhang2026ocvlapp} transform end-effector action targets into the camera frame via extrinsic calibration matrices (with OC-VLA++ adding cross-view action-equivariance consistency), Xie et al.~\citep{xie2025unify} unify heterogeneous robot actions in the camera frame through offline single-mark hand-eye calibration, OVOA-VLA~\citep{liu2026ovoa} trains view-specific camera-frame action experts alongside a base-frame expert, and Jiang et al.~\citep{jiang2026camera} condition visuomotor policies on per-pixel Pl\"ucker ray embeddings computed from calibrated camera intrinsics and extrinsics. However, predicting camera-frame actions or conditioning directly on camera rays carries a fundamental deployment bottleneck: operating on any novel viewpoint requires accurate camera-to-robot extrinsic (hand-eye) calibration to map predicted camera-space commands back into the robot's execution frame (or to construct ray embeddings). Performing and maintaining hand-eye calibration whenever a camera is moved or re-mounted is tedious in practice, and any residual calibration error propagates directly into end-effector execution error. To mitigate manual recalibration, UCAG-P~\citep{xu2026ucagp} predicts future camera-frame 3D anchor motion paired with a geometry-conditioned translator, OASIS~\citep{chen2026oasis} aligns features via camera-frame $\se$ trajectory prediction with metric depth, and CamVLA~\citep{li2026camvla} jointly predicts camera-centric actions and hand-eye transforms; nevertheless, closed-loop execution remains coupled to test-time depth or estimated camera-to-robot transforms. By contrast, \method keeps body-frame relative end-effector motion as its action space and restricts 3D camera EEF poses strictly to an auxiliary \emph{training-time} supervision signal on action-free views and embodiments (with the pose heads discarded at inference). As a result, \method deploys on arbitrary novel viewpoints from RGB images and proprioception alone with \emph{zero camera calibration} (neither extrinsics nor intrinsics) and zero depth, eliminating both calibration overhead and calibration-error propagation.

\para{Action-free supervision, visual priors, and synthetic geometry.}
Pretrained visual encoders such as DINOv2~\citep{oquab2023dinov2}, R3M~\citep{nair2022r3m}, MPI~\citep{zeng2024mpi}, and MIR~\citep{zhou2021mir} provide transferable visual features, while action-free video and point-track methods---MimicPlay~\citep{wang2023mimicplay}, ATM~\citep{wen2024atm}, Track2Act~\citep{bharadhwaj2024track2act}, and Im2Flow2Act~\citep{xu2024im2flow2act}---extract motion priors from human or cross-domain videos. EgoMimic~\citep{kareer2025egomimic} collects human demonstrations with egocentric cameras and jointly trains a policy on human hand and robot trajectories. In parallel, FoundationPose~\citep{wen2024foundationpose}, FoundationStereo~\citep{wen2025foundationstereo}, and Manipulation as in Simulation~\citep{liu2025manipulation} show that synthetic geometry transfers well to real perception.

\para{Robot data and real-to-sim digital twins.}
RoboMimic~\citep{mandlekar2021robomimic}, DROID~\citep{khazatsky2024droid}, and ABC-130K~\citep{abc2026} standardize large-scale imitation datasets, while UMI~\citep{chi2024universal} decouples data collection from the robot via a relative trajectory interface, and RialTo~\citep{torne2024rialto} leverages lightweight real-to-sim digital twins for robust real-world manipulation. Complementary to scaling action collection, we reserve demonstrations for control and use simulators and digital twins to supply cheaper action-free spatial labels.

\section{Method}

\begin{figure*}[t]
    \centering
    \includegraphics[width=\textwidth]{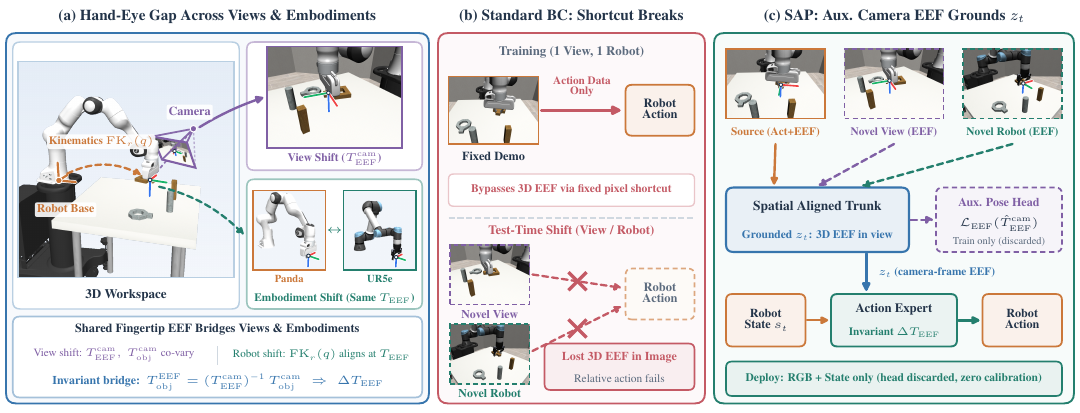}
    \caption{\textbf{Why auxiliary camera EEF prediction enables hand-eye generalization.} \textbf{(a)} Visual observations locate objects in the camera frame ($T^{\mathrm{cam}}_{\mathrm{obj}}$), while different robot embodiments (with distinct kinematics $\mathrm{FK}_r(q)$ and gripper morphologies) align at a shared closed-fingertip frame where relative commands $\Delta T_{\tcp}$ act; resolving the fingertip camera EEF pose $T^{\mathrm{cam}}_{\tcp}$ yields the view- and embodiment-invariant bridge $T^{\tcp}_{\mathrm{obj}} = (T^{\mathrm{cam}}_{\tcp})^{-1}\,T^{\mathrm{cam}}_{\mathrm{obj}}$. \textbf{(b)} Trained on one camera and robot, standard behavior cloning bypasses 3D gripper localization via a fixed pixel shortcut that breaks when the camera pose or robot morphology changes. \textbf{(c)} \method adds a training-only auxiliary pose head ($\mathcal{L}_{\tcp}$) supervised on action-free cross-view and cross-robot renders, grounding both gripper and scene in shared tokens $z_t$ so the source-trained action expert transfers at deployment with the pose head discarded and zero calibration.}
    \label{fig:tcp-bridge}
\end{figure*}

\subsection{Problem Formulation}

Given a single-step observation $o_t$ ($h=1$) consisting of synchronized external and wrist RGB images and proprioception $s_t$, the policy predicts an $H$-step action chunk $A_{t:t+H-1} = \{a_t,\ldots,a_{t+H-1}\}$. For a robot with controlled end effectors $\mathcal{E}$ ($|\mathcal{E}|=1$ single-arm, $|\mathcal{E}|=2$ bimanual), each step collects per-arm actions $a_t = (a_t^e)_{e\in\mathcal{E}}$ with $a_t^{e} = [\Delta \mathbf{p}_t^{e}, \mathbf{r}_t^{e}, g_t^{e}] \in \mathbb{R}^{10}$, where $\Delta \mathbf{p}_t^{e}\in\mathbb{R}^{3}$ is relative translation, $\mathbf{r}_t^{e}\in\mathbb{R}^{6}$ is 6D relative rotation~\citep{zhou2019rotation6d}, and $g_t^{e}\in\mathbb{R}$ is the gripper command. All $H$ actions in a chunk are expressed relative to the end-effector pose $(\mathbf{p}^e_t, R^e_t)$ observed at time $t$: for $k=0,\ldots,H-1$,
\begin{equation}
    \begin{aligned}
        \Delta\mathbf{p}^{e}_{t+k} &= (R^{e}_{t})^{\top}\big(\mathbf{p}^{e,\mathrm{cmd}}_{t+k}-\mathbf{p}^{e}_{t}\big), \\
        \Delta R^{e}_{t+k} &= (R^{e}_{t})^{\top} R^{e,\mathrm{cmd}}_{t+k},
    \end{aligned}
    \label{eq:relative-chunk}
\end{equation}
where $\mathrm{cmd}$ marks the commanded pose at step $t+k$ and $\mathbf{r}$ encodes $\Delta R$ in 6D. Keeping the reference frame fixed at observation time $t$ avoids cumulative step-to-step error; at rollout time, each predicted action is mapped back to an absolute controller target independently per end effector.

Given $o_t$, we also predict each end effector's current camera EEF pose ($k=0$) and, when available, its future pose ($k=H$) in the observation camera frame. Letting $\mathcal{C}_{\mathrm{vis}}$ be the input cameras and $\mathcal{C}_{\mathrm{sup}}\subseteq\mathcal{C}_{\mathrm{vis}}$ the supervised subset, the camera EEF target for $c\in\mathcal{C}_{\mathrm{sup}}$, $e\in\mathcal{E}$, and $k\in\{0,H\}$ is
\begin{equation}
y_{\tcp,t+k}^{c,e}
=\bigl(\mathbf{u},\mathbf{p},\mathbf{r},v\bigr),
\label{eq:tcp-target}
\end{equation}
omitting indices on the right-hand side, where $\mathbf{u}\in[0,1]^2$ is the normalized image location, $\mathbf{p}\in\mathbb{R}^3$ the camera-frame position, $\mathbf{r}\in\mathbb{R}^6$ the 6D camera-frame orientation, and $v\in\{0,1\}$ an in-frame visibility flag.

\subsection{Camera EEF Labels}

Let $T^w_{c,t}$ be the world-frame pose of camera $c$ at observation time $t$. Forward kinematics gives the world-frame EEF pose $T^w_{\tcp,t+k}$. The corresponding camera-frame pose is
\begin{equation}
    T^c_{\tcp,t+k}=(T^w_{c,t})^{-1}\,T^w_{\tcp,t+k}.
    \label{eq:camera-frame-tcp}
\end{equation}
Its translation and rotation define $(\mathbf{p},\mathbf{r})$ in \cref{eq:tcp-target}, and projecting $\mathbf{p}$ with camera intrinsics $K_c$ gives $\mathbf{u}$ and $v$. A single robot state suffices for the current label, while the future label additionally uses the state at $t+H$.

\para{Why predicting camera EEF helps generalization.}
Predicting an EEF-relative action $\Delta T_{\tcp}$ (\cref{eq:relative-chunk}) toward a visually observed target requires knowing the object's pose relative to the gripper,
\begin{equation}
    T^{\tcp}_{\mathrm{obj}} = \bigl(T^c_{\tcp}\bigr)^{-1}\,T^c_{\mathrm{obj}}.
    \label{eq:hand-eye-bridge}
\end{equation}
Because $I_c$ observes the scene in camera $c$'s frame while each robot's kinematics $\mathrm{FK}_r(q)$ maps joint state to a shared closed-fingertip frame, bridging pixels to relative motion across views and embodiments requires resolving the fingertip pose $T^c_{\tcp}$ (\cref{fig:tcp-bridge}a). When demonstrations come from a single camera and robot, standard behavior cloning can bypass visual 3D gripper localization by memorizing a fixed mapping from raw pixels and $s_t$ to actions; changing the camera extrinsics $T^w_{c,t}$ or robot appearance breaks that shortcut (\cref{fig:tcp-bridge}b). Supervising an auxiliary pose head to predict $y^c_{\tcp}$ across action-free views and target robots forces the shared visual tokens $z_t$ to locate the 3D end effector in the same camera frame as the scene (\cref{fig:tcp-bridge}c). Because $(T^c_{\tcp})^{-1} T^c_{\mathrm{obj}}$ is invariant to camera pose and aligned at closed fingertips across embodiments, the relative-action readout learned by the action expert on source demonstrations transfers directly at test time---even after the auxiliary head is discarded and without camera calibration. Camera parameters are used only offline to generate training labels, and the same construction applies to simulators and real-to-sim digital twins (\cref{fig:data-overview}; rendered example in \cref{fig:render-example} in \cref{app:abc-tcp-data}) without task rollouts or action labels.

\subsection{Architecture}
\label{sec:architecture}

\begin{figure*}[t]
    \centering
    \includegraphics[width=\textwidth]{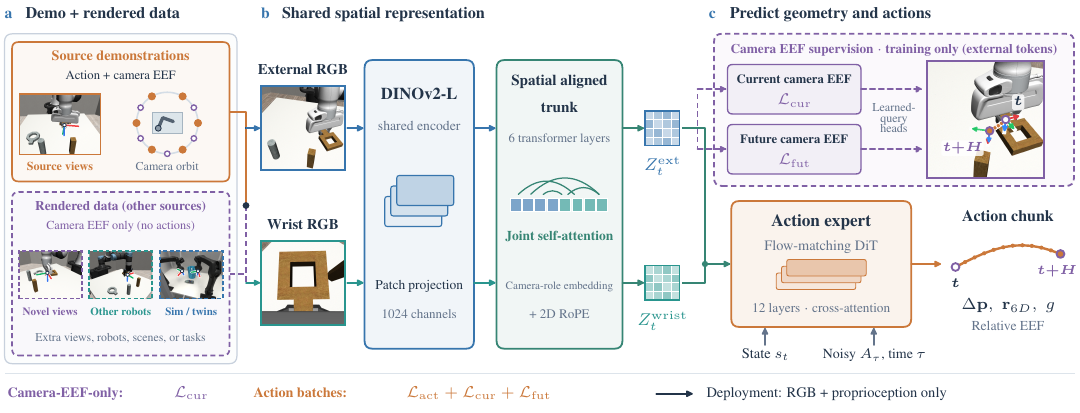}
    \caption{\textbf{SA-DiT architecture with multi-source training data.} \textbf{(a)} Alongside source demonstrations (orange, providing actions and current/future camera EEF labels), SA-DiT ingests action-free rendered camera EEF data from other sources (purple), including novel views, other robots, and digital-twin scenes. \textbf{(b)} A shared DINOv2-L encoder extracts features from synchronized external and wrist RGB images, which the spatial trunk fuses. \textbf{(c)} During training, auxiliary heads predict both camera EEF poses from external-view tokens (inset shows the camera EEF trajectory over one chunk), while the flow-matching action expert predicts relative end-effector action chunks from both views' tokens and proprioception.}
    \label{fig:architecture}
\end{figure*}

We implement \method as a unified architecture, \textbf{SA-DiT} (\cref{fig:architecture}), pairing a shared spatial trunk with a flow-matching Diffusion Transformer (DiT)~\citep{peebles2023dit,lipman2023flow} action expert for both cross-view and cross-embodiment tasks. Full architectural details are provided in \cref{app:implementation}.

\para{Visual encoder and joint spatial trunk.}
Synchronized external and wrist RGB images are encoded by a shared DINOv2-L/14~\citep{oquab2023dinov2} backbone into multi-layer patch grids, projected, and fused through a shared spatial transformer with 2D RoPE~\citep{su2024roformer} and camera-role embeddings:
\begin{equation}
 (Z_t^{\mathrm{ext}},Z_t^{\mathrm{wrist}})=f_{\mathrm{joint}}(P F_t^{\mathrm{ext}},P F_t^{\mathrm{wrist}}),
\end{equation}
where $F$ denotes backbone patch features and $P$ is a pointwise projection. Camera-role embeddings distinguish external from wrist streams without encoding camera azimuth or calibration, while joint self-attention allows wrist observations to inform external-view camera EEF estimation. The backbone is frozen on RoboSuite and fine-tuned on ABC-130K (\cref{sec:implementation}).

\para{Auxiliary camera EEF heads.}
During training only, two learned-query pooling heads decode the current ($k=0$) and future ($k=H$) camera EEF targets in \cref{eq:tcp-target} from the trunk token grids of supervised views $\mathcal{C}_{\mathrm{sup}}$ (external view by default, or both external and wrist views when wrist supervision is enabled). These heads supervise the shared visual tokens via auxiliary losses rather than passing explicit pose predictions to the action expert.

\para{Flow-matching action expert.}
A conditional DiT predicts the $H$-step relative action chunk by cross-attending to both camera-token grids $(Z_t^{\mathrm{ext}}, Z_t^{\mathrm{wrist}})$ and the current proprioceptive state $s_t$. Given a clean action chunk $A$ and Gaussian noise $\epsilon$, we train with linear-path flow matching,
\begin{equation}
    A_{\tau}=(1-\tau)A+\tau\epsilon,
    \qquad v^*=\epsilon-A,
\end{equation}
minimizing $\|v_\theta(A_\tau,\tau,o)-v^*\|_2^2$, and integrate the learned velocity field at inference.

\para{Bimanual extension.}
For bimanual tasks, the trunk jointly encodes one external view and two wrist views; the auxiliary heads predict both arms' camera EEF poses (supervised in the external view for cross-view experiments), and the action expert outputs a 20-dimensional action (10 dimensions per arm).

\subsection{Decoupled Spatial and Action Data}

\begin{figure*}[t]
    \centering
    \includegraphics[width=\textwidth]{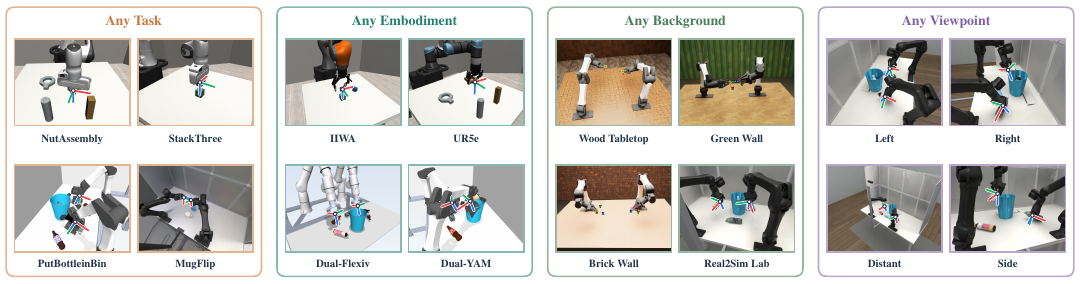}
    \caption{\textbf{Diverse action-free camera EEF data sources.} Because spatial supervision relies only on 3D camera EEF poses $(I_c, y^c_{\tcp})$ via \cref{eq:camera-frame-tcp} without paired action demonstrations, supervision data can be generated flexibly across any task, robot embodiment, background or digital-twin scene, and camera viewpoint (generation details in \cref{app:abc-tcp-data,app:ce-rs-grippers}).}
    \label{fig:data-overview}
\end{figure*}

We train SA-DiT with action-labeled demonstrations and a separate stream of images with camera EEF labels (\cref{fig:data-overview}). For cross-view generalization, the camera-EEF-only stream covers viewpoints beyond those with action demonstrations. For cross-embodiment transfer, it includes target robots, while all action demonstrations come from the source robot.

For a batch with valid camera EEF labels, the pose loss is
\begin{equation}
\begin{split}
    \mathcal{L}_{\tcp}={}&\lambda_{\mathrm{uv}}\|\hat{\mathbf{u}}-\mathbf{u}\|_1
    +\lambda_{p}\|\hat{\mathbf{p}}-\mathbf{p}\|_1\\
    &+\lambda_{r}\|\hat{\mathbf{r}}^{\mathrm{6D}}-\mathbf{r}^{\mathrm{6D}}\|_1
    +\lambda_v\,\mathrm{BCE}(\hat v,v).
\end{split}
\end{equation}
Let $B_a$ denote an action-labeled batch and $B_s$ a camera-EEF-only batch. Both settings use the joint objective
\begin{equation}
\begin{split}
 \mathcal{L}={}&\mathcal{L}_{\mathrm{action}}(B_a)\\
 &+\sum_{q\in\{\mathrm{cur},\mathrm{fut}\}}\lambda_q
 \sum_{B\in\{B_a,B_s\}}\mathcal{L}_{\tcp}^{q}(B).
\end{split}
\label{eq:primary-objective}
\end{equation}
Each $\mathcal{L}_{\tcp}^{q}(B)$ uses the available targets at time $t$ (current) or $t+H$ (future) for cameras in $\mathcal{C}_{\mathrm{sup}}$. A batch with no labels for a given term contributes zero to that term. The default weights are $(\lambda_{\mathrm{cur}},\lambda_{\mathrm{fut}})=(0.1,0.1)$ (\cref{sec:ablation-study,sec:ce-ablations}).

\subsection{Privileged Spatial Supervision and RGB Deployment}

Camera EEF labels can be obtained from simulator state, kinematic replay, calibrated rendering, or an offline perception pipeline. We use camera geometry only to generate training labels. At deployment, the policy uses only RGB images and proprioception.

\section{Experiments}
\raggedbottom
\label{sec:experiments}

Can camera EEF supervision improve control beyond the views and embodiments covered by action demonstrations? We study two settings.
\begin{enumerate}
    \item \textbf{Cross-view generalization.} Action demonstrations cover selected training views. We call views without action demonstrations \emph{held-out views}. Rendered images can still provide current camera EEF labels there.
    \item \textbf{Cross-embodiment transfer.} Action demonstrations come from a single source embodiment, while rendered images provide camera EEF labels for the target embodiments. We evaluate cross-embodiment transfer across RoboSuite~\citep{zhu2020robosuite} and RoboTwin~\citep{chen2025robotwin2} in simulation, as well as YAM-to-Flexiv on ABC-130K~\citep{abc2026} in both simulation and the real world.
\end{enumerate}

\subsection{Cross-View Generalization}
\label{sec:cross-view}

\subsubsection{Setup}
\label{sec:tasks-data}
\begin{figure*}[t]
    \centering
    \includegraphics[width=\textwidth]{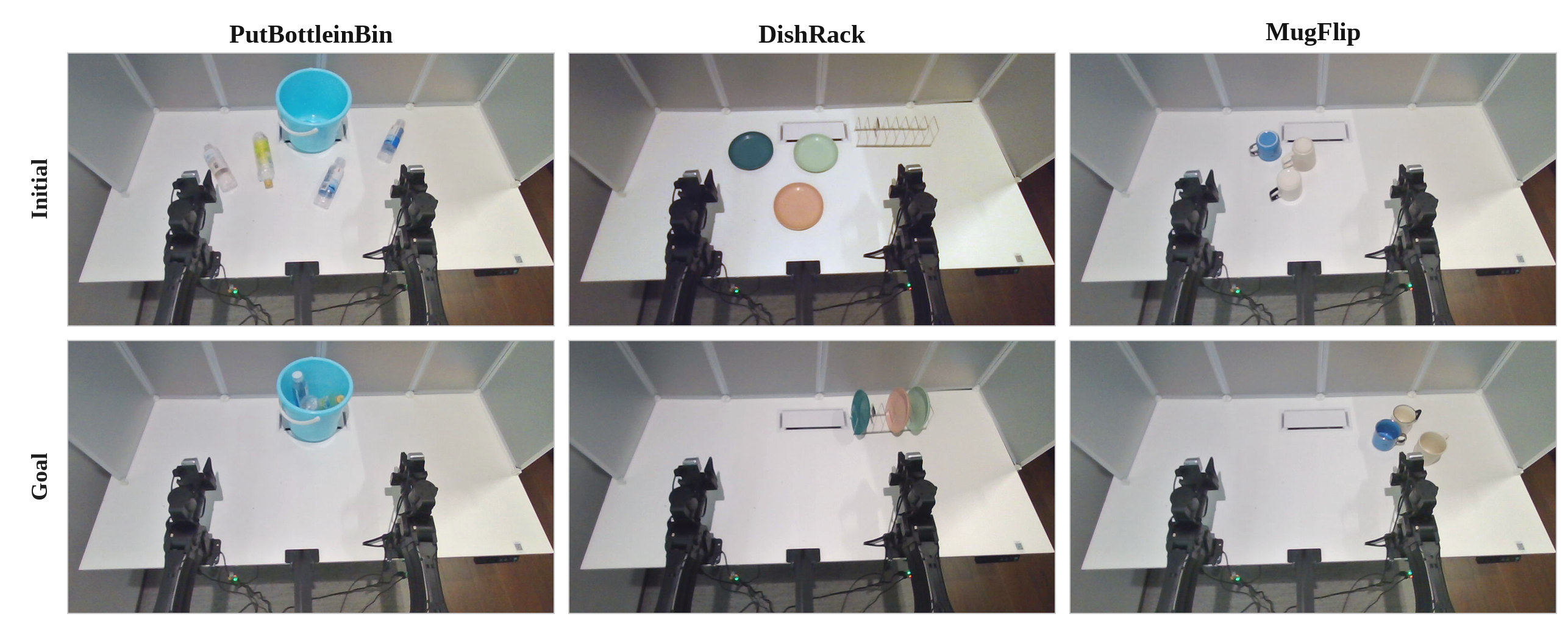}
    \caption{\textbf{Bimanual tasks in the real world.} The overhead views show each task's initial state in the top row and its goal state in the bottom row.}
    \label{fig:abc-tasks-overview}
\end{figure*}

We evaluate four single-arm RoboSuite~\citep{zhu2020robosuite} tasks: \textsc{Coffee}, \textsc{StackThree}, \textsc{Kitchen}, and \textsc{ThreePiece}, with about 200 demonstrations each for the first two and 1000 each for the latter two. Each trajectory is rendered from 21 external cameras spanning $[-150^\circ,150^\circ]$ in $15^\circ$ yaw increments, each paired with a synchronized wrist view. \Cref{fig:abc-tasks-overview} shows the three bimanual tasks from ABC-130K~\citep{abc2026}. Each uses one top camera and two wrist cameras. \textsc{PutBottleinBin} places scattered plastic bottles into a bin, \textsc{DishRack} loads flat plates upright into a dish rack, and \textsc{MugFlip} flips upside-down mugs right-side up on the table. Policies receive one frame of RGB from each input camera and current proprioception; RoboSuite uses only one external camera at a time.

\para{ABC-130K data.}
For each task, we train SA-DiT on real and simulated ABC-130K demonstrations from one top-camera pose, with action-free MuJoCo~\citep{todorov2012mujoco} renderings supplying current camera EEF supervision at additional views including the simulation test offsets. For real-robot evaluation, we deploy the ABC-130K policies directly on \textsc{PutBottleinBin} and \textsc{DishRack}. For \textsc{MugFlip}, we fine-tune each policy on 100 teleoperated demonstrations from our robot, with additional digital-twin camera EEF supervision for SA-DiT. \Cref{app:abc-tcp-data} describes how we generate the camera EEF labels.

\begin{figure*}[t]
    \centering
    \includegraphics[width=0.86\textwidth]{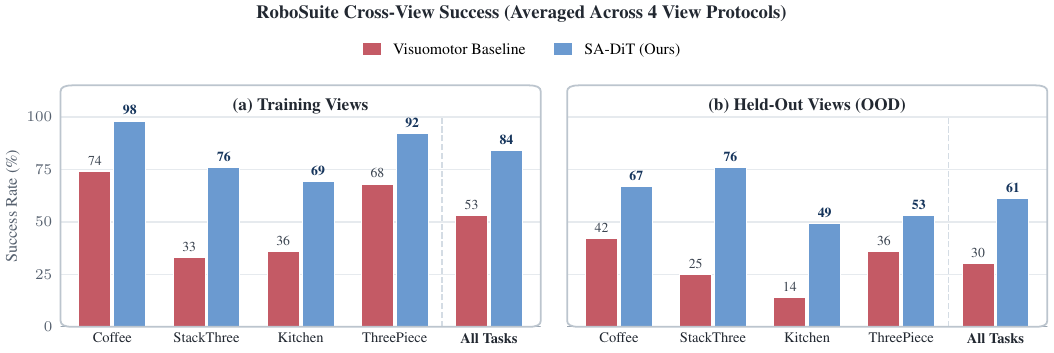}
    \caption{\textbf{SA-DiT raises mean held-out success on RoboSuite from 30\% to 61\%.} Success rates on (a) training views and (b) held-out views are averaged equally across the four view protocols. \Cref{tab:robosuite-summary} gives the full results.}
    \label{fig:bar-robosuite-cv}
\end{figure*}

\para{Action-view protocols.}
Each cross-view training step draws one action batch and one camera-EEF-only batch. On RoboSuite, \cref{tab:view-protocols} lists the training views for each protocol. These views provide action and future camera EEF labels. Unless otherwise specified, all 21 views provide current camera EEF labels.

\begin{table}[t]
\centering\small
\caption{Training and held-out views on the 21-camera RoboSuite ring.}
\label{tab:view-protocols}
\begin{tabular}{lccl}
\toprule Protocol & Train & OOD & Training-view yaw \\
\midrule
Step30-Full & 11 & 10 & every $30^\circ$ \\
Step60-Full & 6 & 15 & every $60^\circ$ \\
Step15-R60 & 9 & 12 & $[-60,60]$ every $15^\circ$ \\
Step15-R120 & 17 & 4 & $[-120,120]$ every $15^\circ$ \\
\bottomrule\end{tabular}
\end{table}

\para{Baselines.}
The \emph{visuomotor baseline} concatenates DINOv2-L tokens from all input cameras and feeds them directly to the same action expert as SA-DiT, together with proprioception. It trains on actions alone. SA-DiT without camera EEF supervision serves as our \emph{matched control}. It disables both camera EEF losses while retaining the full architecture, inputs, data, and training budget. The architecture ablations in \cref{app:sparseaz-followup} also include Action-only variants. On ABC-130K, we compare against two ABC-DiT~\citep{abc2026} baselines: (i)~\emph{ABC-DiT 75k (single-task)}, using the officially released 75k single-task checkpoint for \textsc{PutBottleinBin} and policies trained from scratch for 75k steps following the official single-task recipe on the same per-task real and simulated splits for \textsc{DishRack} and \textsc{MugFlip}; and (ii)~the official multi-task \emph{ABC-DiT 200k} checkpoint. We also compare against $\pi_{0.5}$~\citep{intelligence2025pi05visionlanguageactionmodelopenworld} and MolmoAct2~\citep{fang2026molmoact2}, each fine-tuned for 30k steps on the same task-specific ABC-130K action demonstrations.

\para{Implementation and evaluation.}
\label{sec:implementation}
We freeze DINOv2 on RoboSuite and fine-tune it on ABC-130K, as detailed in \cref{app:implementation}. Each condition uses one training seed, and error bars reflect rollout variation. We run 50 episodes per camera for each of three rollout seeds on RoboSuite. On ABC-130K, cross-view evaluation uses 100 episodes per camera pose in simulation and 20 on hardware.

\para{Evaluation metrics.}
Success rate is the percentage of episodes in which the policy completes the task. On RoboSuite, we report success on the training views, the held-out views, and the full camera ring, weighting tasks and protocols equally. OOD denotes held-out views in the figures and tables. On ABC-130K, the cross-view figures report strict task success. The simulated held-out score averages the four offsets at $\pm15^\circ$ and $\pm30^\circ$. We also report \emph{mean progress}, the average episode score under the official ABC-130K rubric~\citep{abc2026}, expressed as a percentage of the maximum. We use this metric in simulation and on hardware. Full results are in \cref{app:main-tables}.

\subsubsection{RoboSuite}
\label{sec:hist1-results}
Across the four RoboSuite tasks, mean held-out success rises from 30\% with the visuomotor baseline to 61\% with SA-DiT. Both held-out and full-ring success improve under every task--protocol combination. \Cref{fig:bar-robosuite-cv} shows the averages across protocols. The largest view shifts remain difficult under Step15-R60. Even with camera EEF labels across the full ring, success falls at views far from the action demonstrations on Coffee, Kitchen, and ThreePiece. \Cref{fig:hist1-ringmap} shows the per-view results.

\begin{figure*}[t]
    \centering
    \includegraphics[width=0.94\textwidth]{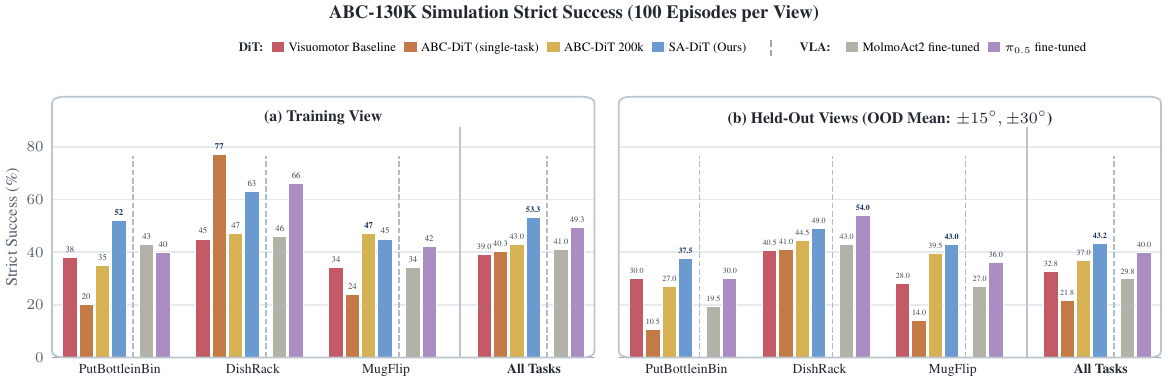}
    \caption{\textbf{Cross-view transfer in ABC-130K simulation.} SA-DiT outperforms all three non-pretrained DiT baselines (the visuomotor baseline, single-task ABC-DiT 75k, and multi-task ABC-DiT 200k) across held-out views and achieves the highest three-task mean strict success on both (a) the training view (53.3\%) and (b) the average across four held-out views (43.2\%). Strict success is measured over 100 episodes per view. \Cref{tab:abc-sim,tab:abc-dit-single} report success and progress by offset.}
    \label{fig:bar-abc-sim}
\end{figure*}

\begin{figure*}[t]
    \centering
    \includegraphics[width=0.83\textwidth]{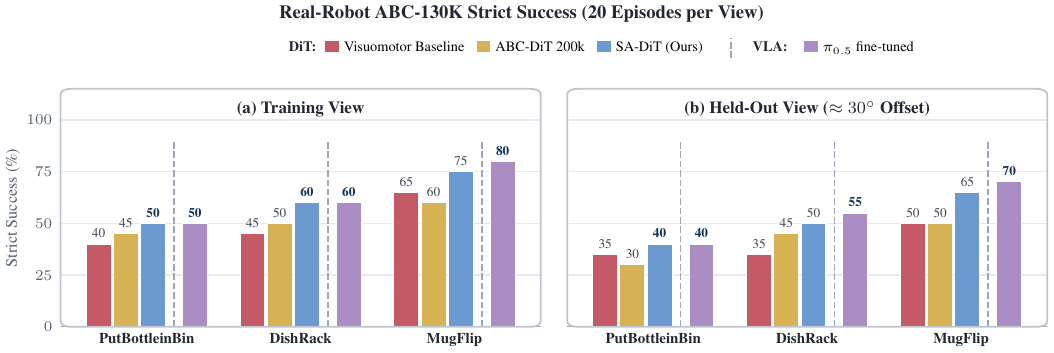}
    \caption{\textbf{Cross-view transfer on the real YAM robot.} SA-DiT exceeds the visuomotor baseline and ABC-DiT 200k in strict success at both (a) the training view and (b) a held-out view offset by about $30^\circ$. Each view uses 20 episodes per task. \Cref{tab:abc-real} reports success and progress.}
    \label{fig:bar-abc-real}
\end{figure*}

\subsubsection{ABC-130K}
\label{sec:abc-results}
Across the three simulated bimanual tasks in \cref{fig:bar-abc-sim}, SA-DiT outperforms all three non-pretrained DiT baselines (the visuomotor baseline, single-task ABC-DiT 75k, and multi-task ABC-DiT 200k) on overall held-out views and achieves the highest three-task mean strict success overall---53.3\% at the training view and 43.2\% averaged across the four held-out views, ahead of fine-tuned $\pi_{0.5}$ (49.3\% / 40.0\%), ABC-DiT 200k (43.0\% / 37.0\%), ABC-DiT 75k single-task (40.3\% / 21.8\%), the visuomotor baseline (39.0\% / 32.8\%), and MolmoAct2 (41.0\% / 29.8\%). While single-task ABC-DiT 75k fits the training distribution strongly on \textsc{DishRack}---leading all models at the training view (77\%) and $\pm15^\circ$ (69\%)---it collapses sharply under the larger $\pm30^\circ$ viewpoint shift across every task (2\% / 13\% / 7\%, averaging only 7.3\% vs.\ 40.0\% for SA-DiT and 33.7\% for multi-task ABC-DiT 200k), illustrating how single-task behavior cloning without spatial supervision overfits the training camera (\cref{tab:abc-sim,tab:abc-dit-single}). Under $\pm30^\circ$, SA-DiT maintains 40.0\% mean strict success versus 36.7\% for $\pi_{0.5}$, 33.7\% for ABC-DiT 200k, 29.7\% for the visuomotor baseline, 23.3\% for MolmoAct2, and 7.3\% for single-task ABC-DiT 75k. Per task, SA-DiT leads all baselines on \textsc{PutBottleinBin} at both training and held-out views and achieves the highest held-out success on \textsc{MugFlip} (43.0\% OOD mean; 41\% at $\pm30^\circ$); on \textsc{DishRack}, single-task ABC-DiT 75k leads at $0^\circ$ and $\pm15^\circ$, whereas fine-tuned $\pi_{0.5}$ leads on the four-view OOD mean (54.0\%) and at $\pm30^\circ$ (50\%), with SA-DiT (49.0\% / 45\%) ahead of ABC-DiT 200k, MolmoAct2, single-task ABC-DiT, and the visuomotor baseline on held-out mean and $\pm30^\circ$.

\para{Real-robot evaluations confirm consistent gains over visuomotor baseline and ABC-DiT 200k under $30^\circ$ shifts.}
On hardware (\cref{fig:bar-abc-real}), SA-DiT achieves higher strict success than the visuomotor baseline and ABC-DiT 200k on all three tasks at both camera poses, raising three-task mean held-out strict success at $\approx 30^\circ$ to 51.7\% (versus 41.7\% for ABC-DiT 200k and 40.0\% for the visuomotor baseline, +10.0--11.7 percentage points). Without large-scale VLA pretraining, SA-DiT matches fine-tuned $\pi_{0.5}$ on \textsc{PutBottleinBin} (50\% training / 40\% held-out) and \textsc{DishRack} training (60\%), trailing $\pi_{0.5}$ by only 1.7--3.3 percentage points in three-task mean (61.7\% vs.\ 63.3\% training; 51.7\% vs.\ 55.0\% held-out). Trained on single-task demonstrations and action-free camera EEF renders alone, SA-DiT (0.59B parameters) also outperforms larger single-task and full-corpus multi-task ABC-DiT baselines ($\approx 2.0$B) and remains competitive with pretrained VLAs; \cref{app:abc-efficiency} analyzes action-data scale and the role of camera diversity in multi-task ABC-130K training.

\begin{figure}[!b]
    \centering
    \includegraphics[width=0.86\columnwidth]{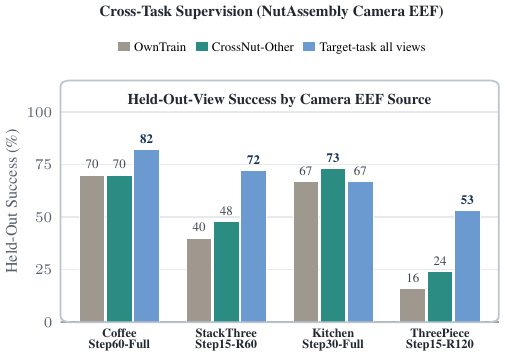}
    \caption{\textbf{Cross-task camera EEF supervision from NutAssembly.} With target-task action data fixed, NutAssembly renders at held-out views improve success on three tasks and match the training-view control on Coffee. Bars show held-out success averaged over three rollout seeds. \Cref{tab:cross-task-compact} includes the training-view and full-ring results.}
    \label{fig:bar-cross-task}
\end{figure}

\begin{figure*}[t]
    \centering
    \includegraphics[width=0.79\textwidth]{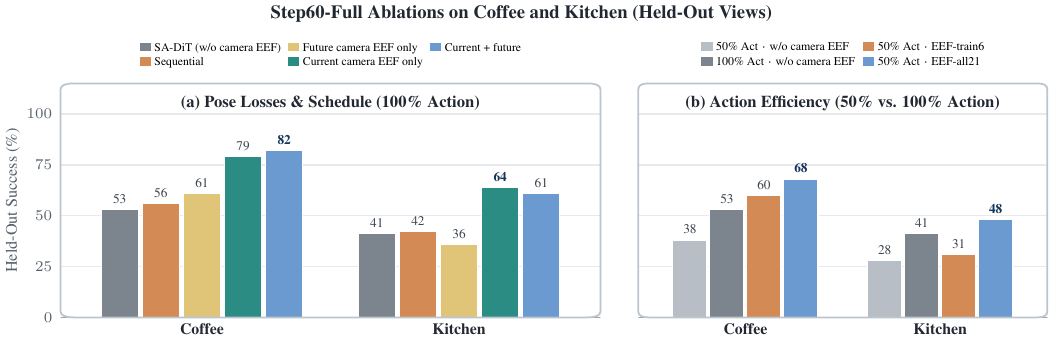}
    \caption{\textbf{Held-out success on Coffee and Kitchen under Step60-Full.} (a) Pose losses and training schedules are compared using all action demonstrations. Current camera EEF supervision improves success on both tasks. (b) With half the demonstrations and camera EEF labels from all views, SA-DiT outperforms the full-data control without camera EEF supervision. Bars average three rollout seeds. \Cref{tab:ablations-compact} gives all 13 ablations.}
    \label{fig:bar-sparseaz-ablations}
\end{figure*}

\begin{figure*}[t]
    \centering
    \includegraphics[width=0.94\textwidth]{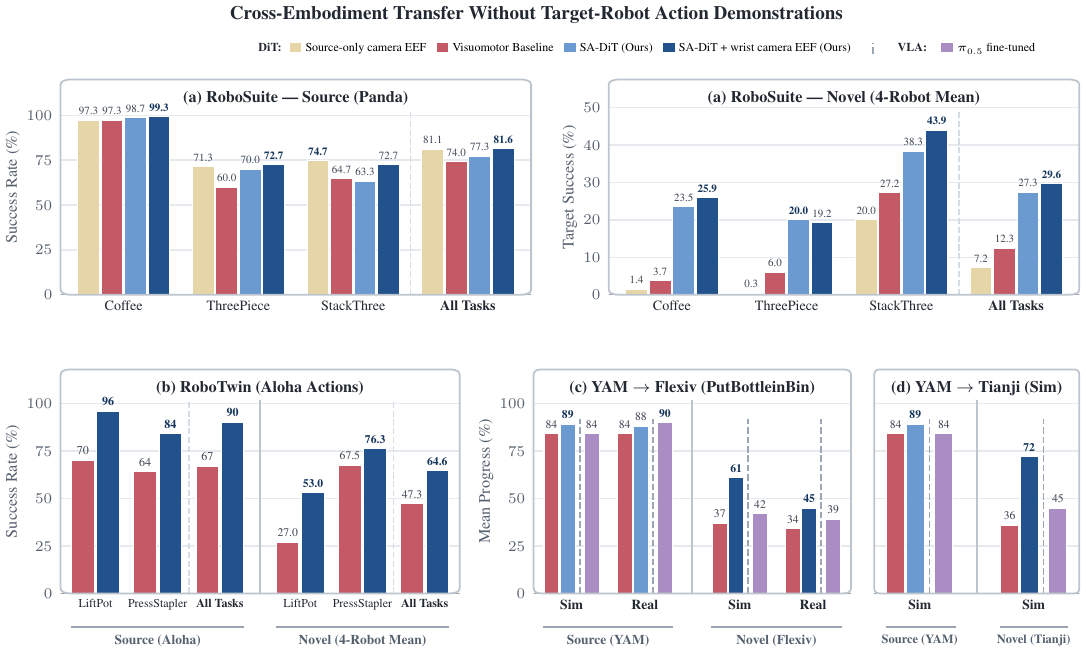}
    \caption{\textbf{Cross-embodiment transfer with action demonstrations from the source embodiment alone, showing both source and novel embodiments.} (a) RoboSuite success on the source Panda robot (left) and averaged across four novel target embodiments (right; 50 episodes per seed, three seeds per task and embodiment). (b) RoboTwin success on the source Aloha robot and averaged across four novel target embodiments (ARX-X5, Piper, UR5, and Franka) using SA-DiT with wrist-view camera EEF supervision (\emph{+ wrist camera EEF}). (c) Mean progress on \textsc{PutBottleinBin} for the source YAM robot (training-view evaluation from \cref{tab:abc-sim,tab:abc-real}) and after zero-action transfer to dual-arm Flexiv with \emph{+ wrist camera EEF} in simulation (100 episodes) and on real hardware. (d) The same comparison for zero-action transfer from YAM to dual-arm Tianji in simulation. \Cref{tab:cross-gripper-main,tab:ce-robotwin,tab:ce-flexiv} report full numerical results.}
    \label{fig:bar-ce-main}
\end{figure*}

\subsubsection{Cross-Task Spatial Supervision}
\label{sec:cross-task-spatial}
Because camera EEF labels depend on robot geometry rather than task-specific actions, out-of-task renders can supply effective spatial supervision at held-out views while keeping the target task's action loader fixed. In \textbf{OwnTrain}, the camera-EEF-only loader samples the target task at its training views. In \textbf{CrossNut-Other}, it instead samples 200 NutAssembly trajectories rendered at the complementary held-out angles. Both conditions share the final network, loss weights, and training budget across Coffee Step60-Full, StackThree Step15-R60, Kitchen Step30-Full, and ThreePiece Step15-R120. NutAssembly supervision improves held-out success by 6--8 percentage points on StackThree, Kitchen, and ThreePiece, with no change on Coffee. Target-task supervision across all views performs best except on Kitchen. These results show that spatial supervision can transfer across tasks, although the comparison varies both the task and the views used for camera EEF supervision. \Cref{fig:bar-cross-task} summarizes the results. \Cref{fig:crossnut-transfer} shows how the gains vary by camera view.

\subsubsection{Ablations}
\label{sec:ablation-study}
\label{sec:coffee-core}\label{sec:kitchen-core}\label{sec:sparseaz-followup}

We vary one factor at a time on Coffee and Kitchen under Step60-Full. Per-camera results appear in \cref{app:coffee-core,app:kitchen-core,app:sparseaz-followup}.

\para{Current camera EEF supervision and joint training drive the held-out gain.}
Supervising the current camera EEF pose raises held-out success from 53\% to 79\% on Coffee and from 41\% to 64\% on Kitchen relative to the matched control. Supervising the future pose alone is less effective on both tasks. Adding it to the current-pose loss helps Coffee but slightly reduces success on Kitchen. Joint training also outperforms pose pretraining followed by action fine-tuning despite using half as many optimizer steps. The matched control shows no consistent advantage over the Action-only baseline, suggesting that pose supervision accounts for the gains in \cref{fig:bar-sparseaz-ablations}a. We use the same default loss weights across tasks despite their different sensitivities.

\para{Full-ring camera EEF supervision improves action efficiency on held-out views.}
With half the action demonstrations and the same full-ring camera EEF data, SA-DiT surpasses the full-data matched control on held-out views by 15 percentage points on Coffee and 7 on Kitchen, as shown in \cref{fig:bar-sparseaz-ablations}b. On Kitchen's training views, the full-data control still performs better.

\subsection{Cross-Embodiment Generalization}
\label{sec:cross-embodiment}

Relative end-effector actions abstract away arm joint layouts, but differences in gripper shape and closing mechanism still change visual appearance and contact. We evaluate cross-embodiment transfer across three benchmarks: two simulation suites---RoboSuite~\citep{zhu2020robosuite} (three tasks) and RoboTwin~\citep{chen2025robotwin2} (two tasks across five embodiments)---and bimanual transfer on ABC-130K~\citep{abc2026} from YAM to Flexiv in both simulation and real hardware and from YAM to Tianji in simulation. \Cref{fig:data-overview} illustrates how we generate camera-EEF-supervised training data for the target embodiments.

\subsubsection{RoboSuite}
\label{sec:ce-robosuite}\label{sec:ce-robosuite-setup}
We transfer from Panda to four target embodiments on Coffee, StackThree, and ThreePiece: IIWA with WSG50 or R85, and UR5e with RG2 or HandE. \Cref{fig:ce-rs-hardware} shows the arms and their parallel-slide or linkage-driven grippers. MimicGen~\citep{mandlekar2023mimicgen} retargets Panda demonstrations to generate images and camera EEF labels for each target embodiment. Only Panda provides action supervision. All models use one external and one wrist RGB view with a frozen DINOv2 backbone, evaluated over 3 seeds $\times$ 50 episodes. To provide a common grasp reference, we define the end-effector reference point at the closed fingertips, express gripper actuation as normalized openness, and tune controller gains and contact parameters using demonstration replay and paired generation following UMI~\citep{chi2024universal} and SIMPLER~\citep{li2024simpler}. \Cref{app:ce-rs-grippers} gives the end-effector alignment and calibration settings.

Our comparisons include the visuomotor baseline and \emph{Source-only camera EEF}, which uses camera EEF labels from Panda alone. Base SA-DiT uses camera EEF labels from external views of both source and target embodiments. The \emph{+ wrist camera EEF} variant also supervises the wrist view using the same camera inputs. We average success over the four target embodiments for each task and weight the three tasks equally for the overall score.

\para{Camera EEF supervision on target embodiments improves transfer.}
Mean target success rises from 12.3\% with the visuomotor baseline to 27.3\% with SA-DiT, with gains on all 12 task--embodiment pairs in \cref{fig:bar-ce-main}a. With camera EEF labels from Panda alone, mean target success reaches only 7.2\%. Adding wrist-view supervision to SA-DiT brings the mean to 29.6\%, helping Coffee and StackThree but slightly lowering success on ThreePiece. Gripper choice still matters even on the same arm. On StackThree, base SA-DiT succeeds nearly three times as often with WSG50 as with R85 on IIWA. \Cref{tab:cross-gripper-main} gives the per-embodiment results.

\subsubsection{RoboTwin}
\label{sec:ce-robotwin}
We further evaluate multi-embodiment transfer on two tasks from RoboTwin~\citep{chen2025robotwin2}---\textsc{LiftPot} and \textsc{PressStapler}---spanning five distinct robot embodiments: Aloha (source), ARX-X5, Piper, UR5, and Franka. For each task, only Aloha provides action demonstrations, whereas all five embodiments provide their own action-free camera EEF supervision data. As summarized in \cref{fig:bar-ce-main}b, SA-DiT consistently outperforms the visuomotor baseline on both the source embodiment and the four novel target embodiments. On the source Aloha robot, SA-DiT raises success from 70\% to 96\% on \textsc{LiftPot} and from 64\% to 84\% on \textsc{PressStapler} (90\% vs.\ 67\% mean across tasks). Averaged across the four target embodiments trained without action demonstrations, SA-DiT nearly doubles success on \textsc{LiftPot} from 27.0\% to 53.0\% (lifting UR5 from 0\% to 58\% and Piper from 8\% to 36\%) and raises \textsc{PressStapler} from 67.5\% to 76.3\% (reaching 90\% on Franka), achieving an overall novel-embodiment mean of 64.6\% compared with 47.3\% for the baseline (+17.4 percentage points). \Cref{tab:ce-robotwin} gives the complete per-embodiment results.

\subsubsection{ABC-130K}
\begin{figure}[t]
    \centering
    \includegraphics[width=0.90\columnwidth]{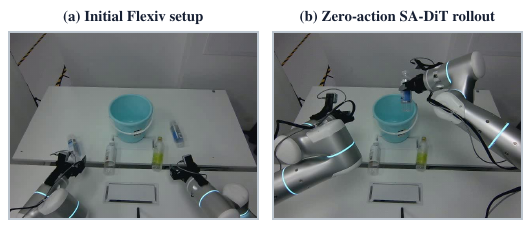}
    \caption{\textbf{YAM-to-Flexiv transfer on real hardware.} (a) The \textsc{PutBottleinBin} setup with four bottles and a bin. (b) SA-DiT places a bottle in the bin using a policy trained without Flexiv action demonstrations.}
    \label{fig:flexiv-real-rollout}
\end{figure}

Paired YAM--Flexiv camera EEF renders improve bimanual cross-embodiment transfer on \textsc{PutBottleinBin} in both simulation and real hardware. We train on real and simulated YAM demonstrations together with paired camera EEF renders of YAM and Flexiv from MuJoCo and Isaac, illustrated in \cref{fig:yam-flexiv-rerender}. We deploy the policy directly on dual-arm Flexiv without Flexiv action demonstrations. \Cref{fig:flexiv-real-rollout} shows a real rollout. At the training view in simulation, SA-DiT achieves 61\% mean progress, ahead of the visuomotor baseline (37\%) and fine-tuned $\pi_{0.5}$ with relative end-effector actions (42\%). On real Flexiv hardware, mean progress reaches 45\% for SA-DiT, compared with 34\% for the visuomotor baseline and 39\% for $\pi_{0.5}$. With paired YAM--Tianji camera EEF renders, the same recipe transfers to dual-arm Tianji in simulation, where SA-DiT reaches 72\% mean progress versus 36\% for the visuomotor baseline and 45\% for $\pi_{0.5}$. \Cref{fig:bar-ce-main}c--d compares these evaluations. \Cref{tab:ce-flexiv} gives the scores for each policy.

\begin{figure}[t]
    \centering
    \includegraphics[width=0.80\columnwidth]{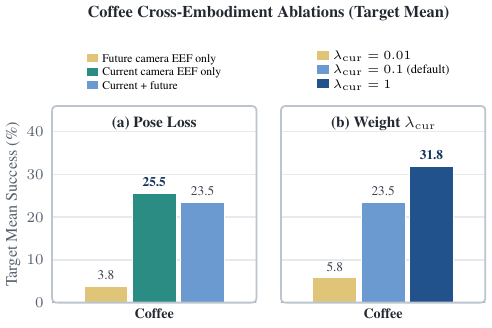}
    \caption{\textbf{Current camera EEF supervision drives transfer on Coffee.} Bars show mean success across the four target embodiments for base SA-DiT. (a) Current and future pose losses, alone and together. (b) Current-pose loss weights with the future-pose weight fixed at 0.1. \Cref{tab:cross-gripper-coffee-loss,tab:cross-gripper-coffee-weight} give results for Panda and each target embodiment.}
    \label{fig:bar-ce-ablations}
\end{figure}

\subsubsection{Ablations}
\label{sec:ce-ablations}
On Coffee, supervising the current camera EEF pose alone yields 25.5\% mean target success, compared with 3.8\% for the future pose alone. Adding future-pose supervision to the current-pose loss gives no further gain. With the future loss weight fixed, increasing the current loss weight improves mean success across the tested range, although HandE performs worse at the highest weight. We retain the default weights for all grippers. \Cref{fig:bar-ce-ablations} summarizes both ablations.

\subsection{Spatial Grounding Analysis}
\label{sec:spatial-analysis}

\begin{figure*}[t]
    \centering
    \includegraphics[width=0.92\textwidth]{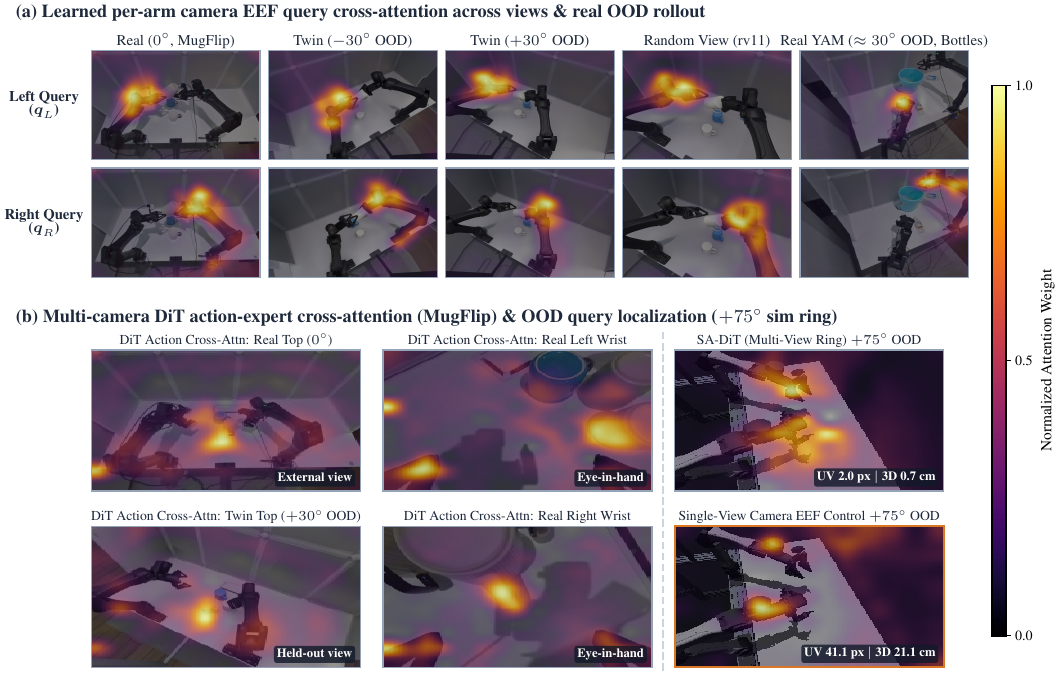}
    \caption{\textbf{Camera EEF localization and action-expert attention across views.} (a) The left and right camera EEF queries attend to their respective grippers, even at a novel camera pose on the real YAM robot. Maps average all attention heads. (b) Action-expert attention, averaged over late denoising steps and conditional blocks, highlights grippers and mugs in the external and wrist views. The left column compares the real $0^\circ$ view with the $+30^\circ$ twin view. At $+75^\circ$ in simulation, multi-view SA-DiT locates both grippers while the single-view control loses the far gripper.}
    \label{fig:attention-heatmaps}
\end{figure*}

Although the auxiliary camera EEF pose heads are discarded at execution time and the policy never receives depth or camera parameters, evaluating SA-DiT on held-out trajectories and real/digital-twin \textsc{MugFlip} views confirms that its shared spatial trunk recovers current 3D camera EEF poses within $0.6$--$2.0$\,cm from RGB alone ($3.3$\,cm on random off-orbit views), whereas 16-step future camera EEF errors rise to $3.6$--$8.8$\,cm, consistent with why $\mathcal{L}_{\mathrm{cur}}$ outperforms $\mathcal{L}_{\mathrm{fut}}$.

\para{Learned per-arm query and action-expert attention.}
\Cref{fig:attention-heatmaps} shows what the pose head and action expert attend to. The two pose queries track their respective grippers in the real $0^\circ$ view, at held-out offsets of $\pm30^\circ$, in a random off-orbit view, and from an uncalibrated camera pose on the real YAM robot. In the action expert, late-step cross-attention focuses on the approaching grippers and target mugs across synchronized top and wrist views, including at the $+30^\circ$ offset. At the $+75^\circ$ offset in the right panel, multi-view SA-DiT still attends to both grippers, whereas a policy supervised only at the training view loses the far gripper.

\raggedbottom
\section{Limitations}

Our cross-view experiments draw most additional views from renderings of the same workspaces at different camera azimuths. How well this supervision transfers across a broader range of camera heights, distances, and trajectories remains open.

Across the four RoboSuite target embodiments, the four novel RoboTwin embodiments, and real YAM-to-Flexiv transfer, camera EEF supervision improves transfer with action demonstrations from a single source embodiment. Training on actions from several arm--gripper combinations and camera EEF labels from a wider range of robots may improve transfer to embodiments unseen during training.

Egocentric video of human manipulation could broaden both the viewpoints and the embodiments represented in training. Tracking a hand or handheld tool would provide a pose target in the moving camera frame, analogous to the robot camera EEF.

\section{Conclusion}

We presented \method, a visuomotor policy framework that uses action-free rendered images and camera EEF supervision to ground visual representations across viewpoints and embodiments. Across RoboSuite, RoboTwin, and ABC-130K simulation as well as real-robot hardware, \method substantially improves cross-view generalization over the visuomotor baseline and enables cross-embodiment transfer without target-robot actions (including real YAM-to-Flexiv deployment), with wrist-view camera EEF supervision yielding further gains on RoboSuite. Same-architecture ablations identify current camera EEF supervision as the primary driver and show that full-ring camera EEF labels improve held-out success even with half the action demonstrations, while auxiliary pose probing and cross-attention analyses confirm that \method grounds both end effectors in the camera frame without extrinsics at test time.

\FloatBarrier
\bibliographystyle{IEEEtran}
\bibliography{references}

\clearpage
\nobalance
\onecolumn
\raggedbottom
\appendices
\renewcommand{\thesection}{\Alph{section}}
\renewcommand{\thesectiondis}{\Alph{section}}
\crefalias{section}{appendix}

\section{ABC-130K Camera-EEF-Only Data}
\label{app:abc-tcp-data}
\begingroup\fontsize{9.5}{11}\selectfont

Because ABC-130K demonstrations use a single top-camera pose, we generate action-free multi-view camera EEF data by replaying robot configurations and supervising current external-view camera EEF poses from robot kinematics and camera calibration (\cref{fig:abc-tcp-data-generation}). In all experiments, camera EEF training labels use the midpoint between the closed fingertips as the end-effector reference.

\begin{figure}[!htbp]
\centering
\includegraphics[width=\linewidth]{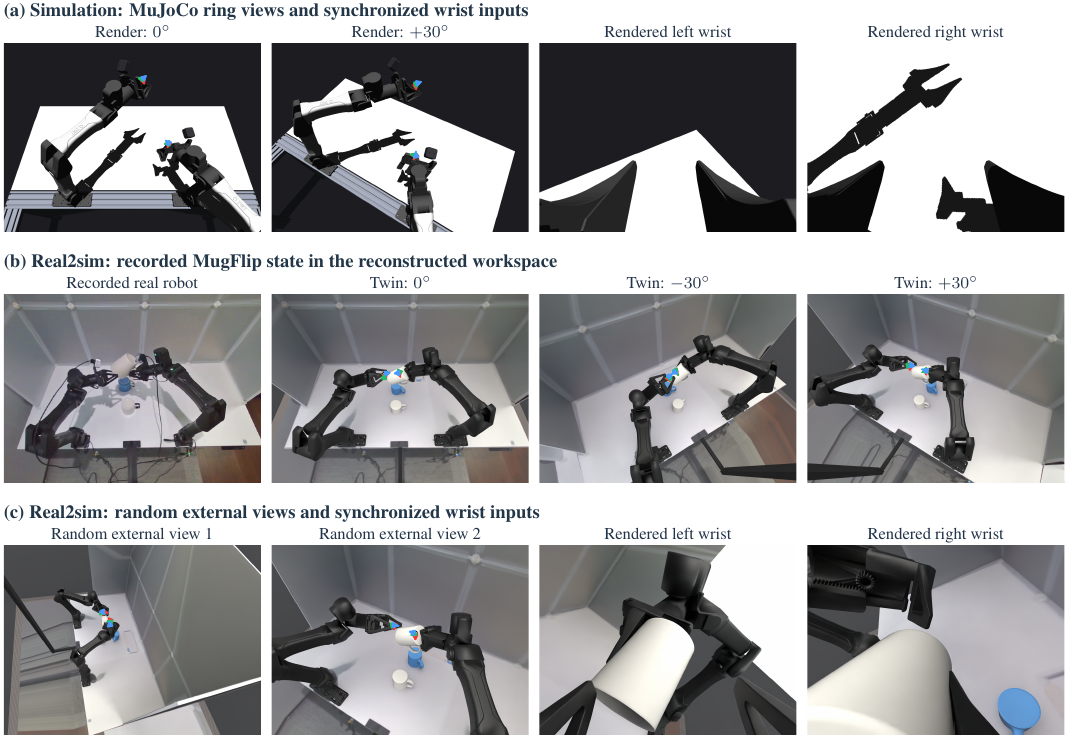}
\caption{Action-free camera EEF data generation. (a) Paired ring and wrist views of the same simulated state, rendered in MuJoCo without task objects. (b) A recorded real MugFlip state re-rendered in the reconstructed workspace. (c) Additional random views and paired wrist inputs of the same real-robot state. RGB-colored axes show the computed camera EEF $x/y/z$ directions; wrist images receive no camera EEF loss.}
\label{fig:abc-tcp-data-generation}
\end{figure}

\para{Simulation: MuJoCo camera ring.}
We replay simulated ABC-130K joint trajectories in the official MuJoCo station without task objects (whose states are not included in the released episodes), rendering paired top and wrist views across a $15^\circ$-spaced top-camera ring. Keeping the 15 unobstructed cameras (covering the training view and the $\pm15^\circ$/$\pm30^\circ$ evaluation offsets) yields a shared object-free camera-EEF-only pool used across all three ABC-130K tasks, with current camera EEF supervision applied to the top view only.

\para{Real robot: real-to-sim digital twin.}
For real-robot \textsc{MugFlip} fine-tuning (30k steps per policy), we reconstruct our workspace from a handheld scan video and replay recorded teleoperated joint states to render paired top and wrist views. Top-camera renderings cover 11 orbit poses within $\pm30^\circ$ plus random external viewpoints, with current camera EEF supervision on the top view only; these digital-twin data are used exclusively during real-robot fine-tuning.

\para{Cross-embodiment rendering for PutBottleinBin.}
For YAM-to-Flexiv transfer, the camera-EEF-only pool combines paired MuJoCo and Isaac renderings of both robots across the external and wrist views. In Isaac, we place two NVIDIA SimReady bottle assets~\citep{nvidiaSimReadyAssets} on the table, sample collision-free single-arm or bimanual approach-and-grasp configurations via inverse kinematics at matched YAM and Flexiv EEF poses, and render all three views with camera EEF labels (\cref{fig:yam-flexiv-rerender,fig:render-example}).

\para{Generation cost.}
Camera EEF data require no teleoperation, and labels follow directly from forward kinematics and the render-camera pose. MuJoCo replay with the MJWarp rasterizer at $224\times168$ produces about 200 labeled images per second on a single H100 with four rendering processes (about 5\,ms per image, including compilation, packing, and validation). Path-traced Isaac rendering with randomized scenes is nearly three orders of magnitude slower and CPU-bound, since USD scene export and IK dominate the per-image time: on one RTX 4090 it takes about 3.6\,s per RGB image including preparation, and only 26--47\% of sampled pose proposals pass the IK, collision, and prop-placement checks.

\begin{center}\begin{minipage}[t]{0.57\linewidth}\centering
\vspace{0pt}\includegraphics[height=0.18\textheight,width=\linewidth,keepaspectratio]{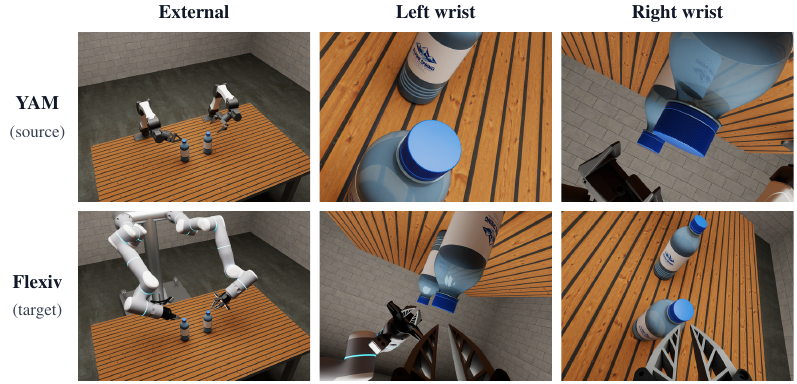}
\captionof{figure}{Paired YAM and Flexiv configurations for the same bottle placement. The external camera is fixed across embodiments, while wrist views follow each arm's pose and camera mount.}
\label{fig:yam-flexiv-rerender}
\end{minipage}\hfill
\begin{minipage}[t]{0.40\linewidth}\centering
\vspace{0pt}\includegraphics[height=0.18\textheight,width=\linewidth,keepaspectratio]{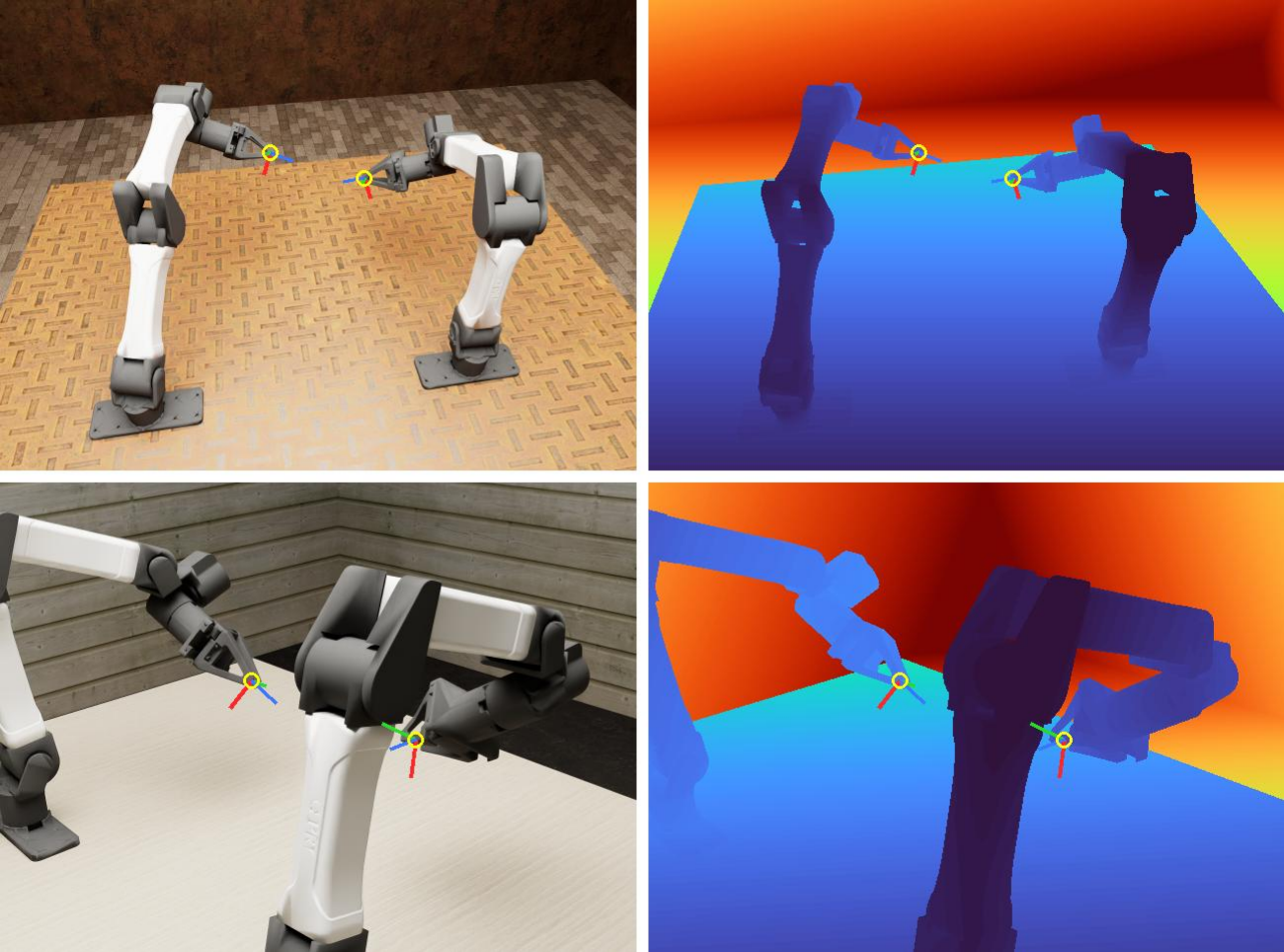}
\captionof{figure}{Example of rendered camera EEF labels from two viewpoints. Left: RGB with camera EEF poses overlaid. Right: rendered depth (illustration only; neither depth nor camera parameters are used by our policies or losses).}
\label{fig:render-example}
\end{minipage}\end{center}

\par\endgroup

\section{Architecture, Training, and Evaluation Details}
\label{app:implementation}

\para{Shared architecture.}
SA-DiT projects DINOv2-L/14 patch features~\citep{oquab2023dinov2} to 1024 channels. The spatial trunk has six layers with 2D RoPE and learned camera-role embeddings. The 12-layer flow-matching DiT attends to all trunk tokens and the current proprioceptive state. Both networks have width 1024 and use a single observation step. Proprioception comprises the end-effector position, 6D rotation~\citep{zhou2019rotation6d}, and gripper state for each arm.

The current and future camera EEF heads pool tokens by cross-attention with learned per-arm queries. Their MLPs predict image coordinates, camera-frame position, 6D orientation, and in-frame validity. The three pose losses each have unit weight and apply only to in-frame targets. The validity loss has weight 0.2.

\begin{center}
\begin{minipage}{0.83\linewidth}
\centering\small
\captionof{table}{SA-DiT training and execution settings by benchmark. Both use AdamW, cosine learning-rate decay, and exponential moving averages.}
\label{tab:sadit-settings}
\begin{tabular}{@{}lll@{}}
\toprule
Setting & RoboSuite & ABC-130K~\citep{abc2026} \\
\midrule
Proprioceptive state & 10D, single arm & 20D, two arms \\
Training duration & 300 epochs & 52{,}750 steps \\
Base learning rate & $4\times10^{-4}$ & $3\times10^{-4}$ \\
Backbone learning rate & Frozen & $3\times10^{-5}$ \\
Batch size & $8\times128$ & $8\times128$ action, $8\times32$ camera-EEF-only \\
\midrule
Action steps predicted per chunk & 16 & 50 \\
Action steps executed before replanning & 16 & 25 \\
Euler steps per chunk & 20 & 10 \\
\bottomrule
\end{tabular}
\end{minipage}
\end{center}

RoboSuite training uses relative end-effector actions and random image crops, with center crops at evaluation. On hardware, we deploy the ABC-130K checkpoints directly for \textsc{PutBottleinBin} and \textsc{DishRack}. For \textsc{MugFlip}, we evaluate in simulation before fine-tuning on demonstrations from our station.

\section{Cross-Embodiment Implementation}
\label{app:ce-details}

\para{RoboSuite.}
Both base SA-DiT and the \emph{+ wrist camera EEF} variant take one external and one wrist RGB view with a frozen DINOv2-L/14 backbone; base SA-DiT supervises camera EEF only on the external view, while \emph{+ wrist camera EEF} adds supervision on the wrist view. To align grasp locations across grippers, each target gripper's end-effector reference point is translated along its native \texttt{grip\_site} $+z$ axis to match Panda's closed-fingertip reference (\cref{fig:ce-rs-tcp}), and gripper stroke (or primary joint angle for linkage-driven grippers) is linearly normalized to $[0,1]$ openness.

\para{RoboTwin.}
On \textsc{LiftPot} and \textsc{PressStapler} in RoboTwin~\citep{chen2025robotwin2}, only the source embodiment (Aloha) supplies action demonstrations, whereas all five embodiments (Aloha, ARX-X5, Piper, UR5, and Franka) supply their own action-free camera EEF data. Policies are evaluated in simulation on Aloha and on each of the four novel target embodiments without target-robot action supervision (\cref{tab:ce-robotwin}, \cref{fig:bar-ce-main}b).

\para{ABC-130K (YAM to Flexiv).}
Policies take one top view and two wrist views with a fine-tuned DINOv2-L/14 backbone, trained on YAM \textsc{PutBottleinBin} demonstrations alongside paired MuJoCo and Isaac YAM/Flexiv camera EEF renders (\cref{app:abc-tcp-data}). Evaluation runs on dual Flexiv arms with OmniGrippers in both simulation and real hardware, reporting mean progress (\%) under the same unified official ABC-130K progress rubric~\citep{abc2026} used for YAM (\cref{tab:ce-flexiv}, \cref{fig:flexiv-real-rollout}).

\clearpage
\section{RoboSuite Cross-Embodiment Protocol}
\label{app:ce-rs-grippers}

\subsection{Embodiments, End-Effector Alignment, and Trajectory Generation}
Panda supplies the action demonstrations for Coffee, StackThree, and ThreePiece (\cref{fig:ce-rs-hardware}). WSG50 and HandE close by parallel translation. The linkages on R85 and RG2 also move the fingertips along the tool axis during closure.

\begin{center}\begin{minipage}{0.78\linewidth}\centering
\includegraphics[width=\linewidth]{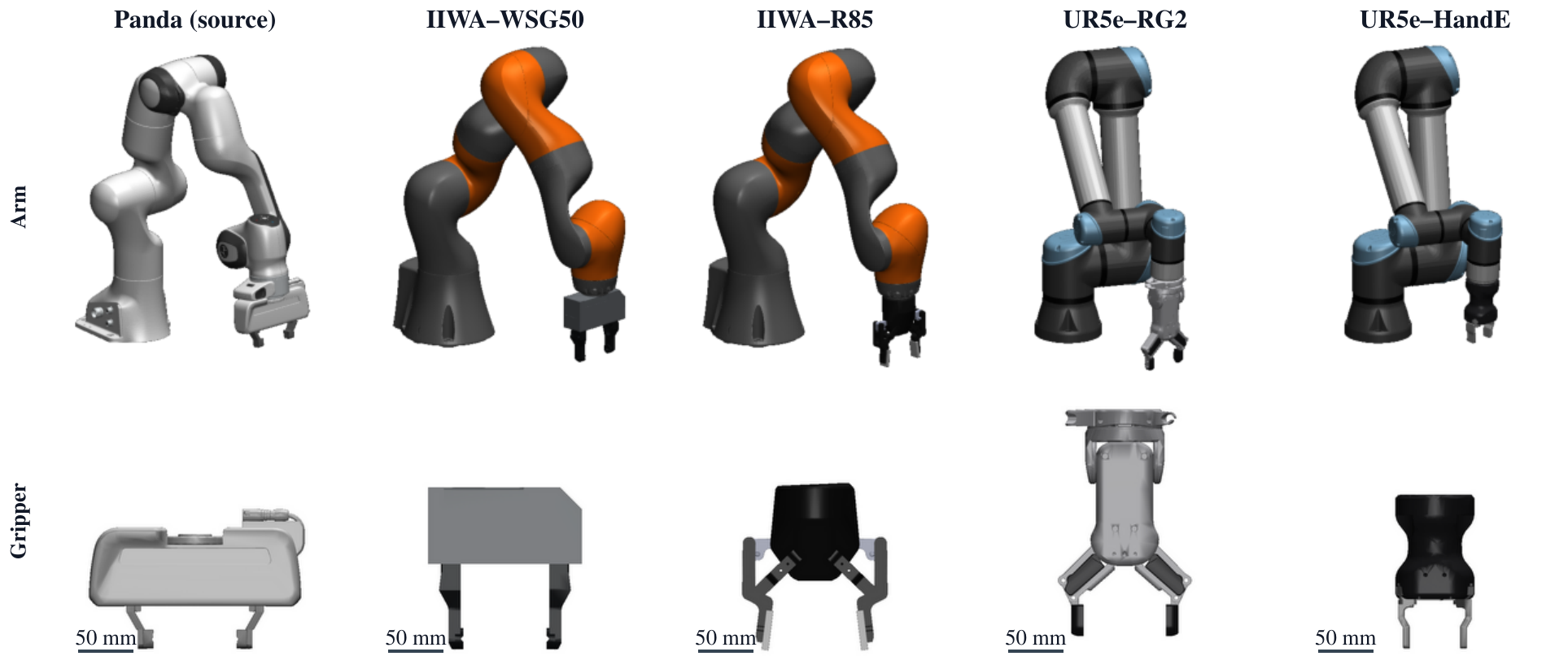}
\captionof{figure}{Source and target embodiments. Each column shows the assembled robot and its gripper. Scale bars denote 50\,mm.}
\label{fig:ce-rs-hardware}
\end{minipage}\end{center}

We place the common end-effector reference point between the closed fingertips, at the native grip site on Panda (\cref{fig:ce-rs-tcp}). For WSG50 and RG2, we map Panda commands to the target grip site using the current finger-pad geometry, a Panda reference contact depth of 4.4\,mm, and a calibrated pad opening of 0--78.95\,mm. For R85 and HandE, generation uses fixed offsets of 1.87 and 5.60\,mm, respectively, along the local grip-site $z$ axis.

\begin{center}\begin{minipage}{0.78\linewidth}\centering
\includegraphics[width=\linewidth]{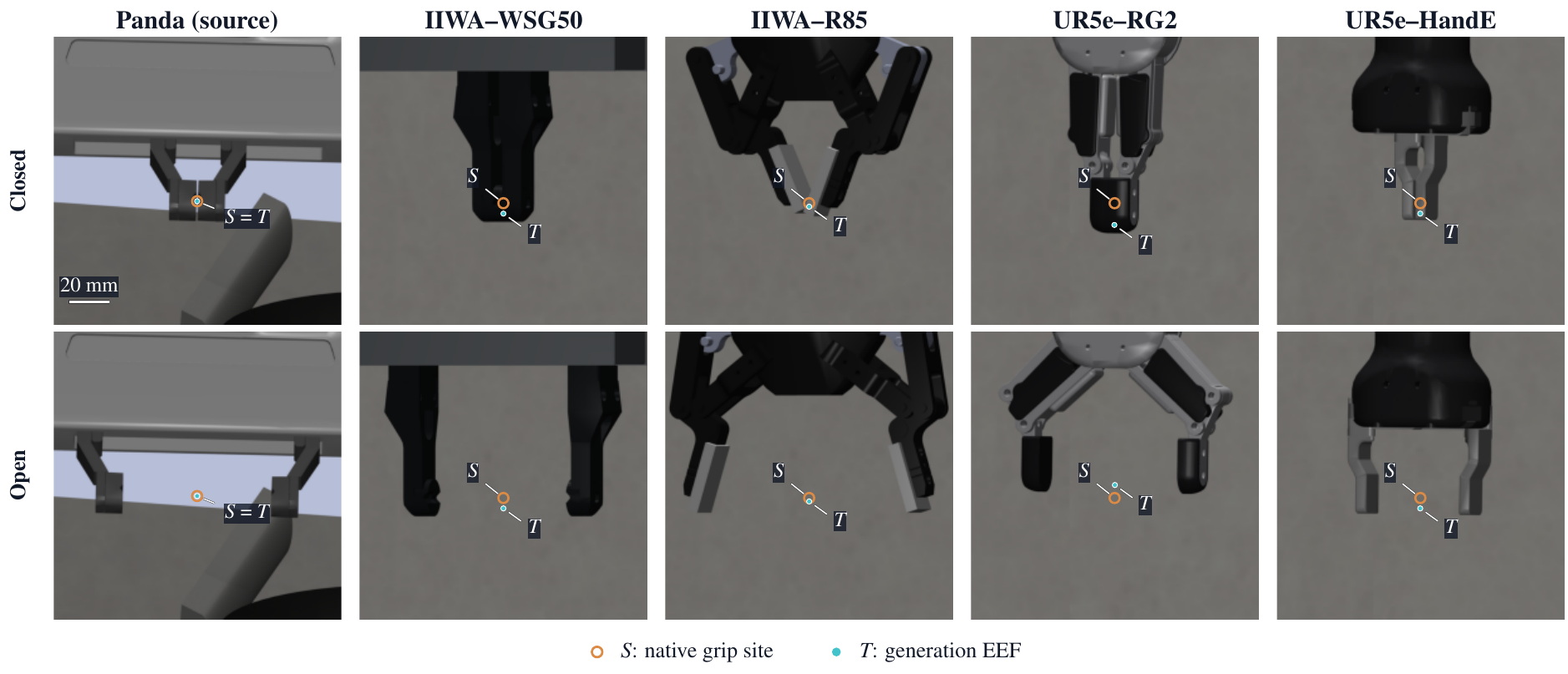}
\captionof{figure}{Native grip site ($S$, orange ring) and aligned EEF reference point used for trajectory generation ($T$, cyan dot) in Coffee. Rows show the closed and open grippers. On RG2 the aligned EEF point shifts relative to the grip site as the fingers open.}
\label{fig:ce-rs-tcp}
\end{minipage}\end{center}

For each task, we use Panda demonstrations 0--199 from the 1,000 trajectories in the CP-Gen D1 release~\citep{lin2025cpgen}. MimicGen~\citep{mandlekar2023mimicgen} restores each source layout on the target robot and retargets all subtasks from that demonstration using object-relative waypoints. We join subtasks with five interpolation steps and execute them without action noise. On StackThree, the final HandE subtask accounts for cube symmetry. We retain at most one successful trajectory per source and target and render its external and wrist views at 20\,Hz and $84\times84$ pixels.

\clearpage
\subsection{Controller and Wrist-Camera Calibration}
All targets use world-frame absolute operational-space control (OSC) with unit damping ratio. On StackThree and ThreePiece, we limit how far the R85 gripper can open. On a command scale from 0 (fully open) to 1 (fully closed), the widest allowed opening is 0.30.

\begin{center}\begin{minipage}{\linewidth}\centering\small
\captionof{table}{Final controller and gripper settings. Pad friction is given as a coefficient or, where marked $\times$, as a multiplier of the gripper model's default. Gripper gains are listed before force scaling for R85 and HandE.}
\label{tab:ce-replay-settings}
\setlength{\tabcolsep}{5pt}
\begin{tabular}{@{}llccccc@{}}
\toprule
& & Arm $k_p$ & Gripper & \multicolumn{2}{c}{Pad friction} & Force \\
\cmidrule(lr){5-6}
Target & Task & (pos., rot.) & $k_p$ & Sliding & Torsional / rolling & scale \\
\midrule
IIWA--WSG50 & Coffee & 1500, 1500 & 100 & $\times1$ & $\times100$ & $\times1$ \\
 & StackThree & 1500, 100 & native & $\times5$ & $\times100$ & $\times1$ \\
 & ThreePiece & 500, 500 & 300 & 0.5 & 0.8 / 0.0001 & $\times2$ \\
\midrule
IIWA--R85 & Coffee & 1200, 1200 & 20 & 0.5 & 0.5 / 0.01 & $\times1$ \\
 & StackThree & 300, 300 & 20 & 1 & 3 / 0.06 & $\times1$ \\
 & ThreePiece & 1600, 1600 & 20 & 3 & 5 / 0.1 & $\times1$ \\
\midrule
UR5e--RG2 & Coffee & 500, 100 & native & $\times5$ & $\times16$ & $\times1$ \\
 & StackThree & 500, 500 & native & $\times5$ & $\times16$ & $\times1$ \\
 & ThreePiece & 500, 500 & native & $\times5$ & $\times16$ & $\times1$ \\
\midrule
UR5e--HandE & Coffee & 1200, 1200 & 1000 & 2 & 0.05 / 0.0001 & $\times8$ \\
 & StackThree & 1600, 1600 & 1000 & 0.5 & 0.8 / 0.0016 & $\times8$ \\
 & ThreePiece & 500, 500 & 1000 & 2 & 0.05 / 0.0001 & $\times1$ \\
\bottomrule
\end{tabular}
\end{minipage}\end{center}

Pad friction controls how easily an object slides, twists, or rolls against the fingers. For HandE, the force multiplier scales both the actuator gain and the maximum gripping force.

In the default replay condition, pose commands target the native grip site with position and orientation gains of 150 and native gripper physics and opening limits. The tuned condition combines EEF-aligned commands with the settings in \cref{tab:ce-replay-settings}.

\begin{center}\begin{minipage}{\linewidth}\centering\small
\captionof{table}{Final-state successes on the same 50 Panda demonstrations per task and target, replayed once per configuration.}
\label{tab:ce-single-replay}
\setlength{\tabcolsep}{7pt}
\begin{tabular}{@{}lrrrrrr@{}}
\toprule
& \multicolumn{2}{c}{Coffee} & \multicolumn{2}{c}{StackThree} & \multicolumn{2}{c}{ThreePiece} \\
\cmidrule(lr){2-3}\cmidrule(lr){4-5}\cmidrule(l){6-7}
Target & Default & Tuned & Default & Tuned & Default & Tuned \\
\midrule
IIWA--WSG50 & 22 & 46 & 30 & 46 & 5 & 46 \\
IIWA--R85   & 4 & 37 & 22 & 35 & 4 & 43 \\
UR5e--RG2   & 0 & 44 & 28 & 45 & 1 & 41 \\
UR5e--HandE & 0 & 47 & 2 & 38 & 7 & 38 \\
\bottomrule
\end{tabular}
\end{minipage}\end{center}


\clearpage
\begin{center}\begin{minipage}{\linewidth}\centering\small
\captionof{table}{Wrist camera poses relative to each robot's hand frame. Each mount is fixed across tasks, and all cameras have a $75^\circ$ vertical field of view.}
\label{tab:ce-wrist-mounts}
\begin{tabular}{@{}lll@{}}
\toprule
Embodiment & Position $(x,y,z)$ [m] & Quaternion $(w,x,y,z)$ \\
\midrule
Panda (reference) & $(0.050,0,0)$ & $(0,0.707,0.707,0)$ \\
IIWA--WSG50 & $(0.050,0,0.050)$ & $(0,0.707,0.707,0)$ \\
IIWA--R85 & $(0.050,0,0)$ & $(0,0.707,0.707,0)$ \\
UR5e--RG2 & $(0.075,0,0.115)$ & $(0.062,0.704,0.704,0.062)$ \\
UR5e--HandE & $(0.0875,0,0.030)$ & $(0.031,0.706,0.706,0.031)$ \\
\bottomrule
\end{tabular}
\end{minipage}\end{center}

Across 12 states from three NutAssembly demonstrations, aligning the wrist cameras reduced the mean fraction of image pixels occupied by the gripper from 28.3\% to 9.3\% on WSG50 and from 22.5\% to 5.9\% on RG2 (\cref{fig:ce-wrist-calibration}).

\begin{center}\begin{minipage}{0.77\linewidth}\centering
\includegraphics[width=0.92\linewidth]{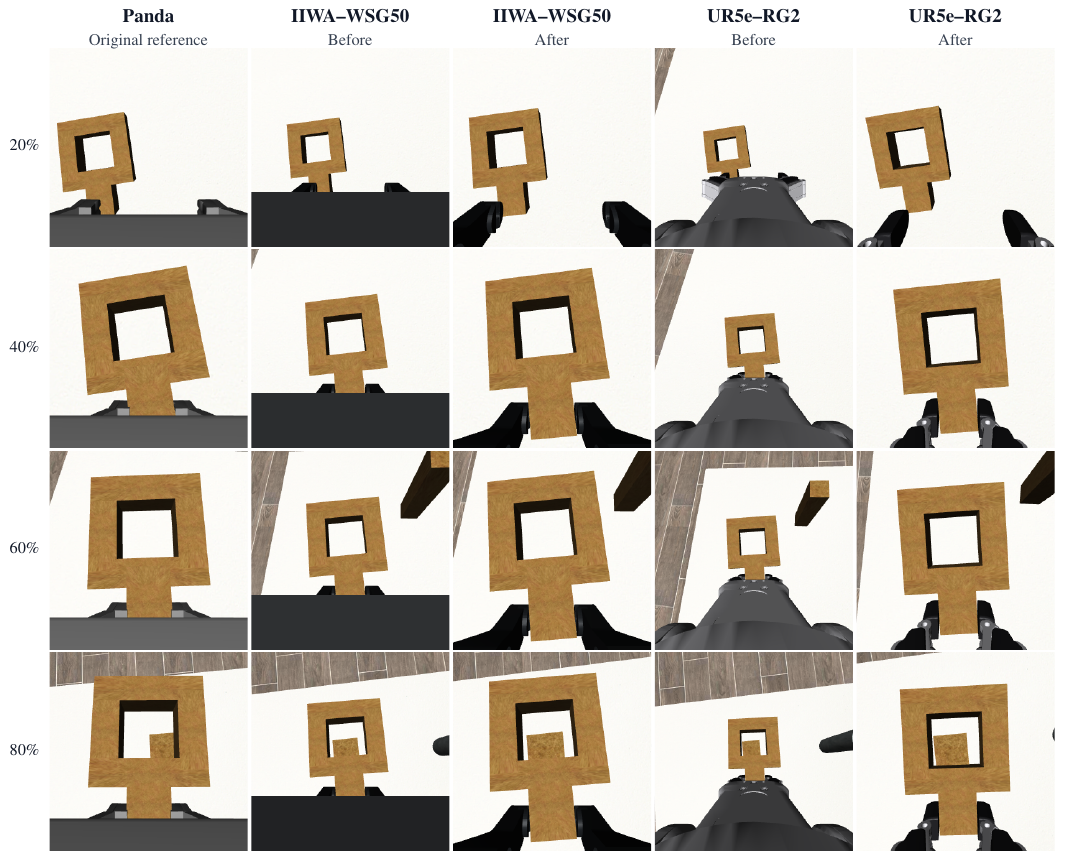}
\captionof{figure}{Wrist-camera calibration on NutAssembly, the nut-on-peg task used for cross-task camera EEF supervision. The percentages on the left indicate task progress as a fraction of each robot's trajectory. Each target's before/after pair shows the same simulator state.}
\label{fig:ce-wrist-calibration}
\end{minipage}\end{center}

\subsection{Policy Rollout Protocol}
For each task and embodiment, we sample a random initial object layout for each of 50 episodes per rollout seed (42, 43, and 44). All methods and ablations use the same initial states, controller and contact settings, cameras, and episode horizon.

\clearpage
\section{Complete Main Experimental Tables}
\label{app:main-tables}

This section provides the complete numerical tables underlying the main-text bar charts (\cref{fig:bar-robosuite-cv,fig:bar-abc-sim,fig:bar-abc-real,fig:bar-cross-task,fig:bar-sparseaz-ablations,fig:bar-ce-main,fig:bar-ce-ablations}), including per-offset ABC-130K success and progress, Step60-Full ablations, per-embodiment RoboSuite and RoboTwin transfer, and cross-embodiment ablations.

\begin{table}[!htbp]\centering\small
\caption{RoboSuite cross-view success (\%), averaged equally across protocols. All tasks also averages tasks equally. Train/OOD/All denote training-view, held-out-view, and full-ring means, respectively.}
\label{tab:robosuite-summary}
\setlength{\tabcolsep}{3pt}
\fitwidth[\textwidth]{%
\begin{tabular}{lccccccccccccccc}
\toprule
\multirow{2}{*}{Method} & \multicolumn{3}{c}{Coffee} & \multicolumn{3}{c}{StackThree} & \multicolumn{3}{c}{Kitchen} & \multicolumn{3}{c}{ThreePiece} & \multicolumn{3}{c}{All tasks} \\
\cmidrule(lr){2-4}\cmidrule(lr){5-7}\cmidrule(lr){8-10}\cmidrule(lr){11-13}\cmidrule(lr){14-16}
 & Train & OOD & All & Train & OOD & All & Train & OOD & All & Train & OOD & All & Train & OOD & All \\
\midrule
visuomotor baseline & 74 & 42 & 59 & 33 & 25 & 29 & 36 & 14 & 25 & 68 & 36 & 52 & 53 & 30 & 41 \\
SA-DiT & \textbf{98} & \textbf{67} & \textbf{83} & \textbf{76} & \textbf{76} & \textbf{76} & \textbf{69} & \textbf{49} & \textbf{59} & \textbf{92} & \textbf{53} & \textbf{72} & \textbf{84} & \textbf{61} & \textbf{72} \\
\bottomrule\end{tabular}}
\end{table}

\begin{table}[!htbp]
\centering
\caption{ABC-130K simulation: success (progress) in \%, over 100 episodes per view. Offset columns average both orbit directions.}
\label{tab:abc-sim}
\small
\setlength{\tabcolsep}{3.5pt}
\fitwidth[\textwidth]{%
\begin{tabular}{lccccccccc}
\toprule
\multirow{2}{*}{Method} & \multicolumn{3}{c}{\textsc{PutBottleinBin}} & \multicolumn{3}{c}{\textsc{DishRack}} & \multicolumn{3}{c}{\textsc{MugFlip}} \\
\cmidrule(lr){2-4}\cmidrule(lr){5-7}\cmidrule(lr){8-10}
 & Train & OOD $\pm15^\circ$ & OOD $\pm30^\circ$ & Train & OOD $\pm15^\circ$ & OOD $\pm30^\circ$ & Train & OOD $\pm15^\circ$ & OOD $\pm30^\circ$ \\
\midrule
SA-DiT & \textbf{52} (\textbf{89}) & \textbf{41} (\textbf{86}) & \textbf{34} (\textbf{81}) & 63 (74) & 53 (67) & 45 (61) & 45 (64) & \textbf{45} (\textbf{62}) & \textbf{41} (\textbf{62}) \\
visuomotor baseline & 38 (84) & 37 (82) & 23 (77) & 45 (63) & 42 (62) & 39 (57) & 34 (50) & 29 (44) & 27 (47) \\
ABC-DiT 200k & 35 (83) & 31 (82) & 23 (76) & 47 (72) & 51 (71) & 38 (59) & \textbf{47} (\textbf{66}) & 39 (61) & 40 (60) \\
ABC-DiT 75k (single-task) & 20 (77) & 19 (72) & 2 (30) & \textbf{77} (\textbf{87}) & \textbf{69} (\textbf{82}) & 13 (24) & 24 (55) & 21 (52) & 7 (31) \\
$\pi_{0.5}$ fine-tuned & 40 (84) & 32 (82) & 28 (80) & 66 (82) & 58 (80) & \textbf{50} (\textbf{72}) & 42 (54) & 40 (50) & 32 (48) \\
MolmoAct2 fine-tuned & 43 (85) & 33 (80) & 6 (58) & 46 (68) & 45 (64) & 41 (58) & 34 (52) & 31 (50) & 23 (43) \\
\bottomrule
\end{tabular}}
\end{table}

\begin{table}[!htbp]
\centering
\caption{Per-direction breakdown for single-task ABC-DiT 75k in ABC-130K simulation: strict success (mean progress) in \%, over 100 episodes per camera pose (200 pooled episodes per $\pm\Delta$ pair). Policies use the official 75k single-task checkpoint on \textsc{PutBottleinBin} and matched 75k scratch runs from the same per-task splits on \textsc{DishRack} and \textsc{MugFlip}. Bold marks the combined $\pm15^\circ$ and $\pm30^\circ$ columns; exact unrounded pooled $\pm15^\circ$/$\pm30^\circ$ strict success is 18.5\%/1.5\% (\textsc{PutBottleinBin}), 69.0\%/12.5\% (\textsc{DishRack}), and 21.0\%/7.0\% (\textsc{MugFlip}).}
\label{tab:abc-dit-single}
\small
\setlength{\tabcolsep}{5pt}
\fitwidth[\textwidth]{%
\begin{tabular}{lccccccc}
\toprule
 & \multirow{2}{*}{Train $0^\circ$} & \multicolumn{3}{c}{OOD $\pm15^\circ$} & \multicolumn{3}{c}{OOD $\pm30^\circ$} \\
\cmidrule(lr){3-5}\cmidrule(lr){6-8}
Task & & $-15^\circ$ & $+15^\circ$ & \textbf{Pooled $\pm15^\circ$} & $-30^\circ$ & $+30^\circ$ & \textbf{Pooled $\pm30^\circ$} \\
\midrule
\textsc{PutBottleinBin} & 20 (77) & 14 (74) & 23 (70) & \textbf{19} (\textbf{72}) & 2 (36) & 1 (24) & \textbf{2} (\textbf{30}) \\
\textsc{DishRack}       & 77 (87) & 66 (80) & 72 (84) & \textbf{69} (\textbf{82}) & 20 (37) & 5 (12) & \textbf{13} (\textbf{24}) \\
\textsc{MugFlip}        & 24 (55) & 20 (51) & 22 (53) & \textbf{21} (\textbf{52}) & 8 (34) & 6 (27) & \textbf{7} (\textbf{31}) \\
\bottomrule
\end{tabular}}
\end{table}

\begin{table}[!htbp]
\centering
\caption{Real-robot ABC tasks: success (progress), both in \%, over 20 episodes per view. OOD is approximately $30^\circ$ from the training view.}
\label{tab:abc-real}
\small
\setlength{\tabcolsep}{5pt}
\fitwidth[\textwidth]{%
\begin{tabular}{lcccccc}
\toprule
\multirow{2}{*}{Method} & \multicolumn{2}{c}{\textsc{PutBottleinBin}} & \multicolumn{2}{c}{\textsc{DishRack}} & \multicolumn{2}{c}{\textsc{MugFlip}} \\
\cmidrule(lr){2-3}\cmidrule(lr){4-5}\cmidrule(lr){6-7}
 & Train & OOD $30^\circ$ & Train & OOD $30^\circ$ & Train & OOD $30^\circ$ \\
\midrule
SA-DiT & \textbf{50} (88) & \textbf{40} (\textbf{82}) & \textbf{60} (67) & 50 (62) & 75 (86) & 65 (81) \\
visuomotor baseline & 40 (84) & 35 (81) & 45 (56) & 35 (49) & 65 (73) & 50 (67) \\
ABC-DiT 200k & 45 (87) & 30 (78) & 50 (63) & 45 (59) & 60 (76) & 50 (69) \\
$\pi_{0.5}$ fine-tuned & \textbf{50} (\textbf{90}) & \textbf{40} (\textbf{82}) & \textbf{60} (\textbf{73}) & \textbf{55} (\textbf{66}) & \textbf{80} (\textbf{93}) & \textbf{70} (\textbf{87}) \\
\bottomrule
\end{tabular}}
\end{table}

\begin{table}[!htbp]\centering\small
\caption{Cross-task camera EEF supervision: success (\%) averaged over three rollout seeds, with target-task action data fixed. Each cell reports Train / Held-out / Overall; bold marks the best value for each metric and task. Camera-wise results are in \cref{app:crossnut-transfer}.}
\label{tab:cross-task-compact}
\setlength{\tabcolsep}{4pt}
\fitwidth[\textwidth]{%
\begin{tabular}{lcccc}
\toprule
Camera-EEF-only supervision & Coffee / Step60-Full & StackThree / Step15-R60 & Kitchen / Step30-Full & ThreePiece / Step15-R120 \\
\midrule
OwnTrain & 98\,/\,70\,/\,78 & 73\,/\,40\,/\,54 & 71\,/\,67\,/\,69 & 92\,/\,16\,/\,77 \\
CrossNut-Other & 98\,/\,70\,/\,78 & \textbf{75}\,/\,48\,/\,59 & \textbf{75}\,/\,\textbf{73}\,/\,\textbf{74} & \textbf{93}\,/\,24\,/\,80 \\
Target-task all views & \textbf{99}\,/\,\textbf{82}\,/\,\textbf{87} & 74\,/\,\textbf{72}\,/\,\textbf{73} & 69\,/\,67\,/\,68 & 90\,/\,\textbf{53}\,/\,\textbf{83} \\
\bottomrule\end{tabular}}
\end{table}

\begin{table}[!htbp]\centering\small
\caption{Step60-Full ablations: success (\%) averaged over three rollout seeds. Action is the fraction of action trajectories retained; the camera EEF pool is fixed. Weights are reported as $(\lambda_{\mathrm{cur}},\lambda_{\mathrm{fut}})$ with default $(0.1,0.1)$. Bold marks column-wise best within each block.}
\label{tab:ablations-compact}
\setlength{\tabcolsep}{5pt}
\begin{tabular}{lccccccc}
\toprule
 & & \multicolumn{3}{c}{Coffee} & \multicolumn{3}{c}{Kitchen} \\
Condition & Action (\%) & Train avg. & Held-out avg. & Overall & Train avg. & Held-out avg. & Overall \\
\midrule
SA-DiT (w/o camera EEF) & 100 & 87 & 53 & 63 & 75 & 41 & 51 \\
Current camera EEF only & 100 & 97 & 79 & 84 & 72 & \textbf{64} & \textbf{66} \\
Future camera EEF only & 100 & 96 & 61 & 71 & \textbf{77} & 36 & 48 \\
Current + future (default) & 100 & \textbf{99} & \textbf{82} & \textbf{87} & 73 & 61 & 64 \\
\midrule
Action-only & 100 & 76 & \textbf{59} & \textbf{64} & \textbf{83} & 39 & \textbf{52} \\
Sequential pose then action & 100 & \textbf{84} & 56 & \textbf{64} & 68 & \textbf{42} & 49 \\
\midrule
SA-DiT (w/o camera EEF) & 50 & 56 & 38 & 43 & \textbf{64} & 28 & 38 \\
EEF-train6 & 50 & \textbf{83} & 60 & 67 & 62 & 31 & 40 \\
EEF-all21 & 50 & 78 & \textbf{68} & \textbf{71} & 63 & \textbf{48} & \textbf{52} \\
\midrule
Weights $(0.01,0.1)$ & 100 & 95 & 63 & 72 & 72 & 48 & 55 \\
Weights $(1,0.1)$ & 100 & 95 & \textbf{85} & \textbf{88} & \textbf{75} & 58 & 63 \\
Weights $(0.1,0.01)$ & 100 & \textbf{98} & 81 & 86 & \textbf{75} & \textbf{64} & \textbf{67} \\
Weights $(0.1,1)$ & 100 & 94 & 75 & 80 & \textbf{75} & 56 & 61 \\
\bottomrule\end{tabular}
\end{table}

\begin{table}[!htbp]
\centering
\caption{RoboSuite cross-embodiment success (\%; three rollout seeds, 50 episodes each). Headers group grippers by arm. Target mean excludes Panda; All tasks averages the three tasks (and all 12 target cells) equally. Bold marks column-wise best results within each block. Model definitions follow the RoboSuite setup in \cref{sec:ce-robosuite-setup}.}
\label{tab:cross-gripper-main}
\small
\setlength{\tabcolsep}{5pt}
\fitwidth[\textwidth]{%
\begin{tabular}{llcccccc}
\toprule
\multirow{2}{*}{Task} & \multirow{2}{*}{Model} & Panda (source) & \multicolumn{2}{c}{IIWA} & \multicolumn{2}{c}{UR5e} & \multirow{2}{*}{Target mean} \\
\cmidrule(lr){3-3}\cmidrule(lr){4-5}\cmidrule(lr){6-7}
 & & Panda gripper & WSG50 & R85 & RG2 & HandE & \\
\midrule
\multirow{4}{*}{Coffee}
 & \textbf{SA-DiT} & 98.7 & 45.3 & 40.0 & \textbf{4.7} & 4.0 & 23.5 \\
 & \textbf{SA-DiT} + wrist camera EEF & \textbf{99.3} & \textbf{48.0} & \textbf{46.7} & 0.7 & \textbf{8.0} & \textbf{25.9} \\
 & visuomotor baseline & 97.3 & 10.7 & 3.3 & 0.7 & 0.0 & 3.7 \\
 & Source-only camera EEF & 97.3 & 3.3 & 0.7 & 0.7 & 0.7 & 1.4 \\
\midrule
\multirow{4}{*}{ThreePiece}
 & \textbf{SA-DiT} & 70.0 & \textbf{42.7} & 32.7 & \textbf{4.0} & \textbf{0.7} & \textbf{20.0} \\
 & \textbf{SA-DiT} + wrist camera EEF & \textbf{72.7} & 42.0 & \textbf{33.3} & 1.3 & 0.0 & 19.2 \\
 & visuomotor baseline & 60.0 & 24.0 & 0.0 & 0.0 & 0.0 & 6.0 \\
 & Source-only camera EEF & 71.3 & 1.3 & 0.0 & 0.0 & 0.0 & 0.3 \\
\midrule
\multirow{4}{*}{StackThree}
 & \textbf{SA-DiT} & 63.3 & 66.7 & 23.3 & 39.3 & 24.0 & 38.3 \\
 & \textbf{SA-DiT} + wrist camera EEF & 72.7 & \textbf{70.7} & \textbf{24.0} & \textbf{44.0} & \textbf{36.7} & \textbf{43.9} \\
 & visuomotor baseline & 64.7 & 52.7 & 11.3 & 32.0 & 12.7 & 27.2 \\
 & Source-only camera EEF & \textbf{74.7} & 54.7 & 0.0 & 20.0 & 5.3 & 20.0 \\
\midrule
\multirow{4}{*}{All tasks}
 & \textbf{SA-DiT} & 77.3 & 51.6 & 32.0 & \textbf{16.0} & 9.6 & 27.3 \\
 & \textbf{SA-DiT} + wrist camera EEF & \textbf{81.6} & \textbf{53.6} & \textbf{34.7} & 15.3 & \textbf{14.9} & \textbf{29.6} \\
 & visuomotor baseline & 74.0 & 29.1 & 4.9 & 10.9 & 4.2 & 12.3 \\
 & Source-only camera EEF & 81.1 & 19.8 & 0.2 & 6.9 & 2.0 & 7.2 \\
\bottomrule
\end{tabular}%
}
\end{table}

\begin{table}[!htbp]
\centering
\caption{RoboTwin cross-embodiment success (\%). For each task, only Aloha supplies action demonstrations while all five embodiments supply action-free camera EEF data. Target mean averages the four novel embodiments (ARX-X5, Piper, UR5, and Franka), excluding Aloha; All tasks averages the two tasks equally. Bold marks the better model per column within each task block.}
\label{tab:ce-robotwin}
\small
\setlength{\tabcolsep}{6pt}
\fitwidth[\textwidth]{%
\begin{tabular}{llcccccc}
\toprule
\multirow{2}{*}{Task} & \multirow{2}{*}{Model} & Source & \multicolumn{4}{c}{Novel target embodiments (no target actions)} & \multirow{2}{*}{Target mean} \\
\cmidrule(lr){3-3}\cmidrule(lr){4-7}
 & & Aloha & ARX-X5 & Piper & UR5 & Franka & \\
\midrule
\multirow{2}{*}{\textsc{LiftPot}}
 & \textbf{SA-DiT} + wrist camera EEF & \textbf{96} & \textbf{96} & \textbf{36} & \textbf{58} & 22 & \textbf{53.0} \\
 & visuomotor baseline & 70 & 74 & 8 & 0 & \textbf{26} & 27.0 \\
\midrule
\multirow{2}{*}{\textsc{PressStapler}}
 & \textbf{SA-DiT} + wrist camera EEF & \textbf{84} & 74 & \textbf{64} & \textbf{77} & \textbf{90} & \textbf{76.3} \\
 & visuomotor baseline & 64 & \textbf{76} & 56 & 68 & 70 & 67.5 \\
\midrule
\multirow{2}{*}{All tasks}
 & \textbf{SA-DiT} + wrist camera EEF & \textbf{90.0} & \textbf{85.0} & \textbf{50.0} & \textbf{67.5} & \textbf{56.0} & \textbf{64.6} \\
 & visuomotor baseline & 67.0 & 75.0 & 32.0 & 34.0 & 48.0 & 47.3 \\
\bottomrule
\end{tabular}%
}
\end{table}

\begin{table}[!htbp]
\centering
\caption{YAM-to-Flexiv and YAM-to-Tianji mean progress (\%) on \textsc{PutBottleinBin} in simulation (100 episodes at the training view) and on real Flexiv hardware; Tianji is evaluated in simulation only. All scores use the same unified official ABC-130K progress rubric~\citep{abc2026} as the YAM evaluations.}
\label{tab:ce-flexiv}
\small
\begin{tabular}{llccc}
\toprule
\multirow{2}{*}{Task} & \multirow{2}{*}{Policy} & \multicolumn{2}{c}{Flexiv} & Tianji \\
\cmidrule(lr){3-4}\cmidrule(lr){5-5}
 & & Sim & Real & Sim \\
\midrule
\multirow{3}{*}{\textsc{PutBottleinBin}}
 & \textbf{SA-DiT} + wrist camera EEF & \textbf{61} & \textbf{45} & \textbf{72} \\
 & visuomotor baseline & 37 & 34 & 36 \\
 & $\pi_{0.5}$ fine-tuned (relative EE) & 42 & 39 & 45 \\
\bottomrule
\end{tabular}
\end{table}

\begin{table}[!htbp]
\centering
\caption{Coffee cross-embodiment success (\%) with current/future camera EEF losses switched on and off in the base SA-DiT model, without the additional wrist camera EEF loss. Target combinations and Target mean follow \cref{tab:cross-gripper-main}.}
\label{tab:cross-gripper-coffee-loss}
\small
\fitwidth[\textwidth]{%
\begin{tabular}{llcccccc}
\toprule
\multirow{2}{*}{Condition} & \multirow{2}{*}{$(\lambda_{\mathrm{cur}},\lambda_{\mathrm{fut}})$} & Panda (source) & \multicolumn{2}{c}{IIWA} & \multicolumn{2}{c}{UR5e} & \multirow{2}{*}{Target mean} \\
\cmidrule(lr){3-3}\cmidrule(lr){4-5}\cmidrule(lr){6-7}
 & & Panda gripper & WSG50 & R85 & RG2 & HandE & \\
\midrule
Current + future (default) & $(0.1,0.1)$ & \textbf{98.7} & \textbf{45.3} & 40.0 & \textbf{4.7} & 4.0 & 23.5 \\
Current camera EEF only & $(0.1,0)$ & 98.0 & 42.0 & \textbf{41.3} & 4.0 & \textbf{14.7} & \textbf{25.5} \\
Future camera EEF only & $(0,0.1)$ & 96.7 & 14.0 & 0.0 & 1.3 & 0.0 & 3.8 \\
\bottomrule
\end{tabular}%
}
\end{table}

\begin{table}[!htbp]
\centering
\caption{Coffee cross-embodiment success (\%) as the current camera EEF weight varies in the base SA-DiT model. We fix $\lambda_{\mathrm{fut}}=0.1$. Target combinations and Target mean follow \cref{tab:cross-gripper-main}.}
\label{tab:cross-gripper-coffee-weight}
\small
\fitwidth[\textwidth]{%
\begin{tabular}{lcccccc}
\toprule
\multirow{2}{*}{$\lambda_{\mathrm{cur}}$} & Panda (source) & \multicolumn{2}{c}{IIWA} & \multicolumn{2}{c}{UR5e} & \multirow{2}{*}{Target mean} \\
\cmidrule(lr){2-2}\cmidrule(lr){3-4}\cmidrule(lr){5-6}
 & Panda gripper & WSG50 & R85 & RG2 & HandE & \\
\midrule
$0.1$ (default) & \textbf{98.7} & 45.3 & 40.0 & 4.7 & \textbf{4.0} & 23.5 \\
$0.01$ & 98.0 & 14.0 & 4.7 & 2.0 & 2.7 & 5.8 \\
$1$ & 98.0 & \textbf{54.7} & \textbf{65.3} & \textbf{7.3} & 0.0 & \textbf{31.8} \\
\bottomrule
\end{tabular}%
}
\end{table}
\FloatBarrier

\clearpage
\section{ABC-130K Action-Data Scale and Camera Diversity}
\label{app:abc-efficiency}

\Cref{tab:abc-data-efficiency} compares model size, action-data scale, and held-out strict success across the ABC-130K baselines. SA-DiT (0.59B parameters) trains per task for 52,750 steps with batch size 1,024 ($\approx 54$\,M action samples) together with the shared object-free MuJoCo camera EEF pool from \cref{app:abc-tcp-data}. Without multi-task action data or VLA pretraining, it exceeds the visuomotor baseline (0.55B), single-task ABC-DiT 75k ($\approx 2.0$B) by 21.4 percentage points in simulation OOD mean (32.7 points at $\pm 30^\circ$), and multi-task ABC-DiT 200k ($\approx 2.0$B, trained across $\approx 200$ tasks with $\approx 1.84$B action samples) in both simulation and real YAM evaluations. It also outperforms fine-tuned MolmoAct2 ($\approx 5.4$B) in simulation and trades wins with fine-tuned $\pi_{0.5}$ ($\approx 3.6$B) across simulation (43.2\% vs.\ 40.0\% OOD) and hardware (51.7\% vs.\ 55.0\% on YAM; 45\% vs.\ 39\% progress on YAM-to-Flexiv).

\begin{table}[!htbp]
\centering
\caption{ABC-130K model size, action-data / pretraining scale, and three-task mean strict success (\%). Sim OOD averages the four held-out offsets ($\pm15^\circ,\pm30^\circ$, 100 episodes/view); Real YAM evaluates $\approx 30^\circ$ (20 episodes/task).}
\label{tab:abc-data-efficiency}
\small
\setlength{\tabcolsep}{5pt}
\fitwidth[\textwidth]{%
\begin{tabular}{llcccc}
\toprule
Method & Params & Action data \& pretraining scale & Sim OOD Mean & Sim $\pm30^\circ$ & Real YAM ($\approx30^\circ$) \\
\midrule
SA-DiT & 0.59B & Single-task ($\approx 54$\,M samples) + camera EEF renders & \textbf{43.2} & \textbf{40.0} & 51.7 \\
visuomotor baseline & 0.55B & Single-task ($\approx 54$\,M samples), action-only & 32.8 & 29.7 & 40.0 \\
ABC-DiT 75k (single-task) & $\approx 2.0$B & Single-task (75k steps), action-only & 21.8 & 7.3 & --- \\
ABC-DiT 200k (multi-task) & $\approx 2.0$B & Full ABC-130K corpus ($\approx 200$ tasks, $\approx 1.84$B samples) & 37.0 & 33.7 & 41.7 \\
MolmoAct2 fine-tuned & $\approx 5.4$B & Large-scale VLM + multi-robot pretrain (incl.\ $\approx 720$\,h YAM) + 30k FT & 29.8 & 23.3 & --- \\
$\pi_{0.5}$ fine-tuned & $\approx 3.6$B & Large-scale VLM + multi-robot pretrain + 30k FT & 40.0 & 36.7 & \textbf{55.0} \\
\bottomrule
\end{tabular}}
\end{table}

To examine why full-corpus multi-task ABC-DiT 200k generalizes substantially better at $\pm 30^\circ$ than single-task ABC-DiT 75k (33.7\% vs.\ 7.3\%), we run a controlled camera-diversity ablation on \textsc{PutBottleinBin} using an action-only policy with a frozen DINOv2-L backbone and no camera EEF loss (\cref{tab:abc-viewdose}). Every run mixes \textsc{PutBottleinBin} with a fixed 2,994-trajectory multi-task pool ($\approx 195$--$197$ tasks) for 115,750 steps while holding task composition fixed and varying only the cameras used in non-bottle trajectories: nominal D405 only (\texttt{v0none}), in-task swaps to ZED~X ($105^\circ$ horizontal FOV, steeper pitch; \texttt{v1zed}) or OAK-1 ($97^\circ$ horizontal FOV, closer mount; \texttt{v2oak}), their natural 456-episode combination (\texttt{v3all}), and 1,934 swapped episodes (\texttt{v4more}). Mean progress is averaged over three checkpoints (80k, 100k, final; 100 simulation episodes per view, $n=87$ for \texttt{v4more}). Swapping 167--456 trajectories to ZED~X or OAK-1 raises $\pm 30^\circ$ progress from 44.0\% to 54.3--63.2\% ($+10.3$ to $+19.2$ percentage points), saturating around 456 episodes. By comparison, tripling nominal D405-only multi-task data from $\approx 3$k to 8,850 trajectories (\texttt{D405-9000}) yields $+9.5$ percentage points ($t=7.8$). Camera diversity in multi-task demonstrations therefore accounts for a large share of cross-view transfer, whereas SA-DiT obtains multi-view geometric diversity from action-free camera EEF renders when demonstrations come from a single camera.

\begin{table}[!htbp]
\centering
\caption{Controlled camera-diversity ablation on ABC-130K \textsc{PutBottleinBin} (frozen DINOv2-L action-only policy, no camera EEF loss, 115,750 steps). Values report official mean progress in \% (bottles in bin / 6) averaged over three checkpoints (80k, 100k, final; 100 episodes/view, $n=87$ for \texttt{v4more}).}
\label{tab:abc-viewdose}
\small
\setlength{\tabcolsep}{5pt}
\fitwidth[\textwidth]{%
\begin{tabular}{llccc}
\toprule
Condition & Non-nominal camera episodes (in 2,994-traj pool) & Train $0^\circ$ & OOD $\pm30^\circ$ & Paired $\Delta \pm30^\circ$ ($t$-stat) \\
\midrule
\texttt{v0none} & 0 non-nominal (D405 nominal only) & 74.3 (4.46) & 44.0 (2.64) & --- \\
\texttt{v1zed}  & 289 ZED~X (OAK $\to$ D405) & 76.3 (4.58) & 54.3 (3.26) & $+10.3$\,pp ($+0.62$, $t=7.3$) \\
\texttt{v2oak}  & 167 OAK-1 (ZED $\to$ D405) & 78.3 (4.70) & \textbf{63.2} (\textbf{3.79}) & $\mathbf{+19.2}$\,pp ($\mathbf{+1.15}$, $t=13.8$) \\
\texttt{v3all}  & 456 natural mix (289 ZED~X + 167 OAK-1) & \textbf{79.2} (\textbf{4.75}) & 60.7 (3.64) & $+16.7$\,pp ($+1.00$, $t=13.8$) \\
\texttt{v4more} & 1,934 swapped (1,190 ZED~X + 744 OAK-1; $n=87$) & 72.8 (4.37) & 60.5 (3.63) & $+16.5$\,pp ($+0.99$, $t=10.9$) \\
\bottomrule
\end{tabular}}
\end{table}
\FloatBarrier

\input{generated/compact_result_figures.tex}
\input{generated/hist1_nowrist_results_tables.tex}
\input{generated/coffee_hist1_core_appendix.tex}

\input{generated/kitchen_hist1_core_appendix.tex}

\input{generated/hist1_sparseaz_followup_appendix.tex}
\input{generated/hist1_crossnut_transfer_appendix.tex}

\end{document}

%% file: generated/compact_result_figures.tex
\noindent\begin{minipage}{\linewidth}
\section{Camera-Wise Result Plots}
\label{app:result-plots}
Detailed camera-wise results complement the main-text bar charts and \cref{app:main-tables} summary tables.

\begin{center}
    \centering
    \includegraphics[width=0.96\linewidth,height=0.68\textheight,keepaspectratio]{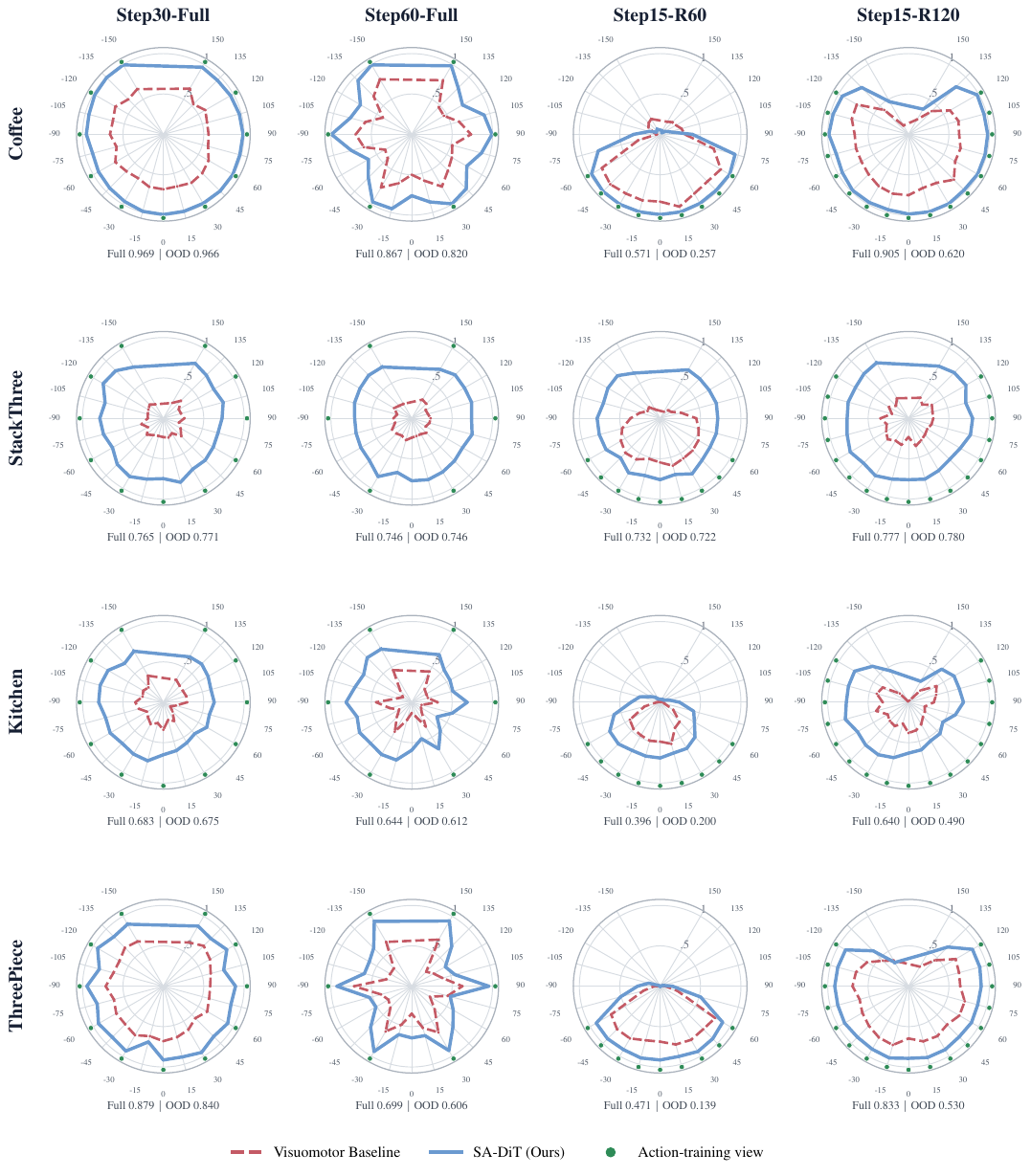}
    \captionof{figure}{SA-DiT (blue, solid) versus the Visuomotor Baseline (crimson, dashed) in all 16 RoboSuite task--protocol settings. Rows are tasks and columns are protocols; green rim markers indicate training views. Each point is the success rate at one camera, averaged over three rollout seeds with 50 episodes each. Panel annotations give the full-ring and OOD success of SA-DiT. Per-camera values and seed statistics are in \cref{app:hist1-results}.}
    \label{fig:hist1-ringmap}
\end{center}\end{minipage}

\begin{center}\centering
\includegraphics[width=0.96\linewidth,height=0.68\textheight,keepaspectratio]{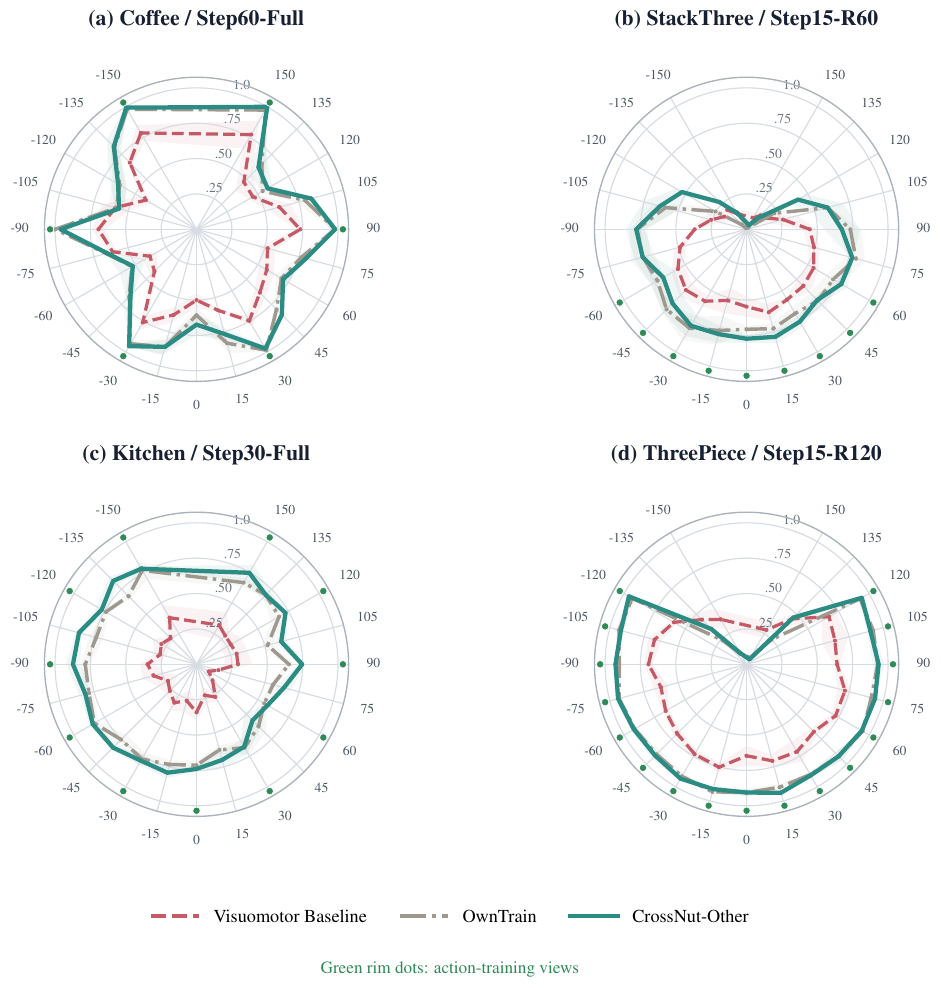}
\captionof{figure}{Cross-task camera EEF supervision in four task--protocol settings. OwnTrain adds target-task camera EEF labels at the training views only; CrossNut-Other replaces them with NutAssembly camera EEF labels at the held-out angles. Both keep the target task's action and camera EEF supervision at the training views and use the final network. The Visuomotor Baseline is shown for reference. Curves show per-camera mean success over three rollout seeds, and bands show $\pm1$ standard deviation; green rim markers indicate training views.}
\label{fig:crossnut-transfer}\end{center}

\begin{center}\centering
\includegraphics[width=0.96\linewidth,height=0.68\textheight,keepaspectratio]{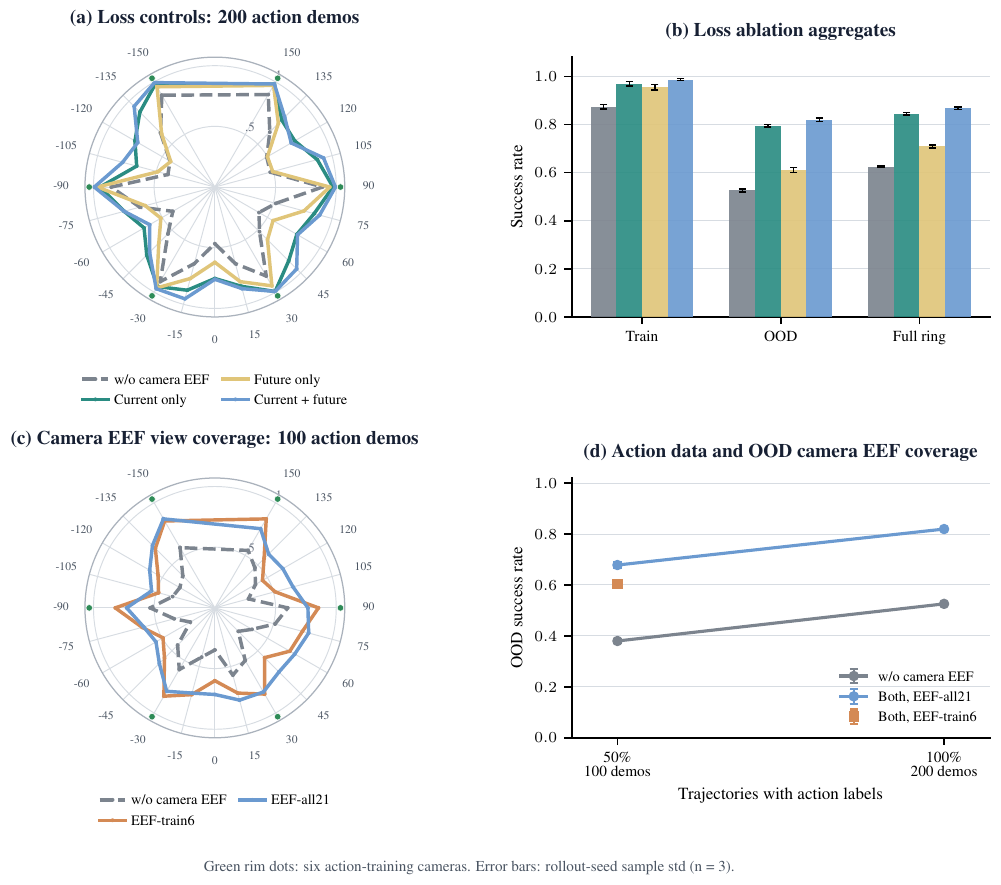}
\captionof{figure}{Coffee Step60-Full controls on the final network. (a,b) Current- and future-camera-EEF losses switched on and off independently, with 200 action trajectories. (c) Camera EEF view coverage with 100 action trajectories: matched SA-DiT (w/o camera EEF) control, camera EEF labels at the six training views (EEF-train6), and at all 21 views (EEF-all21). (d) Held-out success at 50\% and 100\% of the action data; EEF-train6 is measured only at 50\%. Green rim markers indicate the six training views. Ring curves show per-camera means; error bars show the standard deviation over three rollout seeds.}
\label{fig:coffee-core}\end{center}

\begin{center}\centering
\includegraphics[width=0.96\linewidth,height=0.68\textheight,keepaspectratio]{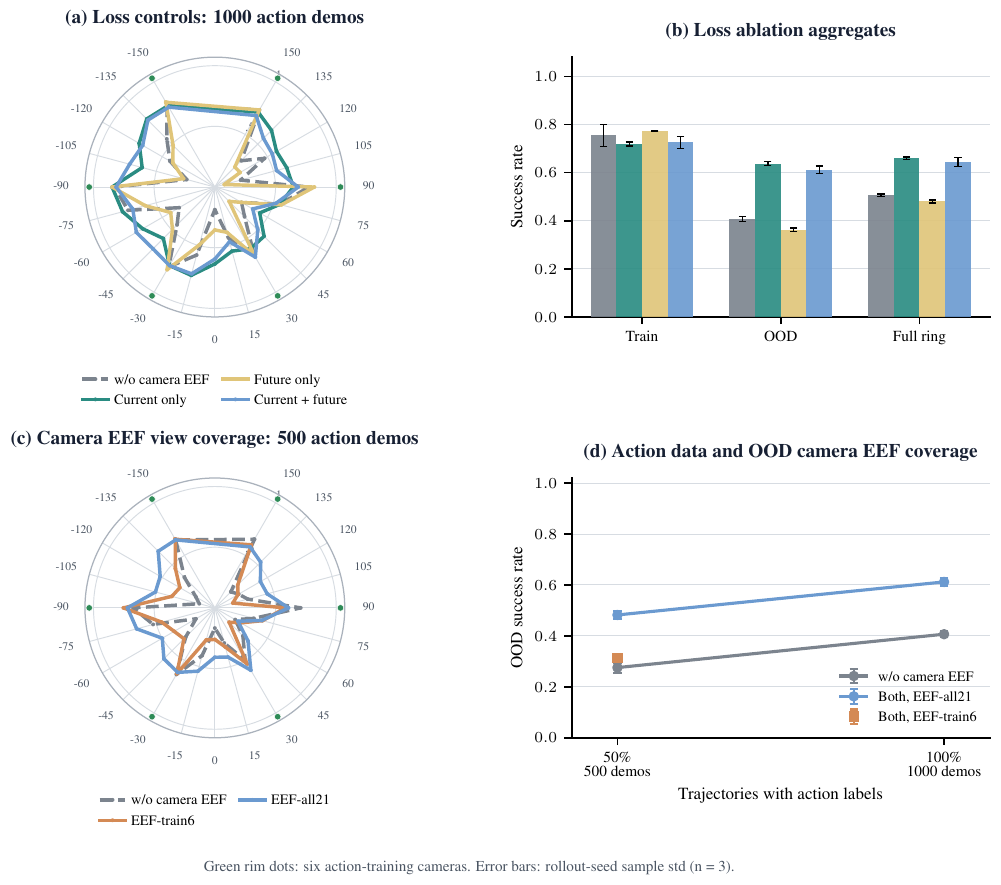}
\captionof{figure}{Kitchen Step60-Full controls on the final network, with the same layout as \cref{fig:coffee-core}: (a,b) pose losses with 1000 action trajectories; (c) camera EEF view coverage with 500 action trajectories; (d) held-out success at 50\% and 100\% of the action data. Unlike on Coffee, the current-camera-EEF loss alone outperforms the default combination of both losses.}
\label{fig:kitchen-core}\end{center}

\begin{center}\centering
\includegraphics[width=0.96\linewidth,height=0.68\textheight,keepaspectratio]{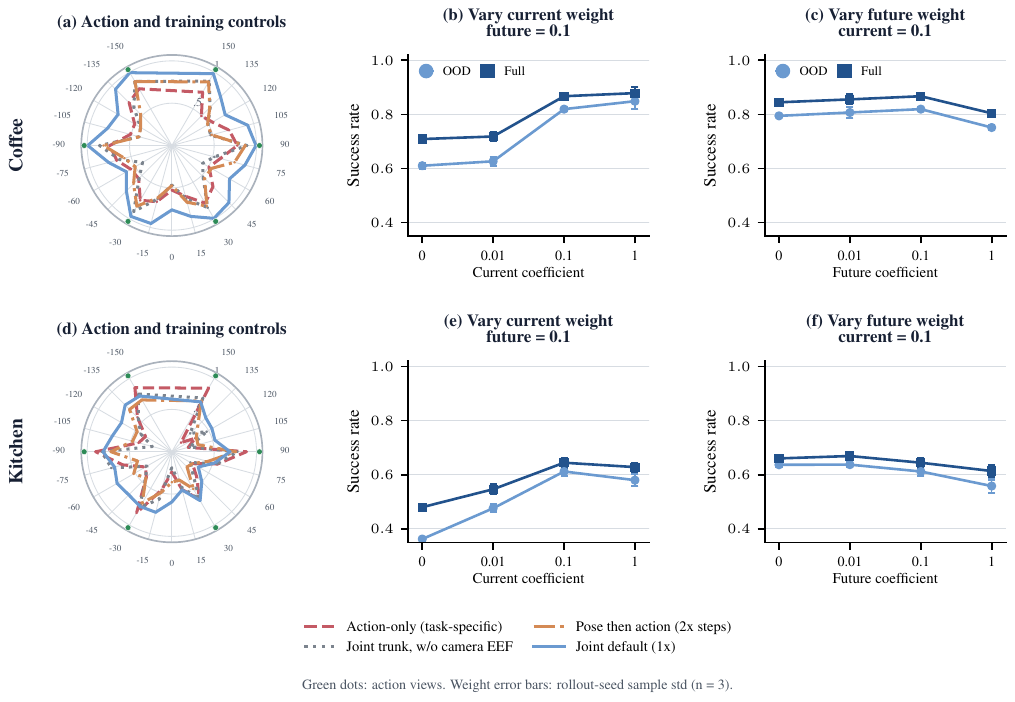}
\captionof{figure}{Architecture, training schedule, and loss weights on Coffee (top) and Kitchen (bottom), Step60-Full. (a,d) Per-camera success of the Action-only model, the matched SA-DiT (w/o camera EEF) control, sequential training (pose first, then action; twice the optimizer steps), and the default joint training. The Coffee Action-only model feeds backbone tokens directly to the action expert; the Kitchen one keeps a per-camera trunk without joint attention. (b,c,e,f) Full-ring and held-out success as the current or the future weight varies with the other fixed at $0.1$; error bars show the standard deviation over three rollout seeds.}
\label{fig:sparseaz-followup}\end{center}
\FloatBarrier

%% file: generated/hist1_nowrist_results_tables.tex
\section{Final-Recipe Results and Reproducibility}
\label{app:hist1-results}
All table success rates are percentages; standard deviations are in percentage points.
The final recipe uses one synchronized external/wrist frame, a joint trunk, external-only current/future camera EEF supervision, and weights $0.1/0.1$ throughout. We compare it with the Visuomotor Baseline across all 16 task--protocol settings (21 cameras, three rollout seeds, and 50 episodes per camera and seed; 50,400 episodes in total). Each setting uses one trained checkpoint.
\subsection{Aggregate Comparison and Full-Ring Seed Variation}
We report per-view means and seed-level full-ring scores across the three rollout seeds; full-ring sample standard deviations measure rollout variation of a single policy. Visuomotor Baseline columns report means across rollout seeds. Task means weight the four protocols equally, and Macro weights all 16 settings equally; dashes mark summary rows where seed-level breakdowns are omitted.
\begingroup\small\begin{center}\begin{minipage}{\linewidth}\centering
\captionof{table}{RoboSuite success (\%) by task and protocol. Seed columns report full-ring success; uncertainty is sample std across three rollout seeds. Bold marks the higher method in each OOD and full-ring pair.}
\label{tab:hist1-task-summary}
\fitwidth[0.90\textwidth]{\begin{tabular}{llrrrrrrrr}
\toprule & & \multicolumn{3}{c}{Final full-ring seeds} & Final & \multicolumn{2}{c}{OOD} & \multicolumn{2}{c}{Full ring} \\
Task & Protocol & $s_{42}$ & $s_{43}$ & $s_{44}$ & Train & \shortstack{Visuomotor\\Baseline} & Final & \shortstack{Visuomotor\\Baseline} & Final $\pm$ std \\
\midrule
Coffee & Step30-Full & 97 & 96 & 98 & 97 & 62 & \textbf{97} & 64 & {\boldmath$97\pm1$} \\
 & Step60-Full & 86 & 86 & 87 & 99 & 54 & \textbf{82} & 60 & {\boldmath$87\pm1$} \\
 & Step15-R60 & 57 & 57 & 57 & 99 & 24 & \textbf{26} & 50 & {\boldmath$57\pm0$} \\
 & Step15-R120 & 91 & 91 & 90 & 97 & 29 & \textbf{62} & 62 & {\boldmath$90\pm0$} \\
Coffee & Mean & -- & -- & -- & 98 & 42 & \textbf{67} & 59 & \textbf{83} \\
\midrule
StackThree & Step30-Full & 76 & 76 & 78 & 76 & 25 & \textbf{77} & 24 & {\boldmath$76\pm1$} \\
 & Step60-Full & 74 & 75 & 75 & 75 & 23 & \textbf{75} & 23 & {\boldmath$75\pm1$} \\
 & Step15-R60 & 73 & 76 & 71 & 74 & 27 & \textbf{72} & 40 & {\boldmath$73\pm2$} \\
 & Step15-R120 & 76 & 79 & 78 & 78 & 26 & \textbf{78} & 30 & {\boldmath$78\pm1$} \\
StackThree & Mean & -- & -- & -- & 76 & 25 & \textbf{76} & 29 & \textbf{76} \\
\midrule
Kitchen & Step30-Full & 69 & 67 & 69 & 69 & 25 & \textbf{68} & 27 & {\boldmath$68\pm1$} \\
 & Step60-Full & 63 & 64 & 66 & 73 & 19 & \textbf{61} & 25 & {\boldmath$64\pm2$} \\
 & Step15-R60 & 38 & 40 & 41 & 66 & 4 & \textbf{20} & 20 & {\boldmath$40\pm1$} \\
 & Step15-R120 & 63 & 64 & 65 & 68 & 10 & \textbf{49} & 28 & {\boldmath$64\pm1$} \\
Kitchen & Mean & -- & -- & -- & 69 & 14 & \textbf{49} & 25 & \textbf{59} \\
\midrule
ThreePiece & Step30-Full & 89 & 89 & 87 & 92 & 64 & \textbf{84} & 64 & {\boldmath$88\pm1$} \\
 & Step60-Full & 69 & 70 & 70 & 93 & 37 & \textbf{61} & 45 & {\boldmath$70\pm0$} \\
 & Step15-R60 & 47 & 48 & 46 & 91 & 5 & \textbf{14} & 35 & {\boldmath$47\pm1$} \\
 & Step15-R120 & 83 & 83 & 83 & 90 & 39 & \textbf{53} & 62 & {\boldmath$83\pm0$} \\
ThreePiece & Mean & -- & -- & -- & 92 & 36 & \textbf{53} & 52 & \textbf{72} \\
\midrule
Macro & All settings & -- & -- & -- & 84 & 30 & \textbf{61} & 41 & \textbf{72} \\
\bottomrule\end{tabular}}\end{minipage}\end{center}\endgroup
\subsection{Configuration and Implementation}
All conditions use one frame, joint camera attention, external-only current/future camera EEF supervision, and weights $0.1/0.1$. The camera-EEF-only stream supplies current-pose supervision; the action stream supplies action and current/future pose losses. Pose predictions do not directly condition the cross-view action expert.
\subsection{Coffee: All 21 Camera Means}
Gray cells denote held-out action views. Every camera mean averages the same three rollout seeds, each with 50 episodes. The second angular block includes Train/OOD/Full aggregates. Only the final recipe is shown.
\begingroup\fontsize{8}{9.5}\selectfont\setlength{\tabcolsep}{2.5pt}\begin{center}\begin{minipage}{\linewidth}\centering\fitwidth[\textwidth]{\begin{tabular}{l*{11}{r}}
\toprule Protocol & -150 & -135 & -120 & -105 & -90 & -75 & -60 & -45 & -30 & -15 & +0 \\
\midrule
Step30-Full & 99 & \cellcolor{gray!15}99 & 98 & \cellcolor{gray!15}95 & 95 & \cellcolor{gray!15}91 & 93 & \cellcolor{gray!15}94 & 96 & \cellcolor{gray!15}99 & 99 \\
Step60-Full & 99 & \cellcolor{gray!15}94 & \cellcolor{gray!15}73 & \cellcolor{gray!15}79 & 99 & \cellcolor{gray!15}77 & \cellcolor{gray!15}62 & \cellcolor{gray!15}76 & 97 & \cellcolor{gray!15}95 & \cellcolor{gray!15}76 \\
Step15-R60 & \cellcolor{gray!15}7 & \cellcolor{gray!15}6 & \cellcolor{gray!15}5 & \cellcolor{gray!15}14 & \cellcolor{gray!15}33 & \cellcolor{gray!15}79 & 98 & 100 & 100 & 99 & 99 \\
Step15-R120 & \cellcolor{gray!15}47 & \cellcolor{gray!15}82 & 95 & 97 & 99 & 93 & 95 & 98 & 97 & 97 & 99 \\
\bottomrule\end{tabular}}\end{minipage}\end{center}\endgroup\medskip
\begingroup\fontsize{8}{9.5}\selectfont\setlength{\tabcolsep}{2.5pt}\begin{center}\begin{minipage}{\linewidth}\centering\fitwidth[\textwidth]{\begin{tabular}{l*{13}{r}}
\toprule Protocol & +15 & +30 & +45 & +60 & +75 & +90 & +105 & +120 & +135 & +150 & Train & OOD & Full \\
\midrule
Step30-Full & \cellcolor{gray!15}99 & 99 & \cellcolor{gray!15}99 & 99 & \cellcolor{gray!15}98 & 99 & \cellcolor{gray!15}97 & 96 & \cellcolor{gray!15}95 & 96 & 97 & \cellcolor{gray!15}97 & 97 \\
Step60-Full & \cellcolor{gray!15}87 & 99 & \cellcolor{gray!15}95 & \cellcolor{gray!15}79 & \cellcolor{gray!15}89 & 99 & \cellcolor{gray!15}93 & \cellcolor{gray!15}73 & \cellcolor{gray!15}81 & 98 & 99 & \cellcolor{gray!15}82 & 87 \\
Step15-R60 & 99 & 99 & 98 & 99 & \cellcolor{gray!15}96 & \cellcolor{gray!15}40 & \cellcolor{gray!15}12 & \cellcolor{gray!15}7 & \cellcolor{gray!15}3 & \cellcolor{gray!15}5 & 99 & \cellcolor{gray!15}26 & 57 \\
Step15-R120 & 99 & 99 & 97 & 99 & 98 & 98 & 97 & 98 & \cellcolor{gray!15}83 & \cellcolor{gray!15}36 & 97 & \cellcolor{gray!15}62 & 90 \\
\bottomrule\end{tabular}}\end{minipage}\end{center}\endgroup\medskip

\subsection{StackThree: All 21 Camera Means}
Gray cells denote held-out action views. Every camera mean averages the same three rollout seeds, each with 50 episodes. The second angular block includes Train/OOD/Full aggregates. Only the final recipe is shown.
\begingroup\fontsize{8}{9.5}\selectfont\setlength{\tabcolsep}{2.5pt}\begin{center}\begin{minipage}{\linewidth}\centering\fitwidth[\textwidth]{\begin{tabular}{l*{11}{r}}
\toprule Protocol & -150 & -135 & -120 & -105 & -90 & -75 & -60 & -45 & -30 & -15 & +0 \\
\midrule
Step30-Full & 73 & \cellcolor{gray!15}83 & 86 & \cellcolor{gray!15}75 & 79 & \cellcolor{gray!15}77 & 73 & \cellcolor{gray!15}81 & 83 & \cellcolor{gray!15}78 & 75 \\
Step60-Full & 73 & \cellcolor{gray!15}75 & \cellcolor{gray!15}74 & \cellcolor{gray!15}73 & 71 & \cellcolor{gray!15}71 & \cellcolor{gray!15}73 & \cellcolor{gray!15}74 & 83 & \cellcolor{gray!15}69 & \cellcolor{gray!15}77 \\
Step15-R60 & \cellcolor{gray!15}65 & \cellcolor{gray!15}75 & \cellcolor{gray!15}75 & \cellcolor{gray!15}73 & \cellcolor{gray!15}78 & \cellcolor{gray!15}78 & 77 & 69 & 78 & 73 & 76 \\
Step15-R120 & \cellcolor{gray!15}79 & \cellcolor{gray!15}78 & 76 & 77 & 76 & 79 & 83 & 79 & 82 & 78 & 76 \\
\bottomrule\end{tabular}}\end{minipage}\end{center}\endgroup\medskip
\begingroup\fontsize{8}{9.5}\selectfont\setlength{\tabcolsep}{2.5pt}\begin{center}\begin{minipage}{\linewidth}\centering\fitwidth[\textwidth]{\begin{tabular}{l*{13}{r}}
\toprule Protocol & +15 & +30 & +45 & +60 & +75 & +90 & +105 & +120 & +135 & +150 & Train & OOD & Full \\
\midrule
Step30-Full & \cellcolor{gray!15}82 & 73 & \cellcolor{gray!15}73 & 71 & \cellcolor{gray!15}70 & 73 & \cellcolor{gray!15}77 & 72 & \cellcolor{gray!15}75 & 79 & 76 & \cellcolor{gray!15}77 & 76 \\
Step60-Full & \cellcolor{gray!15}79 & 77 & \cellcolor{gray!15}75 & \cellcolor{gray!15}73 & \cellcolor{gray!15}77 & 74 & \cellcolor{gray!15}77 & \cellcolor{gray!15}75 & \cellcolor{gray!15}76 & 70 & 75 & \cellcolor{gray!15}75 & 75 \\
Step15-R60 & 72 & 79 & 73 & 71 & \cellcolor{gray!15}72 & \cellcolor{gray!15}71 & \cellcolor{gray!15}72 & \cellcolor{gray!15}70 & \cellcolor{gray!15}69 & \cellcolor{gray!15}69 & 74 & \cellcolor{gray!15}72 & 73 \\
Step15-R120 & 78 & 75 & 72 & 74 & 79 & 79 & 73 & 82 & \cellcolor{gray!15}80 & \cellcolor{gray!15}75 & 78 & \cellcolor{gray!15}78 & 78 \\
\bottomrule\end{tabular}}\end{minipage}\end{center}\endgroup\medskip

\subsection{Kitchen: All 21 Camera Means}
Gray cells denote held-out action views. Every camera mean averages the same three rollout seeds, each with 50 episodes. The second angular block includes Train/OOD/Full aggregates. Only the final recipe is shown.
\begingroup\fontsize{8}{9.5}\selectfont\setlength{\tabcolsep}{2.5pt}\begin{center}\begin{minipage}{\linewidth}\centering\fitwidth[\textwidth]{\begin{tabular}{l*{11}{r}}
\toprule Protocol & -150 & -135 & -120 & -105 & -90 & -75 & -60 & -45 & -30 & -15 & +0 \\
\midrule
Step30-Full & 73 & \cellcolor{gray!15}68 & 79 & \cellcolor{gray!15}81 & 80 & \cellcolor{gray!15}74 & 76 & \cellcolor{gray!15}72 & 74 & \cellcolor{gray!15}75 & 65 \\
Step60-Full & 76 & \cellcolor{gray!15}78 & \cellcolor{gray!15}69 & \cellcolor{gray!15}73 & 81 & \cellcolor{gray!15}70 & \cellcolor{gray!15}75 & \cellcolor{gray!15}72 & 75 & \cellcolor{gray!15}74 & \cellcolor{gray!15}59 \\
Step15-R60 & \cellcolor{gray!15}5 & \cellcolor{gray!15}9 & \cellcolor{gray!15}14 & \cellcolor{gray!15}26 & \cellcolor{gray!15}36 & \cellcolor{gray!15}59 & 72 & 73 & 69 & 69 & 69 \\
Step15-R120 & \cellcolor{gray!15}45 & \cellcolor{gray!15}63 & 77 & 77 & 77 & 81 & 73 & 75 & 75 & 71 & 63 \\
\bottomrule\end{tabular}}\end{minipage}\end{center}\endgroup\medskip
\begingroup\fontsize{8}{9.5}\selectfont\setlength{\tabcolsep}{2.5pt}\begin{center}\begin{minipage}{\linewidth}\centering\fitwidth[\textwidth]{\begin{tabular}{l*{13}{r}}
\toprule Protocol & +15 & +30 & +45 & +60 & +75 & +90 & +105 & +120 & +135 & +150 & Train & OOD & Full \\
\midrule
Step30-Full & \cellcolor{gray!15}62 & 58 & \cellcolor{gray!15}55 & 62 & \cellcolor{gray!15}59 & 63 & \cellcolor{gray!15}61 & 64 & \cellcolor{gray!15}67 & 65 & 69 & \cellcolor{gray!15}68 & 68 \\
Step60-Full & \cellcolor{gray!15}47 & 67 & \cellcolor{gray!15}50 & \cellcolor{gray!15}36 & \cellcolor{gray!15}52 & 69 & \cellcolor{gray!15}53 & \cellcolor{gray!15}55 & \cellcolor{gray!15}57 & 68 & 73 & \cellcolor{gray!15}61 & 64 \\
Step15-R60 & 65 & 66 & 61 & 49 & \cellcolor{gray!15}43 & \cellcolor{gray!15}24 & \cellcolor{gray!15}11 & \cellcolor{gray!15}5 & \cellcolor{gray!15}5 & \cellcolor{gray!15}4 & 66 & \cellcolor{gray!15}20 & 40 \\
Step15-R120 & 61 & 55 & 55 & 49 & 60 & 68 & 65 & 65 & \cellcolor{gray!15}58 & \cellcolor{gray!15}30 & 68 & \cellcolor{gray!15}49 & 64 \\
\bottomrule\end{tabular}}\end{minipage}\end{center}\endgroup\medskip

\subsection{ThreePiece: All 21 Camera Means}
Gray cells denote held-out action views. Every camera mean averages the same three rollout seeds, each with 50 episodes. The second angular block includes Train/OOD/Full aggregates. Only the final recipe is shown.
\begingroup\fontsize{8}{9.5}\selectfont\setlength{\tabcolsep}{2.5pt}\begin{center}\begin{minipage}{\linewidth}\centering\fitwidth[\textwidth]{\begin{tabular}{l*{11}{r}}
\toprule Protocol & -150 & -135 & -120 & -105 & -90 & -75 & -60 & -45 & -30 & -15 & +0 \\
\midrule
Step30-Full & 89 & \cellcolor{gray!15}87 & 94 & \cellcolor{gray!15}82 & 95 & \cellcolor{gray!15}85 & 93 & \cellcolor{gray!15}89 & 93 & \cellcolor{gray!15}71 & 91 \\
Step60-Full & 93 & \cellcolor{gray!15}67 & \cellcolor{gray!15}61 & \cellcolor{gray!15}61 & 93 & \cellcolor{gray!15}54 & \cellcolor{gray!15}51 & \cellcolor{gray!15}72 & 93 & \cellcolor{gray!15}62 & \cellcolor{gray!15}64 \\
Step15-R60 & \cellcolor{gray!15}0 & \cellcolor{gray!15}0 & \cellcolor{gray!15}2 & \cellcolor{gray!15}15 & \cellcolor{gray!15}28 & \cellcolor{gray!15}51 & 91 & 92 & 91 & 92 & 91 \\
Step15-R120 & \cellcolor{gray!15}34 & \cellcolor{gray!15}62 & 90 & 91 & 91 & 91 & 91 & 89 & 90 & 92 & 89 \\
\bottomrule\end{tabular}}\end{minipage}\end{center}\endgroup\medskip
\begingroup\fontsize{8}{9.5}\selectfont\setlength{\tabcolsep}{2.5pt}\begin{center}\begin{minipage}{\linewidth}\centering\fitwidth[\textwidth]{\begin{tabular}{l*{13}{r}}
\toprule Protocol & +15 & +30 & +45 & +60 & +75 & +90 & +105 & +120 & +135 & +150 & Train & OOD & Full \\
\midrule
Step30-Full & \cellcolor{gray!15}91 & 95 & \cellcolor{gray!15}88 & 92 & \cellcolor{gray!15}87 & 89 & \cellcolor{gray!15}77 & 91 & \cellcolor{gray!15}83 & 86 & 92 & \cellcolor{gray!15}84 & 88 \\
Step60-Full & \cellcolor{gray!15}63 & 92 & \cellcolor{gray!15}72 & \cellcolor{gray!15}59 & \cellcolor{gray!15}49 & 95 & \cellcolor{gray!15}55 & \cellcolor{gray!15}48 & \cellcolor{gray!15}70 & 93 & 93 & \cellcolor{gray!15}61 & 70 \\
Step15-R60 & 90 & 93 & 92 & 89 & \cellcolor{gray!15}52 & \cellcolor{gray!15}15 & \cellcolor{gray!15}4 & \cellcolor{gray!15}1 & \cellcolor{gray!15}0 & \cellcolor{gray!15}0 & 91 & \cellcolor{gray!15}14 & 47 \\
Step15-R120 & 91 & 91 & 89 & 90 & 89 & 90 & 91 & 91 & \cellcolor{gray!15}69 & \cellcolor{gray!15}47 & 90 & \cellcolor{gray!15}53 & 83 \\
\bottomrule\end{tabular}}\end{minipage}\end{center}\endgroup\medskip

%% file: generated/coffee_hist1_core_appendix.tex
\section{Coffee Loss and Data Coverage on the Fixed Network}
\label{app:coffee-core}
All table success rates are percentages; standard deviations are in percentage points.
All seven Coffee Step60-Full conditions retain the final single-frame joint trunk, paired external/wrist RGB, both pose heads, external-only current/future targets, and the action expert. One training seed (42) is used per condition; each checkpoint completes 300 epochs and 12,900 optimizer steps. State-dictionary names, shapes, and dtypes are identical across checkpoints. The full-action, both-loss row reuses the primary-matrix checkpoint. Coefficients are $\lambda_{\mathrm{cur}},\lambda_{\mathrm{fut}}\in\{0,0.1\}$.
Each condition covers 21 cameras and rollout seeds 42/43/44 with 50 episodes per camera--seed cell: 441 cells and 22,050 episodes in total. Train uses $\{-150,-90,-30,30,90,150\}^{\circ}$; OOD uses the other 15 cameras. Every score below is computed from complete raw episode metrics. Standard deviations are sample std over rollout seeds from a single training run, not training-run uncertainty.
\subsection{Aggregate Outcomes}
\begin{center}\begin{minipage}{\linewidth}\centering\small
\captionof{table}{Coffee Step60-Full success (\%). Action counts labeled trajectories; the camera EEF pool is fixed at 200 trajectories. Full recipe uses EEF-all21. Bold marks column-wise best within each block.}
\label{tab:coffee-core-aggregate}
\begin{tabular}{lrrcrrr}\toprule Condition & Action & EEF views & Cur./Fut. & Train & OOD & Full ring \\
\midrule
w/o camera EEF & 200 & 21 & 0/0 & $87\pm1$ & $53\pm1$ & $62\pm0$ \\
Current only & 200 & 21 & 0.1/0 & $97\pm1$ & $80\pm0$ & $84\pm1$ \\
Future only & 200 & 21 & 0/0.1 & $96\pm1$ & $61\pm1$ & $71\pm1$ \\
Full recipe & 200 & 21 & 0.1/0.1 & {\boldmath$99\pm0$} & {\boldmath$82\pm1$} & {\boldmath$87\pm1$} \\
\midrule
w/o camera EEF & 100 & 21 & 0/0 & $56\pm2$ & $38\pm1$ & $43\pm1$ \\
Both, EEF-train6 & 100 & 6 & 0.1/0.1 & {\boldmath$83\pm3$} & $60\pm1$ & $67\pm0$ \\
Both, EEF-all21 & 100 & 21 & 0.1/0.1 & $78\pm1$ & {\boldmath$68\pm1$} & {\boldmath$71\pm1$} \\
\bottomrule\end{tabular}\end{minipage}\end{center}
\paragraph{Action subsets and coverage control.} The 100-action trajectory subset is selected with subset seed 42 and is nested in the full 200-action set. EEF-train6 and EEF-all21 retain the same 200-trajectory spatial-data pool; only the external-camera sampling set changes. The action loader always samples six action-training views. Future camera EEF targets remain restricted to the action loader. Wrist RGB is present in every condition. The w/o camera EEF control retains the paired camera EEF loader and all modules, while disabling both pose-loss terms. Action-normalizer statistics use only selected action trajectories; the state statistics may use the fixed full spatial-data pool.
\paragraph{Evaluation.} We use the final checkpoint, exact dataset camera poses, checkpoint action normalization, and a 450-step episode limit. Each condition uses one trained policy; standard deviations describe rollout variation.
\subsection{Full-Ring Scores by Rollout Seed}
\begin{center}\begin{minipage}{\linewidth}\centering\small
\begin{tabular}{lrrr}\toprule Condition & Seed 42 & Seed 43 & Seed 44 \\
\midrule
100\%: w/o camera EEF & 63 & 63 & 62 \\
100\%: current & 85 & 84 & 85 \\
100\%: future & 72 & 70 & 71 \\
100\%: both & 86 & 86 & 87 \\
50\%: w/o camera EEF & 44 & 43 & 42 \\
50\%: EEF-train6 & 67 & 67 & 66 \\
50\%: EEF-all21 & 70 & 72 & 71 \\
\bottomrule\end{tabular}\end{minipage}\end{center}

\subsection{All 21 Camera Outcomes}
\label{app:coffee-core-views}
All table success rates are percentages; standard deviations are in percentage points.
Every cell is mean$\pm$sample std across rollout seeds 42/43/44 (50 episodes per seed). Gray columns are held out from action training. Both angular blocks use the same seven checkpoints as \cref{tab:coffee-core-aggregate}.
\begingroup\fontsize{7.3}{9.3}\selectfont\setlength{\tabcolsep}{3pt}\renewcommand{\arraystretch}{1.18}
\begin{center}\begin{minipage}{\linewidth}\centering\par\medskip\noindent\textbf{Negative azimuths}\par\smallskip\fitwidth[0.90\linewidth]{\begin{tabular}{l*{10}{r}}
\toprule Condition & -150 & \cellcolor{gray!15}-135 & \cellcolor{gray!15}-120 & \cellcolor{gray!15}-105 & -90 & \cellcolor{gray!15}-75 & \cellcolor{gray!15}-60 & \cellcolor{gray!15}-45 & -30 & \cellcolor{gray!15}-15 \\
\midrule
100\%: w/o camera EEF & $87\pm1$ & \cellcolor{gray!15}$63\pm5$ & \cellcolor{gray!15}$43\pm3$ & \cellcolor{gray!15}$40\pm4$ & $85\pm2$ & \cellcolor{gray!15}$64\pm4$ & \cellcolor{gray!15}$40\pm2$ & \cellcolor{gray!15}$55\pm8$ & $90\pm2$ & \cellcolor{gray!15}$65\pm3$ \\
100\%: current & $98\pm2$ & \cellcolor{gray!15}$87\pm3$ & \cellcolor{gray!15}$76\pm5$ & \cellcolor{gray!15}$67\pm10$ & $95\pm1$ & \cellcolor{gray!15}$77\pm1$ & \cellcolor{gray!15}$67\pm2$ & \cellcolor{gray!15}$79\pm6$ & $95\pm3$ & \cellcolor{gray!15}$88\pm2$ \\
100\%: future & $95\pm2$ & \cellcolor{gray!15}$62\pm2$ & \cellcolor{gray!15}$42\pm2$ & \cellcolor{gray!15}$49\pm5$ & $97\pm1$ & \cellcolor{gray!15}$59\pm3$ & \cellcolor{gray!15}$51\pm3$ & \cellcolor{gray!15}$65\pm2$ & $96\pm0$ & \cellcolor{gray!15}$78\pm4$ \\
100\%: both & $99\pm1$ & \cellcolor{gray!15}$94\pm0$ & \cellcolor{gray!15}$73\pm1$ & \cellcolor{gray!15}$79\pm10$ & $99\pm1$ & \cellcolor{gray!15}$77\pm5$ & \cellcolor{gray!15}$62\pm5$ & \cellcolor{gray!15}$76\pm6$ & $97\pm2$ & \cellcolor{gray!15}$95\pm2$ \\
50\%: w/o camera EEF & $57\pm8$ & \cellcolor{gray!15}$37\pm3$ & \cellcolor{gray!15}$33\pm4$ & \cellcolor{gray!15}$36\pm5$ & $53\pm1$ & \cellcolor{gray!15}$35\pm2$ & \cellcolor{gray!15}$23\pm3$ & \cellcolor{gray!15}$43\pm1$ & $59\pm3$ & \cellcolor{gray!15}$42\pm5$ \\
50\%: EEF-train6 & $83\pm4$ & \cellcolor{gray!15}$69\pm3$ & \cellcolor{gray!15}$54\pm7$ & \cellcolor{gray!15}$48\pm4$ & $82\pm4$ & \cellcolor{gray!15}$62\pm7$ & \cellcolor{gray!15}$49\pm5$ & \cellcolor{gray!15}$59\pm1$ & $84\pm2$ & \cellcolor{gray!15}$74\pm0$ \\
50\%: EEF-all21 & $85\pm3$ & \cellcolor{gray!15}$73\pm8$ & \cellcolor{gray!15}$62\pm6$ & \cellcolor{gray!15}$54\pm4$ & $73\pm4$ & \cellcolor{gray!15}$61\pm8$ & \cellcolor{gray!15}$56\pm4$ & \cellcolor{gray!15}$65\pm2$ & $79\pm2$ & \cellcolor{gray!15}$73\pm2$ \\
\bottomrule\end{tabular}}\end{minipage}\end{center}
\begin{center}\begin{minipage}{\linewidth}\centering\par\medskip\noindent\textbf{Nonnegative azimuths}\par\smallskip\fitwidth[0.90\linewidth]{\begin{tabular}{l*{11}{r}}
\toprule Condition & \cellcolor{gray!15}+0 & \cellcolor{gray!15}+15 & +30 & \cellcolor{gray!15}+45 & \cellcolor{gray!15}+60 & \cellcolor{gray!15}+75 & +90 & \cellcolor{gray!15}+105 & \cellcolor{gray!15}+120 & \cellcolor{gray!15}+135 & +150 \\
\midrule
100\%: w/o camera EEF & \cellcolor{gray!15}$47\pm3$ & \cellcolor{gray!15}$65\pm5$ & $85\pm2$ & \cellcolor{gray!15}$52\pm4$ & \cellcolor{gray!15}$42\pm6$ & \cellcolor{gray!15}$52\pm4$ & $89\pm2$ & \cellcolor{gray!15}$47\pm8$ & \cellcolor{gray!15}$49\pm4$ & \cellcolor{gray!15}$64\pm2$ & $88\pm5$ \\
100\%: current & \cellcolor{gray!15}$75\pm5$ & \cellcolor{gray!15}$85\pm4$ & $99\pm1$ & \cellcolor{gray!15}$86\pm2$ & \cellcolor{gray!15}$78\pm4$ & \cellcolor{gray!15}$85\pm1$ & $97\pm1$ & \cellcolor{gray!15}$87\pm6$ & \cellcolor{gray!15}$76\pm6$ & \cellcolor{gray!15}$78\pm0$ & $98\pm0$ \\
100\%: future & \cellcolor{gray!15}$62\pm0$ & \cellcolor{gray!15}$81\pm5$ & $94\pm4$ & \cellcolor{gray!15}$61\pm4$ & \cellcolor{gray!15}$55\pm1$ & \cellcolor{gray!15}$76\pm4$ & $95\pm2$ & \cellcolor{gray!15}$49\pm3$ & \cellcolor{gray!15}$50\pm5$ & \cellcolor{gray!15}$74\pm5$ & $97\pm2$ \\
100\%: both & \cellcolor{gray!15}$76\pm2$ & \cellcolor{gray!15}$87\pm1$ & $99\pm1$ & \cellcolor{gray!15}$95\pm2$ & \cellcolor{gray!15}$79\pm4$ & \cellcolor{gray!15}$89\pm4$ & $99\pm1$ & \cellcolor{gray!15}$93\pm6$ & \cellcolor{gray!15}$73\pm1$ & \cellcolor{gray!15}$81\pm2$ & $98\pm2$ \\
50\%: w/o camera EEF & \cellcolor{gray!15}$35\pm3$ & \cellcolor{gray!15}$57\pm8$ & $50\pm2$ & \cellcolor{gray!15}$27\pm6$ & \cellcolor{gray!15}$35\pm3$ & \cellcolor{gray!15}$51\pm3$ & $60\pm4$ & \cellcolor{gray!15}$29\pm4$ & \cellcolor{gray!15}$39\pm1$ & \cellcolor{gray!15}$47\pm3$ & $55\pm6$ \\
50\%: EEF-train6 & \cellcolor{gray!15}$60\pm4$ & \cellcolor{gray!15}$73\pm2$ & $82\pm4$ & \cellcolor{gray!15}$58\pm2$ & \cellcolor{gray!15}$71\pm5$ & \cellcolor{gray!15}$75\pm3$ & $85\pm6$ & \cellcolor{gray!15}$51\pm4$ & \cellcolor{gray!15}$45\pm2$ & \cellcolor{gray!15}$57\pm1$ & $85\pm4$ \\
50\%: EEF-all21 & \cellcolor{gray!15}$71\pm3$ & \cellcolor{gray!15}$79\pm2$ & $80\pm2$ & \cellcolor{gray!15}$75\pm2$ & \cellcolor{gray!15}$76\pm2$ & \cellcolor{gray!15}$80\pm4$ & $77\pm4$ & \cellcolor{gray!15}$67\pm3$ & \cellcolor{gray!15}$65\pm3$ & \cellcolor{gray!15}$63\pm5$ & $75\pm1$ \\
\bottomrule\end{tabular}}\end{minipage}\end{center}
\endgroup

%% file: generated/kitchen_hist1_core_appendix.tex
\section{Kitchen Loss and Data Coverage on the Fixed Network}
\label{app:kitchen-core}
All table success rates are percentages; standard deviations are in percentage points.
All seven Kitchen Step60-Full conditions retain the final one-frame joint trunk, external/wrist RGB in both loaders, both pose readouts, and external-only current/future targets. The loss factorial changes only coefficients in $\{0,0.1\}$. The data study uses 500 versus 1000 action trajectories and a fixed 1000-trajectory camera-EEF-only pool. The nested half-action subset uses subset seed 42; train6/all21 changes only spatial-camera coverage. Future targets remain restricted to action batches.
Each condition covers 21 cameras, rollout seeds 42/43/44, and 50 episodes per cell: 441 cells and 22,050 episodes under the documented protocol, including 63 reused default cells. Evaluation uses last checkpoints, exact dataset cameras, checkpoint normalization, and a 1200-step limit. Train uses $\{\pm30,\pm90,\pm150\}^{\circ}$; the other 15 cameras are OOD. Mean and sample std are calculated across rollout seeds after averaging cameras within each seed. Every condition uses one training seed (42); these are not independent training replicates.
\paragraph{Training budget.} All nondefault runs share the same pipeline configuration up to the ablated pose-loss coefficients and action-data subsets, with a fixed budget of 300 epochs (168,600 optimizer steps) per condition. The full-action dual-loss row reuses the primary-matrix checkpoint.
\subsection{Aggregate Outcomes}
\begin{center}\begin{minipage}{\linewidth}\centering\small
\captionof{table}{Kitchen Step60-Full success (\%). Action counts labeled trajectories; the camera EEF pool is fixed at 1000 trajectories. Bold marks column-wise best within each block.}
\label{tab:kitchen-core-aggregate}
\begin{tabular}{lrrcrrr}\toprule Condition & Action & EEF views & Cur./Fut. & Train & OOD & Full ring \\
\midrule
w/o camera EEF & 1000 & 21 & 0/0 & $75\pm4$ & $41\pm1$ & $51\pm0$ \\
Current only & 1000 & 21 & 0.1/0 & $72\pm1$ & {\boldmath$64\pm1$} & {\boldmath$66\pm0$} \\
Future only & 1000 & 21 & 0/0.1 & {\boldmath$77\pm0$} & $36\pm1$ & $48\pm1$ \\
Full recipe & 1000 & 21 & 0.1/0.1 & $73\pm2$ & $61\pm2$ & $64\pm2$ \\
\midrule
w/o camera EEF & 500 & 21 & 0/0 & {\boldmath$64\pm1$} & $28\pm2$ & $38\pm2$ \\
Both, EEF-train6 & 500 & 6 & 0.1/0.1 & $62\pm3$ & $31\pm1$ & $40\pm1$ \\
Both, EEF-all21 & 500 & 21 & 0.1/0.1 & $63\pm1$ & {\boldmath$48\pm2$} & {\boldmath$52\pm1$} \\
\bottomrule\end{tabular}\end{minipage}\end{center}
\subsection{Full-Ring Scores by Rollout Seed}
\begin{center}\begin{minipage}{\linewidth}\centering\small\begin{tabular}{lrrr}\toprule Condition & Seed 42 & Seed 43 & Seed 44 \\
\midrule
100\%: w/o camera EEF & 50 & 51 & 51 \\
100\%: current & 66 & 66 & 67 \\
100\%: future & 48 & 48 & 47 \\
100\%: both & 63 & 64 & 66 \\
50\%: w/o camera EEF & 36 & 38 & 40 \\
50\%: EEF-train6 & 40 & 41 & 39 \\
50\%: EEF-all21 & 52 & 53 & 51 \\
\bottomrule\end{tabular}\end{minipage}\end{center}

\subsection{All 21 Camera Outcomes}
\label{app:kitchen-core-views}
All table success rates are percentages; standard deviations are in percentage points.
Every cell is mean$\pm$sample std over the three rollout seeds. Gray columns have no action training. Both angular blocks use the same seven conditions as \cref{tab:kitchen-core-aggregate}.
\begingroup\fontsize{7.3}{9.3}\selectfont\setlength{\tabcolsep}{3pt}\renewcommand{\arraystretch}{1.12}
\begin{center}\begin{minipage}{\linewidth}\centering\par\medskip\noindent\textbf{Negative azimuths}\par\smallskip\fitwidth[0.90\linewidth]{\begin{tabular}{l*{10}{r}}
\toprule Condition & -150 & \cellcolor{gray!15}-135 & \cellcolor{gray!15}-120 & \cellcolor{gray!15}-105 & -90 & \cellcolor{gray!15}-75 & \cellcolor{gray!15}-60 & \cellcolor{gray!15}-45 & -30 & \cellcolor{gray!15}-15 \\
\midrule
100\%: w/o camera EEF & $79\pm5$ & \cellcolor{gray!15}$56\pm9$ & \cellcolor{gray!15}$43\pm5$ & \cellcolor{gray!15}$24\pm2$ & $83\pm2$ & \cellcolor{gray!15}$74\pm4$ & \cellcolor{gray!15}$34\pm2$ & \cellcolor{gray!15}$44\pm4$ & $76\pm7$ & \cellcolor{gray!15}$58\pm4$ \\
100\%: current & $77\pm5$ & \cellcolor{gray!15}$79\pm3$ & \cellcolor{gray!15}$72\pm2$ & \cellcolor{gray!15}$62\pm4$ & $85\pm2$ & \cellcolor{gray!15}$79\pm6$ & \cellcolor{gray!15}$69\pm1$ & \cellcolor{gray!15}$60\pm2$ & $75\pm6$ & \cellcolor{gray!15}$75\pm3$ \\
100\%: future & $81\pm3$ & \cellcolor{gray!15}$49\pm2$ & \cellcolor{gray!15}$40\pm4$ & \cellcolor{gray!15}$27\pm6$ & $85\pm3$ & \cellcolor{gray!15}$59\pm6$ & \cellcolor{gray!15}$42\pm5$ & \cellcolor{gray!15}$49\pm4$ & $79\pm2$ & \cellcolor{gray!15}$49\pm4$ \\
100\%: both & $76\pm2$ & \cellcolor{gray!15}$78\pm4$ & \cellcolor{gray!15}$69\pm4$ & \cellcolor{gray!15}$73\pm6$ & $81\pm5$ & \cellcolor{gray!15}$70\pm9$ & \cellcolor{gray!15}$75\pm8$ & \cellcolor{gray!15}$72\pm4$ & $75\pm1$ & \cellcolor{gray!15}$74\pm4$ \\
50\%: w/o camera EEF & $65\pm3$ & \cellcolor{gray!15}$35\pm4$ & \cellcolor{gray!15}$18\pm5$ & \cellcolor{gray!15}$13\pm1$ & $67\pm4$ & \cellcolor{gray!15}$53\pm6$ & \cellcolor{gray!15}$18\pm0$ & \cellcolor{gray!15}$34\pm5$ & $63\pm3$ & \cellcolor{gray!15}$41\pm13$ \\
50\%: EEF-train6 & $65\pm7$ & \cellcolor{gray!15}$46\pm5$ & \cellcolor{gray!15}$33\pm4$ & \cellcolor{gray!15}$37\pm4$ & $75\pm7$ & \cellcolor{gray!15}$45\pm3$ & \cellcolor{gray!15}$39\pm3$ & \cellcolor{gray!15}$36\pm5$ & $63\pm5$ & \cellcolor{gray!15}$27\pm2$ \\
50\%: EEF-all21 & $65\pm1$ & \cellcolor{gray!15}$66\pm6$ & \cellcolor{gray!15}$52\pm5$ & \cellcolor{gray!15}$51\pm2$ & $72\pm4$ & \cellcolor{gray!15}$67\pm4$ & \cellcolor{gray!15}$50\pm9$ & \cellcolor{gray!15}$59\pm7$ & $61\pm5$ & \cellcolor{gray!15}$54\pm2$ \\
\bottomrule\end{tabular}}\end{minipage}\end{center}
\begin{center}\begin{minipage}{\linewidth}\centering\par\medskip\noindent\textbf{Nonnegative azimuths}\par\smallskip\fitwidth[0.90\linewidth]{\begin{tabular}{l*{11}{r}}
\toprule Condition & \cellcolor{gray!15}+0 & \cellcolor{gray!15}+15 & +30 & \cellcolor{gray!15}+45 & \cellcolor{gray!15}+60 & \cellcolor{gray!15}+75 & +90 & \cellcolor{gray!15}+105 & \cellcolor{gray!15}+120 & \cellcolor{gray!15}+135 & +150 \\
\midrule
100\%: w/o camera EEF & \cellcolor{gray!15}$19\pm6$ & \cellcolor{gray!15}$43\pm3$ & $65\pm1$ & \cellcolor{gray!15}$35\pm1$ & \cellcolor{gray!15}$25\pm6$ & \cellcolor{gray!15}$55\pm3$ & $77\pm6$ & \cellcolor{gray!15}$22\pm0$ & \cellcolor{gray!15}$47\pm8$ & \cellcolor{gray!15}$31\pm6$ & $73\pm9$ \\
100\%: current & \cellcolor{gray!15}$63\pm3$ & \cellcolor{gray!15}$55\pm1$ & $59\pm4$ & \cellcolor{gray!15}$57\pm6$ & \cellcolor{gray!15}$43\pm3$ & \cellcolor{gray!15}$55\pm2$ & $65\pm4$ & \cellcolor{gray!15}$61\pm5$ & \cellcolor{gray!15}$59\pm11$ & \cellcolor{gray!15}$66\pm4$ & $71\pm5$ \\
100\%: future & \cellcolor{gray!15}$35\pm5$ & \cellcolor{gray!15}$39\pm2$ & $65\pm5$ & \cellcolor{gray!15}$17\pm5$ & \cellcolor{gray!15}$25\pm5$ & \cellcolor{gray!15}$57\pm6$ & $82\pm4$ & \cellcolor{gray!15}$8\pm4$ & \cellcolor{gray!15}$24\pm6$ & \cellcolor{gray!15}$23\pm2$ & $73\pm6$ \\
100\%: both & \cellcolor{gray!15}$59\pm5$ & \cellcolor{gray!15}$47\pm2$ & $67\pm5$ & \cellcolor{gray!15}$50\pm4$ & \cellcolor{gray!15}$36\pm5$ & \cellcolor{gray!15}$52\pm5$ & $69\pm9$ & \cellcolor{gray!15}$53\pm4$ & \cellcolor{gray!15}$55\pm5$ & \cellcolor{gray!15}$57\pm6$ & $68\pm9$ \\
50\%: w/o camera EEF & \cellcolor{gray!15}$17\pm6$ & \cellcolor{gray!15}$30\pm7$ & $50\pm2$ & \cellcolor{gray!15}$33\pm8$ & \cellcolor{gray!15}$19\pm3$ & \cellcolor{gray!15}$33\pm10$ & $71\pm3$ & \cellcolor{gray!15}$28\pm2$ & \cellcolor{gray!15}$23\pm2$ & \cellcolor{gray!15}$19\pm4$ & $65\pm4$ \\
50\%: EEF-train6 & \cellcolor{gray!15}$26\pm6$ & \cellcolor{gray!15}$33\pm3$ & $53\pm6$ & \cellcolor{gray!15}$17\pm8$ & \cellcolor{gray!15}$25\pm4$ & \cellcolor{gray!15}$41\pm2$ & $58\pm7$ & \cellcolor{gray!15}$15\pm4$ & \cellcolor{gray!15}$22\pm2$ & \cellcolor{gray!15}$27\pm3$ & $60\pm0$ \\
50\%: EEF-all21 & \cellcolor{gray!15}$41\pm5$ & \cellcolor{gray!15}$42\pm4$ & $59\pm5$ & \cellcolor{gray!15}$39\pm3$ & \cellcolor{gray!15}$22\pm7$ & \cellcolor{gray!15}$40\pm2$ & $61\pm5$ & \cellcolor{gray!15}$45\pm2$ & \cellcolor{gray!15}$43\pm11$ & \cellcolor{gray!15}$53\pm5$ & $58\pm6$ \\
\bottomrule\end{tabular}}\end{minipage}\end{center}
\endgroup

%% file: generated/hist1_sparseaz_followup_appendix.tex
\section{Step60-Full Architecture and Training Controls}
\label{app:sparseaz-followup}
All table success rates are percentages; standard deviations are in percentage points.
We evaluate six additional Step60-Full control policies for each of Coffee and Kitchen: four nondefault pose-loss weight pairs, an Action-only baseline, and a two-stage sequential policy (pose pretraining followed by action fine-tuning). All 12 policies are evaluated across 21 cameras and three rollout seeds with 50 episodes per camera and seed (37,800 episodes in total). The four full-action core controls per task are carried over from \cref{app:coffee-core,app:kitchen-core} for direct comparison.
\paragraph{Data and statistics.} Action cameras are $\{\pm30,\pm90,\pm150\}^{\circ}$; the remaining 15 views are OOD. Evaluation uses exact dataset cameras, final checkpoints, 50 episodes per camera and seed, and episode limits of 450 (Coffee) and 1200 (Kitchen). Rates are first averaged over cameras within each rollout seed and then summarized by mean and sample std across the three seeds; each condition uses a single training run. Pose-only pretraining (Stage1) has no action loss and is excluded from policy evaluation.
\subsection{Complete Aggregate Outcomes}
\begin{center}\begin{minipage}{\linewidth}\centering\small
\captionof{table}{Coffee Step60-Full success (\%). Sequential training uses twice the optimizer steps and disables pose losses during Stage2. Bold marks column-wise best within each block.}
\label{tab:coffee-sparseaz-followup}
\begin{tabular}{lcrrr}\toprule Condition & Current/Future & Train & OOD & Full ring \\
\midrule
Joint trunk, w/o camera EEF & 0/0 & $87\pm1$ & $53\pm1$ & $62\pm0$ \\
Current only & 0.1/0 & $97\pm1$ & $80\pm0$ & $84\pm1$ \\
Future only & 0/0.1 & $96\pm1$ & $61\pm1$ & $71\pm1$ \\
Joint default & 0.1/0.1 & {\boldmath$99\pm0$} & {\boldmath$82\pm1$} & {\boldmath$87\pm1$} \\
\midrule
Weights (0.01, 0.1) & 0.01/0.1 & $95\pm2$ & $63\pm2$ & $72\pm2$ \\
Weights (1, 0.1) & 1/0.1 & $95\pm1$ & {\boldmath$85\pm3$} & {\boldmath$88\pm2$} \\
Weights (0.1, 0.01) & 0.1/0.01 & {\boldmath$98\pm1$} & $81\pm2$ & $86\pm2$ \\
Weights (0.1, 1) & 0.1/1 & $94\pm1$ & $75\pm1$ & $80\pm1$ \\
Action-only & -- & $76\pm3$ & $59\pm1$ & $64\pm1$ \\
Sequential pose to action & 0/0 (Stage2) & $84\pm2$ & $56\pm1$ & $64\pm1$ \\
\bottomrule\end{tabular}\end{minipage}\end{center}
\begin{center}\begin{minipage}{\linewidth}\centering\small
\captionof{table}{Kitchen Step60-Full success (\%). Sequential training uses twice the optimizer steps and disables pose losses during Stage2. Bold marks column-wise best within each block.}
\label{tab:kitchen-sparseaz-followup}
\begin{tabular}{lcrrr}\toprule Condition & Current/Future & Train & OOD & Full ring \\
\midrule
Joint trunk, w/o camera EEF & 0/0 & $75\pm4$ & $41\pm1$ & $51\pm0$ \\
Current only & 0.1/0 & $72\pm1$ & {\boldmath$64\pm1$} & {\boldmath$66\pm0$} \\
Future only & 0/0.1 & {\boldmath$77\pm0$} & $36\pm1$ & $48\pm1$ \\
Joint default & 0.1/0.1 & $73\pm2$ & $61\pm2$ & $64\pm2$ \\
\midrule
Weights (0.01, 0.1) & 0.01/0.1 & $72\pm3$ & $48\pm2$ & $55\pm2$ \\
Weights (1, 0.1) & 1/0.1 & $75\pm4$ & $58\pm2$ & $63\pm2$ \\
Weights (0.1, 0.01) & 0.1/0.01 & $75\pm0$ & {\boldmath$64\pm1$} & {\boldmath$67\pm1$} \\
Weights (0.1, 1) & 0.1/1 & $75\pm1$ & $56\pm2$ & $61\pm2$ \\
Action-only & -- & {\boldmath$83\pm2$} & $39\pm1$ & $52\pm1$ \\
Sequential pose to action & 0/0 (Stage2) & $68\pm2$ & $42\pm2$ & $49\pm1$ \\
\bottomrule\end{tabular}\end{minipage}\end{center}
Kitchen's complete fixed-network loss and data-coverage controls, including the half-action conditions, are detailed in \cref{app:kitchen-core}; Coffee's are in \cref{app:coffee-core}.

\subsection{Coffee: All Follow-Up Camera Outcomes}
Cells are mean$\pm$sample std over three rollout seeds (50 episodes per camera/seed). Gray columns have no action training. Only action-trained policies are shown.
\begingroup\fontsize{7.3}{9.3}\selectfont\setlength{\tabcolsep}{3pt}\renewcommand{\arraystretch}{1.12}
\begin{center}\begin{minipage}{\linewidth}\centering\par\medskip\noindent\textbf{Negative azimuths}\par\smallskip\fitwidth[0.90\linewidth]{\begin{tabular}{l*{10}{r}}
\toprule Condition & -150 & \cellcolor{gray!15}-135 & \cellcolor{gray!15}-120 & \cellcolor{gray!15}-105 & -90 & \cellcolor{gray!15}-75 & \cellcolor{gray!15}-60 & \cellcolor{gray!15}-45 & -30 & \cellcolor{gray!15}-15 \\
\midrule
Weights (0.01, 0.1) & $97\pm3$ & \cellcolor{gray!15}$71\pm1$ & \cellcolor{gray!15}$53\pm1$ & \cellcolor{gray!15}$41\pm6$ & $93\pm1$ & \cellcolor{gray!15}$63\pm1$ & \cellcolor{gray!15}$53\pm4$ & \cellcolor{gray!15}$64\pm4$ & $93\pm2$ & \cellcolor{gray!15}$79\pm3$ \\
Weights (1, 0.1) & $96\pm4$ & \cellcolor{gray!15}$85\pm4$ & \cellcolor{gray!15}$83\pm1$ & \cellcolor{gray!15}$81\pm2$ & $95\pm2$ & \cellcolor{gray!15}$79\pm4$ & \cellcolor{gray!15}$75\pm5$ & \cellcolor{gray!15}$82\pm2$ & $91\pm3$ & \cellcolor{gray!15}$95\pm3$ \\
Weights (0.1, 0.01) & $98\pm2$ & \cellcolor{gray!15}$87\pm3$ & \cellcolor{gray!15}$72\pm4$ & \cellcolor{gray!15}$67\pm7$ & $98\pm0$ & \cellcolor{gray!15}$75\pm1$ & \cellcolor{gray!15}$67\pm8$ & \cellcolor{gray!15}$77\pm3$ & $97\pm2$ & \cellcolor{gray!15}$90\pm5$ \\
Weights (0.1, 1) & $97\pm2$ & \cellcolor{gray!15}$85\pm4$ & \cellcolor{gray!15}$66\pm4$ & \cellcolor{gray!15}$64\pm4$ & $92\pm0$ & \cellcolor{gray!15}$69\pm3$ & \cellcolor{gray!15}$53\pm3$ & \cellcolor{gray!15}$72\pm6$ & $93\pm1$ & \cellcolor{gray!15}$85\pm1$ \\
Action-only & $77\pm4$ & \cellcolor{gray!15}$71\pm2$ & \cellcolor{gray!15}$51\pm5$ & \cellcolor{gray!15}$51\pm11$ & $73\pm5$ & \cellcolor{gray!15}$67\pm1$ & \cellcolor{gray!15}$56\pm9$ & \cellcolor{gray!15}$55\pm4$ & $75\pm5$ & \cellcolor{gray!15}$69\pm6$ \\
Sequential pose to action & $87\pm5$ & \cellcolor{gray!15}$52\pm4$ & \cellcolor{gray!15}$43\pm6$ & \cellcolor{gray!15}$40\pm4$ & $81\pm3$ & \cellcolor{gray!15}$58\pm7$ & \cellcolor{gray!15}$50\pm6$ & \cellcolor{gray!15}$64\pm7$ & $83\pm3$ & \cellcolor{gray!15}$64\pm4$ \\
\bottomrule\end{tabular}}\end{minipage}\end{center}
\begin{center}\begin{minipage}{\linewidth}\centering\par\medskip\noindent\textbf{Nonnegative azimuths}\par\smallskip\fitwidth[0.90\linewidth]{\begin{tabular}{l*{11}{r}}
\toprule Condition & \cellcolor{gray!15}+0 & \cellcolor{gray!15}+15 & +30 & \cellcolor{gray!15}+45 & \cellcolor{gray!15}+60 & \cellcolor{gray!15}+75 & +90 & \cellcolor{gray!15}+105 & \cellcolor{gray!15}+120 & \cellcolor{gray!15}+135 & +150 \\
\midrule
Weights (0.01, 0.1) & \cellcolor{gray!15}$57\pm3$ & \cellcolor{gray!15}$72\pm4$ & $94\pm4$ & \cellcolor{gray!15}$73\pm4$ & \cellcolor{gray!15}$67\pm4$ & \cellcolor{gray!15}$66\pm4$ & $97\pm1$ & \cellcolor{gray!15}$70\pm2$ & \cellcolor{gray!15}$51\pm1$ & \cellcolor{gray!15}$61\pm5$ & $95\pm1$ \\
Weights (1, 0.1) & \cellcolor{gray!15}$83\pm9$ & \cellcolor{gray!15}$96\pm5$ & $97\pm2$ & \cellcolor{gray!15}$97\pm1$ & \cellcolor{gray!15}$85\pm2$ & \cellcolor{gray!15}$87\pm5$ & $95\pm3$ & \cellcolor{gray!15}$92\pm4$ & \cellcolor{gray!15}$72\pm2$ & \cellcolor{gray!15}$82\pm2$ & $97\pm2$ \\
Weights (0.1, 0.01) & \cellcolor{gray!15}$76\pm5$ & \cellcolor{gray!15}$81\pm5$ & $99\pm2$ & \cellcolor{gray!15}$91\pm3$ & \cellcolor{gray!15}$87\pm3$ & \cellcolor{gray!15}$89\pm2$ & $97\pm3$ & \cellcolor{gray!15}$89\pm4$ & \cellcolor{gray!15}$77\pm4$ & \cellcolor{gray!15}$86\pm4$ & $98\pm2$ \\
Weights (0.1, 1) & \cellcolor{gray!15}$72\pm7$ & \cellcolor{gray!15}$88\pm2$ & $91\pm3$ & \cellcolor{gray!15}$88\pm4$ & \cellcolor{gray!15}$81\pm4$ & \cellcolor{gray!15}$78\pm2$ & $94\pm2$ & \cellcolor{gray!15}$82\pm0$ & \cellcolor{gray!15}$68\pm7$ & \cellcolor{gray!15}$76\pm2$ & $95\pm2$ \\
Action-only & \cellcolor{gray!15}$53\pm8$ & \cellcolor{gray!15}$62\pm4$ & $79\pm1$ & \cellcolor{gray!15}$69\pm1$ & \cellcolor{gray!15}$51\pm8$ & \cellcolor{gray!15}$59\pm6$ & $77\pm5$ & \cellcolor{gray!15}$70\pm4$ & \cellcolor{gray!15}$55\pm2$ & \cellcolor{gray!15}$49\pm2$ & $73\pm6$ \\
Sequential pose to action & \cellcolor{gray!15}$47\pm3$ & \cellcolor{gray!15}$69\pm4$ & $83\pm2$ & \cellcolor{gray!15}$55\pm1$ & \cellcolor{gray!15}$54\pm2$ & \cellcolor{gray!15}$77\pm8$ & $87\pm1$ & \cellcolor{gray!15}$49\pm8$ & \cellcolor{gray!15}$49\pm4$ & \cellcolor{gray!15}$63\pm3$ & $87\pm1$ \\
\bottomrule\end{tabular}}\end{minipage}\end{center}
\endgroup

\subsection{Kitchen: All Follow-Up Camera Outcomes}
Cells are mean$\pm$sample std over three rollout seeds (50 episodes per camera/seed). Gray columns have no action training. Only action-trained policies are shown.
\begingroup\fontsize{7.3}{9.3}\selectfont\setlength{\tabcolsep}{3pt}\renewcommand{\arraystretch}{1.12}
\begin{center}\begin{minipage}{\linewidth}\centering\par\medskip\noindent\textbf{Negative azimuths}\par\smallskip\fitwidth[0.90\linewidth]{\begin{tabular}{l*{10}{r}}
\toprule Condition & -150 & \cellcolor{gray!15}-135 & \cellcolor{gray!15}-120 & \cellcolor{gray!15}-105 & -90 & \cellcolor{gray!15}-75 & \cellcolor{gray!15}-60 & \cellcolor{gray!15}-45 & -30 & \cellcolor{gray!15}-15 \\
\midrule
Weights (0.01, 0.1) & $73\pm1$ & \cellcolor{gray!15}$66\pm8$ & \cellcolor{gray!15}$59\pm3$ & \cellcolor{gray!15}$46\pm4$ & $78\pm4$ & \cellcolor{gray!15}$56\pm4$ & \cellcolor{gray!15}$49\pm6$ & \cellcolor{gray!15}$57\pm5$ & $79\pm4$ & \cellcolor{gray!15}$55\pm3$ \\
Weights (1, 0.1) & $78\pm4$ & \cellcolor{gray!15}$77\pm1$ & \cellcolor{gray!15}$56\pm11$ & \cellcolor{gray!15}$56\pm5$ & $85\pm1$ & \cellcolor{gray!15}$72\pm4$ & \cellcolor{gray!15}$65\pm1$ & \cellcolor{gray!15}$60\pm2$ & $77\pm4$ & \cellcolor{gray!15}$72\pm7$ \\
Weights (0.1, 0.01) & $77\pm3$ & \cellcolor{gray!15}$77\pm2$ & \cellcolor{gray!15}$71\pm2$ & \cellcolor{gray!15}$73\pm5$ & $81\pm3$ & \cellcolor{gray!15}$73\pm3$ & \cellcolor{gray!15}$61\pm4$ & \cellcolor{gray!15}$61\pm6$ & $81\pm4$ & \cellcolor{gray!15}$76\pm2$ \\
Weights (0.1, 1) & $76\pm2$ & \cellcolor{gray!15}$80\pm4$ & \cellcolor{gray!15}$55\pm2$ & \cellcolor{gray!15}$53\pm3$ & $87\pm5$ & \cellcolor{gray!15}$71\pm2$ & \cellcolor{gray!15}$63\pm4$ & \cellcolor{gray!15}$65\pm5$ & $81\pm4$ & \cellcolor{gray!15}$71\pm6$ \\
Action-only & $87\pm3$ & \cellcolor{gray!15}$57\pm6$ & \cellcolor{gray!15}$36\pm4$ & \cellcolor{gray!15}$41\pm4$ & $90\pm4$ & \cellcolor{gray!15}$60\pm4$ & \cellcolor{gray!15}$36\pm4$ & \cellcolor{gray!15}$43\pm6$ & $83\pm5$ & \cellcolor{gray!15}$47\pm5$ \\
Sequential pose to action & $71\pm1$ & \cellcolor{gray!15}$71\pm3$ & \cellcolor{gray!15}$47\pm10$ & \cellcolor{gray!15}$48\pm2$ & $72\pm2$ & \cellcolor{gray!15}$42\pm9$ & \cellcolor{gray!15}$52\pm6$ & \cellcolor{gray!15}$43\pm3$ & $70\pm4$ & \cellcolor{gray!15}$50\pm12$ \\
\bottomrule\end{tabular}}\end{minipage}\end{center}
\begin{center}\begin{minipage}{\linewidth}\centering\par\medskip\noindent\textbf{Nonnegative azimuths}\par\smallskip\fitwidth[0.90\linewidth]{\begin{tabular}{l*{11}{r}}
\toprule Condition & \cellcolor{gray!15}+0 & \cellcolor{gray!15}+15 & +30 & \cellcolor{gray!15}+45 & \cellcolor{gray!15}+60 & \cellcolor{gray!15}+75 & +90 & \cellcolor{gray!15}+105 & \cellcolor{gray!15}+120 & \cellcolor{gray!15}+135 & +150 \\
\midrule
Weights (0.01, 0.1) & \cellcolor{gray!15}$31\pm6$ & \cellcolor{gray!15}$41\pm8$ & $60\pm2$ & \cellcolor{gray!15}$49\pm3$ & \cellcolor{gray!15}$29\pm1$ & \cellcolor{gray!15}$43\pm8$ & $75\pm2$ & \cellcolor{gray!15}$34\pm7$ & \cellcolor{gray!15}$50\pm7$ & \cellcolor{gray!15}$49\pm6$ & $69\pm9$ \\
Weights (1, 0.1) & \cellcolor{gray!15}$62\pm5$ & \cellcolor{gray!15}$43\pm6$ & $67\pm8$ & \cellcolor{gray!15}$41\pm6$ & \cellcolor{gray!15}$42\pm4$ & \cellcolor{gray!15}$51\pm2$ & $73\pm8$ & \cellcolor{gray!15}$59\pm10$ & \cellcolor{gray!15}$57\pm5$ & \cellcolor{gray!15}$57\pm5$ & $69\pm1$ \\
Weights (0.1, 0.01) & \cellcolor{gray!15}$65\pm5$ & \cellcolor{gray!15}$53\pm7$ & $64\pm4$ & \cellcolor{gray!15}$57\pm9$ & \cellcolor{gray!15}$45\pm1$ & \cellcolor{gray!15}$55\pm4$ & $76\pm2$ & \cellcolor{gray!15}$61\pm7$ & \cellcolor{gray!15}$61\pm1$ & \cellcolor{gray!15}$67\pm6$ & $71\pm1$ \\
Weights (0.1, 1) & \cellcolor{gray!15}$49\pm1$ & \cellcolor{gray!15}$41\pm2$ & $62\pm2$ & \cellcolor{gray!15}$51\pm8$ & \cellcolor{gray!15}$39\pm5$ & \cellcolor{gray!15}$43\pm6$ & $77\pm1$ & \cellcolor{gray!15}$55\pm4$ & \cellcolor{gray!15}$43\pm2$ & \cellcolor{gray!15}$57\pm8$ & $69\pm4$ \\
Action-only & \cellcolor{gray!15}$24\pm2$ & \cellcolor{gray!15}$46\pm7$ & $65\pm6$ & \cellcolor{gray!15}$41\pm1$ & \cellcolor{gray!15}$28\pm9$ & \cellcolor{gray!15}$56\pm5$ & $88\pm4$ & \cellcolor{gray!15}$20\pm2$ & \cellcolor{gray!15}$32\pm4$ & \cellcolor{gray!15}$15\pm4$ & $87\pm6$ \\
Sequential pose to action & \cellcolor{gray!15}$36\pm9$ & \cellcolor{gray!15}$35\pm2$ & $51\pm1$ & \cellcolor{gray!15}$25\pm7$ & \cellcolor{gray!15}$28\pm6$ & \cellcolor{gray!15}$44\pm2$ & $75\pm5$ & \cellcolor{gray!15}$32\pm6$ & \cellcolor{gray!15}$33\pm3$ & \cellcolor{gray!15}$43\pm1$ & $69\pm2$ \\
\bottomrule\end{tabular}}\end{minipage}\end{center}
\endgroup

\subsection{Optimization Budget and Seed-Level Full-Ring Scores}
All settings use one observation frame, frozen DINOv2-L, RGB/proprioception, no depth or predicted-camera-EEF action conditioning, and 300 epochs per training stage. The four weight runs retain both pose heads and change only coefficients. Current weight applies to both loaders; future camera EEF is restricted to action batches. Both Action-only conditions use the action loader alone, but their visual paths differ: Coffee disables the latent auxiliary model and directly conditions on backbone tokens; Kitchen disables joint cross-camera attention but retains the per-camera latent trunk and unused pose modules, with dynamics disabled and current camera EEF weight zero. Kitchen is therefore not a direct-concatenation or no-spatial-trunk baseline. Joint and sequential policies retain the final network and paired camera EEF/action data. Stage1 trains current/future pose without action flow; Stage2 warm-starts its checkpoint, retains pose modules, and trains action with both pose coefficients zero.
The training budget is 12,900 optimizer steps per stage for Coffee and 168,600 for Kitchen, so sequential two-stage training uses twice the total optimizer steps (25,800 and 337,200) of one-stage joint training (12,900 and 168,600).
\begin{center}\begin{minipage}{\linewidth}\centering\small
\textbf{Coffee}\par\smallskip
\begin{tabular}{lrrr}\toprule Condition & Seed 42 & Seed 43 & Seed 44 \\
\midrule
Weights (0.01, 0.1) & 74 & 71 & 71 \\
Weights (1, 0.1) & 89 & 89 & 85 \\
Weights (0.1, 0.01) & 87 & 86 & 83 \\
Weights (0.1, 1) & 81 & 80 & 80 \\
Action-only & 63 & 64 & 65 \\
Sequential pose to action & 64 & 64 & 63 \\
\bottomrule\end{tabular}\end{minipage}\end{center}
\begin{center}\begin{minipage}{\linewidth}\centering\small
\textbf{Kitchen}\par\smallskip
\begin{tabular}{lrrr}\toprule Condition & Seed 42 & Seed 43 & Seed 44 \\
\midrule
Weights (0.01, 0.1) & 53 & 55 & 56 \\
Weights (1, 0.1) & 61 & 63 & 64 \\
Weights (0.1, 0.01) & 66 & 67 & 68 \\
Weights (0.1, 1) & 61 & 64 & 60 \\
Action-only & 51 & 51 & 53 \\
Sequential pose to action & 49 & 49 & 51 \\
\bottomrule\end{tabular}\end{minipage}\end{center}

%% file: generated/hist1_crossnut_transfer_appendix.tex
\section{Cross-Task Spatial Supervision: Detailed Results}
\label{app:crossnut-transfer}
All table success rates are percentages; standard deviations are in percentage points.
This appendix records all four completed settings of \cref{sec:cross-task-spatial}. All means and sample standard deviations are calculated by first averaging within each rollout seed, then across seeds 42/43/44. OwnTrain and CrossNut-Other use the final one-frame joint trunk with matched action data, loss weights, normalizer and training-step budgets. Each of the eight new policies has complete 21-camera coverage for all three rollout seeds.
\begin{center}\begin{minipage}{\linewidth}\centering\small
\captionof{table}{Cross-task success (\%): mean $\pm$ sample std across three rollout seeds, with 3,150 episodes per row. Bold marks column-wise best within each block.}
\label{tab:crossnut-transfer-summary}
\begin{tabular}{llrrr}\toprule Setting & Method & Train & OOD & Full ring \\\midrule
Coffee / Step60-Full & Visuomotor Baseline & $75\pm2$ & $54\pm2$ & $60\pm2$ \\
Coffee / Step60-Full & OwnTrain & {\boldmath$98\pm1$} & {\boldmath$70\pm2$} & {\boldmath$78\pm1$} \\
Coffee / Step60-Full & CrossNut-Other & {\boldmath$98\pm0$} & {\boldmath$70\pm2$} & {\boldmath$78\pm1$} \\
\midrule
StackThree / Step15-R60 & Visuomotor Baseline & $57\pm1$ & $27\pm1$ & $40\pm1$ \\
StackThree / Step15-R60 & OwnTrain & $74\pm4$ & $40\pm1$ & $55\pm2$ \\
StackThree / Step15-R60 & CrossNut-Other & {\boldmath$75\pm2$} & {\boldmath$48\pm1$} & {\boldmath$59\pm2$} \\
\midrule
Kitchen / Step30-Full & Visuomotor Baseline & $29\pm0$ & $25\pm3$ & $27\pm2$ \\
Kitchen / Step30-Full & OwnTrain & $71\pm1$ & $67\pm1$ & $69\pm1$ \\
Kitchen / Step30-Full & CrossNut-Other & {\boldmath$75\pm2$} & {\boldmath$74\pm0$} & {\boldmath$74\pm1$} \\
\midrule
ThreePiece / Step15-R120 & Visuomotor Baseline & $68\pm1$ & {\boldmath$39\pm2$} & $62\pm1$ \\
ThreePiece / Step15-R120 & OwnTrain & $92\pm1$ & $16\pm3$ & $77\pm1$ \\
ThreePiece / Step15-R120 & CrossNut-Other & {\boldmath$93\pm0$} & $24\pm1$ & {\boldmath$80\pm0$} \\
\bottomrule\end{tabular}\end{minipage}\end{center}
The aggregate and per-camera results use the same complete camera--seed records.
\par\noindent\begin{minipage}{\linewidth}
\subsection{Coffee / Step60-Full: Camera-Wise Results}
Camera means and sample std use the same three rollout seeds. Train/OOD is defined by the target task's action-view protocol; the donor camera label does not change this partition.
\begin{center}\begin{minipage}{\linewidth}\centering\small\setlength{\tabcolsep}{6pt}
\begin{tabular}{rlrrr}\toprule Azimuth & Action support & Visuomotor Baseline & OwnTrain & CrossNut-Other \\\midrule
$-150^\circ$ & Train & $79\pm6$ & $98\pm2$ & $99\pm1$ \\
$-135^\circ$ & OOD & $67\pm2$ & $82\pm4$ & $83\pm7$ \\
$-120^\circ$ & OOD & $41\pm5$ & $63\pm6$ & $64\pm7$ \\
$-105^\circ$ & OOD & $59\pm10$ & $59\pm6$ & $57\pm3$ \\
$-90^\circ$ & Train & $69\pm5$ & $100\pm0$ & $96\pm0$ \\
$-75^\circ$ & OOD & $61\pm3$ & $66\pm2$ & $65\pm1$ \\
$-60^\circ$ & OOD & $38\pm5$ & $53\pm1$ & $52\pm11$ \\
$-45^\circ$ & OOD & $42\pm4$ & $67\pm6$ & $66\pm4$ \\
$-30^\circ$ & Train & $76\pm6$ & $93\pm2$ & $95\pm1$ \\
$-15^\circ$ & OOD & $63\pm6$ & $86\pm6$ & $86\pm5$ \\
$+0^\circ$ & OOD & $50\pm5$ & $61\pm6$ & $67\pm8$ \\
$+15^\circ$ & OOD & $59\pm1$ & $83\pm7$ & $77\pm5$ \\
$+30^\circ$ & Train & $75\pm4$ & $99\pm1$ & $97\pm2$ \\
$+45^\circ$ & OOD & $63\pm5$ & $80\pm2$ & $85\pm1$ \\
$+60^\circ$ & OOD & $57\pm6$ & $69\pm5$ & $71\pm3$ \\
$+75^\circ$ & OOD & $52\pm5$ & $77\pm3$ & $80\pm2$ \\
$+90^\circ$ & Train & $73\pm2$ & $98\pm2$ & $98\pm4$ \\
$+105^\circ$ & OOD & $61\pm8$ & $79\pm6$ & $84\pm2$ \\
$+120^\circ$ & OOD & $46\pm4$ & $54\pm2$ & $58\pm4$ \\
$+135^\circ$ & OOD & $47\pm8$ & $65\pm4$ & $62\pm9$ \\
$+150^\circ$ & Train & $77\pm11$ & $97\pm1$ & $100\pm0$ \\
\bottomrule\end{tabular}\end{minipage}\end{center}
\end{minipage}

\paragraph{Full-ring scores by rollout seed.}
\begin{center}\begin{minipage}{\linewidth}\centering\small\begin{tabular}{lrrr}\toprule Method & $s_{42}$ & $s_{43}$ & $s_{44}$ \\\midrule
Visuomotor Baseline & 60 & 61 & 58 \\
OwnTrain & 79 & 77 & 76 \\
CrossNut-Other & 79 & 78 & 77 \\
\bottomrule\end{tabular}\end{minipage}\end{center}

\par\noindent\begin{minipage}{\linewidth}
\subsection{StackThree / Step15-R60: Camera-Wise Results}
Camera means and sample std use the same three rollout seeds. Train/OOD is defined by the target task's action-view protocol; the donor camera label does not change this partition.
\begin{center}\begin{minipage}{\linewidth}\centering\small\setlength{\tabcolsep}{6pt}
\begin{tabular}{rlrrr}\toprule Azimuth & Action support & Visuomotor Baseline & OwnTrain & CrossNut-Other \\\midrule
$-150^\circ$ & OOD & $13\pm3$ & $1\pm2$ & $13\pm4$ \\
$-135^\circ$ & OOD & $19\pm2$ & $5\pm3$ & $27\pm1$ \\
$-120^\circ$ & OOD & $18\pm7$ & $25\pm8$ & $53\pm5$ \\
$-105^\circ$ & OOD & $26\pm7$ & $59\pm9$ & $63\pm12$ \\
$-90^\circ$ & OOD & $37\pm1$ & $77\pm5$ & $78\pm7$ \\
$-75^\circ$ & OOD & $49\pm4$ & $76\pm9$ & $76\pm6$ \\
$-60^\circ$ & Train & $56\pm5$ & $73\pm5$ & $68\pm10$ \\
$-45^\circ$ & Train & $61\pm6$ & $80\pm4$ & $74\pm9$ \\
$-30^\circ$ & Train & $59\pm4$ & $81\pm10$ & $79\pm8$ \\
$-15^\circ$ & Train & $52\pm9$ & $74\pm10$ & $77\pm6$ \\
$+0^\circ$ & Train & $55\pm7$ & $71\pm2$ & $77\pm3$ \\
$+15^\circ$ & Train & $61\pm6$ & $73\pm4$ & $79\pm5$ \\
$+30^\circ$ & Train & $57\pm1$ & $69\pm5$ & $75\pm4$ \\
$+45^\circ$ & Train & $57\pm6$ & $71\pm8$ & $71\pm3$ \\
$+60^\circ$ & Train & $55\pm4$ & $71\pm6$ & $77\pm5$ \\
$+75^\circ$ & OOD & $49\pm4$ & $80\pm7$ & $77\pm1$ \\
$+90^\circ$ & OOD & $45\pm5$ & $73\pm8$ & $67\pm13$ \\
$+105^\circ$ & OOD & $27\pm10$ & $59\pm1$ & $59\pm11$ \\
$+120^\circ$ & OOD & $16\pm5$ & $23\pm4$ & $42\pm7$ \\
$+135^\circ$ & OOD & $14\pm4$ & $2\pm2$ & $11\pm3$ \\
$+150^\circ$ & OOD & $9\pm4$ & $1\pm2$ & $3\pm2$ \\
\bottomrule\end{tabular}\end{minipage}\end{center}
\end{minipage}

\paragraph{Full-ring scores by rollout seed.}
\begin{center}\begin{minipage}{\linewidth}\centering\small\begin{tabular}{lrrr}\toprule Method & $s_{42}$ & $s_{43}$ & $s_{44}$ \\\midrule
Visuomotor Baseline & 40 & 40 & 39 \\
OwnTrain & 53 & 54 & 57 \\
CrossNut-Other & 61 & 60 & 58 \\
\bottomrule\end{tabular}\end{minipage}\end{center}

\par\noindent\begin{minipage}{\linewidth}
\subsection{Kitchen / Step30-Full: Camera-Wise Results}
Camera means and sample std use the same three rollout seeds. Train/OOD is defined by the target task's action-view protocol; the donor camera label does not change this partition.
\begin{center}\begin{minipage}{\linewidth}\centering\small\setlength{\tabcolsep}{6pt}
\begin{tabular}{rlrrr}\toprule Azimuth & Action support & Visuomotor Baseline & OwnTrain & CrossNut-Other \\\midrule
$-150^\circ$ & Train & $38\pm10$ & $77\pm7$ & $78\pm2$ \\
$-135^\circ$ & OOD & $26\pm2$ & $68\pm2$ & $83\pm4$ \\
$-120^\circ$ & Train & $29\pm7$ & $74\pm2$ & $77\pm4$ \\
$-105^\circ$ & OOD & $27\pm4$ & $73\pm5$ & $86\pm2$ \\
$-90^\circ$ & Train & $35\pm5$ & $79\pm3$ & $87\pm5$ \\
$-75^\circ$ & OOD & $31\pm8$ & $79\pm3$ & $81\pm4$ \\
$-60^\circ$ & Train & $23\pm8$ & $83\pm3$ & $85\pm2$ \\
$-45^\circ$ & OOD & $27\pm3$ & $75\pm5$ & $83\pm2$ \\
$-30^\circ$ & Train & $31\pm6$ & $77\pm5$ & $79\pm3$ \\
$-15^\circ$ & OOD & $27\pm8$ & $73\pm3$ & $79\pm4$ \\
$+0^\circ$ & Train & $34\pm5$ & $71\pm3$ & $74\pm2$ \\
$+15^\circ$ & OOD & $23\pm6$ & $63\pm3$ & $70\pm6$ \\
$+30^\circ$ & Train & $27\pm3$ & $68\pm6$ & $67\pm5$ \\
$+45^\circ$ & OOD & $16\pm7$ & $62\pm7$ & $56\pm8$ \\
$+60^\circ$ & Train & $10\pm2$ & $55\pm3$ & $58\pm0$ \\
$+75^\circ$ & OOD & $16\pm2$ & $56\pm2$ & $64\pm5$ \\
$+90^\circ$ & Train & $29\pm10$ & $65\pm3$ & $75\pm2$ \\
$+105^\circ$ & OOD & $29\pm8$ & $52\pm4$ & $62\pm4$ \\
$+120^\circ$ & Train & $28\pm9$ & $67\pm6$ & $73\pm1$ \\
$+135^\circ$ & OOD & $29\pm4$ & $69\pm2$ & $69\pm4$ \\
$+150^\circ$ & Train & $32\pm11$ & $67\pm3$ & $75\pm6$ \\
\bottomrule\end{tabular}\end{minipage}\end{center}
\end{minipage}

\paragraph{Full-ring scores by rollout seed.}
\begin{center}\begin{minipage}{\linewidth}\centering\small\begin{tabular}{lrrr}\toprule Method & $s_{42}$ & $s_{43}$ & $s_{44}$ \\\midrule
Visuomotor Baseline & 28 & 27 & 25 \\
OwnTrain & 68 & 70 & 69 \\
CrossNut-Other & 75 & 73 & 75 \\
\bottomrule\end{tabular}\end{minipage}\end{center}

\par\noindent\begin{minipage}{\linewidth}
\subsection{ThreePiece / Step15-R120: Camera-Wise Results}
Camera means and sample std use the same three rollout seeds. Train/OOD is defined by the target task's action-view protocol; the donor camera label does not change this partition.
\begin{center}\begin{minipage}{\linewidth}\centering\small\setlength{\tabcolsep}{6pt}
\begin{tabular}{rlrrr}\toprule Azimuth & Action support & Visuomotor Baseline & OwnTrain & CrossNut-Other \\\midrule
$-150^\circ$ & OOD & $37\pm8$ & $9\pm3$ & $9\pm3$ \\
$-135^\circ$ & OOD & $45\pm7$ & $24\pm7$ & $35\pm5$ \\
$-120^\circ$ & Train & $59\pm2$ & $93\pm3$ & $96\pm2$ \\
$-105^\circ$ & Train & $67\pm5$ & $93\pm2$ & $92\pm2$ \\
$-90^\circ$ & Train & $69\pm3$ & $90\pm2$ & $93\pm1$ \\
$-75^\circ$ & Train & $63\pm5$ & $93\pm1$ & $94\pm2$ \\
$-60^\circ$ & Train & $66\pm2$ & $91\pm1$ & $92\pm2$ \\
$-45^\circ$ & Train & $69\pm3$ & $90\pm4$ & $91\pm3$ \\
$-30^\circ$ & Train & $73\pm3$ & $91\pm2$ & $93\pm1$ \\
$-15^\circ$ & Train & $75\pm3$ & $93\pm1$ & $91\pm1$ \\
$+0^\circ$ & Train & $65\pm7$ & $91\pm3$ & $91\pm2$ \\
$+15^\circ$ & Train & $71\pm5$ & $90\pm2$ & $94\pm0$ \\
$+30^\circ$ & Train & $71\pm8$ & $90\pm2$ & $91\pm1$ \\
$+45^\circ$ & Train & $67\pm3$ & $92\pm4$ & $92\pm4$ \\
$+60^\circ$ & Train & $73\pm3$ & $95\pm1$ & $94\pm0$ \\
$+75^\circ$ & Train & $72\pm5$ & $91\pm2$ & $94\pm0$ \\
$+90^\circ$ & Train & $64\pm2$ & $93\pm1$ & $93\pm4$ \\
$+105^\circ$ & Train & $65\pm10$ & $93\pm1$ & $91\pm2$ \\
$+120^\circ$ & Train & $67\pm6$ & $93\pm2$ & $94\pm2$ \\
$+135^\circ$ & OOD & $45\pm7$ & $25\pm6$ & $47\pm5$ \\
$+150^\circ$ & OOD & $28\pm6$ & $5\pm1$ & $4\pm2$ \\
\bottomrule\end{tabular}\end{minipage}\end{center}
\end{minipage}

\paragraph{Full-ring scores by rollout seed.}
\begin{center}\begin{minipage}{\linewidth}\centering\small\begin{tabular}{lrrr}\toprule Method & $s_{42}$ & $s_{43}$ & $s_{44}$ \\\midrule
Visuomotor Baseline & 62 & 63 & 62 \\
OwnTrain & 76 & 78 & 78 \\
CrossNut-Other & 79 & 79 & 80 \\
\bottomrule\end{tabular}\end{minipage}\end{center}

%% file: references.bib
@article{xu2026ucagp,
  title={One Policy, Many Embodiments: Unified Camera-Centric Action Geometry Pre-training for Heterogeneous Embodied Manipulation},
  author={Xu, Shaoqing and Li, Fang and Zhan, Guozhi and Duan, Zhixiang and Wang, Yuhan and Luo, Yuechen and Jiang, Shengyin and Li, Hanbing and Du, Zhiying and Wang, Longlong and Jiang, Longmei and Liang, Weixiang and Gong, Ying and Pan, Yong and Zhao, Ziping and Chen, Zhiyuan and You, Yangwei and Ma, Kun and Liu, Qinyuan and Ye, Hangjun and Yang, Zhi-xin},
  journal={arXiv preprint arXiv:2608.26058},
  year={2026}
}

@inproceedings{intelligence2025pi05visionlanguageactionmodelopenworld,
  title={$\pi_{0.5}$: A Vision-Language-Action Model with Open-World Generalization},
  author={{Physical Intelligence}},
  booktitle={Conference on Robot Learning},
  year={2025}
}

@article{fang2026molmoact2,
  title={{MolmoAct2}: Action Reasoning Models for Real-world Deployment},
  author={Fang, Haoquan and Duan, Jiafei and Clay, Donovan and Wang, Sam and Liu, Shuo and Huang, Weikai and Fan, Xiang and Tsai, Wei-Chuan and Chen, Shirui and Wang, Yi Ru and Xing, Shanli and Cho, Jaemin and Park, Jae Sung and Eftekhar, Ainaz and Sushko, Peter and Farley, Karen and Wadhwa, Angad and Harrison, Cole and Han, Winson and Lee, Ying-Chun and VanderBilt, Eli and Hendrix, Rose and Ellawela, Suveen and Ngoo, Lucas and Chai, Joyce and Ren, Zhongzheng and Farhadi, Ali and Fox, Dieter and Krishna, Ranjay},
  journal={arXiv preprint arXiv:2605.02881},
  year={2026}
}

@inproceedings{brohan2022rt1,
  title={{RT-1}: Robotics Transformer for Real-World Control at Scale},
  author={Brohan, Anthony and Brown, Noah and Carbajal, Justice and Chebotar, Yevgen and Dabis, Joseph and Finn, Chelsea and Gopalakrishnan, Keerthana and Hausman, Karol and Herzog, Alex and Hsu, Jasmine and Ibarz, Julian and Ichter, Brian and Irpan, Alex and Jackson, Tomas and Jesmonth, Sally and Joshi, Nikhil J and Julian, Ryan and Kalashnikov, Dmitry and Kuang, Yuheng and Leal, Isabel and Lee, Kuang-Huei and Levine, Sergey and Lu, Yao and Malla, Utsav and Manjunath, Deeksha and Mordatch, Igor and Nachum, Ofir and Parada, Carolina and Peralta, Jodilyn and Perez, Emily and Pertsch, Karl and Quiambao, Jornell and Rao, Kanishka and Ryoo, Michael and Salazar, Grecia and Sanketi, Pannag and Sayed, Kevin and Singh, Jaspiar and Sontakke, Sumedh and Stone, Austin and Tan, Clayton and Tran, Huong and Vanhoucke, Vincent and Vega, Steve and Vuong, Quan and Xia, Fei and Xiao, Ted and Xu, Peng and Xu, Sichun and Yu, Tianhe and Zitkovich, Brianna},
  booktitle={Proceedings of Robotics: Science and Systems},
  year={2023}
}

@article{abc2026,
  title={Scalable Behavior Cloning with Open Data, Training, and Evaluation},
  author={Allshire, Arthur and Singh, Himanshu Gaurav and Singh, Ritvik and Rashid, Adam and Choi, Hongsuk and McAllister, David and Yu, Justin and Chen, Yiyuan and Huang, Huang and Abbeel, Pieter and Chen, Xi and Duan, Rocky and Isola, Phillip and Malik, Jitendra and Shentu, Fred and Shi, Guanya and Wu, Philipp and Kanazawa, Angjoo},
  journal={arXiv preprint arXiv:2606.27375},
  year={2026}
}

@inproceedings{brohan2023rt2,
  title={{RT-2}: Vision-Language-Action Models Transfer Web Knowledge to Robotic Control},
  author={Brohan, Anthony and Brown, Noah and Carbajal, Justice and Chebotar, Yevgen and Chen, Xi and Choromanski, Krzysztof and Ding, Tianli and Driess, Danny and Dubey, Avinava and Finn, Chelsea and Florence, Pete and Fu, Chuyuan and Arenas, Montse Gonzalez and Gopalakrishnan, Keerthana and Han, Kehang and Hausman, Karol and Herzog, Alexander and Hsu, Jasmine and Ichter, Brian and Irpan, Alex and Joshi, Nikhil and Julian, Ryan and Kalashnikov, Dmitry and Kuang, Yuheng and Leal, Isabel and Lee, Lisa and Lee, Tsang-Wei Edward and Levine, Sergey and Lu, Yao and Michalewski, Henryk and Mordatch, Igor and Pertsch, Karl and Rao, Kanishka and Reymann, Krista and Ryoo, Michael and Salazar, Grecia and Sanketi, Pannag and Sermanet, Pierre and Singh, Jaspiar and Singh, Anikait and Soricut, Radu and Tran, Huong and Vanhoucke, Vincent and Vuong, Quan and Wahid, Ayzaan and Welker, Stefan and Wohlhart, Paul and Wu, Jialin and Xia, Fei and Xiao, Ted and Xu, Peng and Xu, Sichun and Yu, Tianhe and Zitkovich, Brianna},
  booktitle={Conference on Robot Learning},
  year={2023}
}

@inproceedings{oneill2023openx,
  title={{Open X-Embodiment}: Robotic Learning Datasets and {RT-X} Models},
  author={{Open X-Embodiment Collaboration}},
  booktitle={IEEE International Conference on Robotics and Automation (ICRA)},
  year={2024}
}

@inproceedings{kim2024openvla,
  title={{OpenVLA}: An Open-Source Vision-Language-Action Model},
  author={Kim, Moo Jin and Pertsch, Karl and Karamcheti, Siddharth and Xiao, Ted and Balakrishna, Ashwin and Nair, Suraj and Rafailov, Rafael and Foster, Ethan and Lam, Grace and Sanketi, Pannag and Vuong, Quan and Kollar, Thomas and Burchfiel, Benjamin and Tedrake, Russ and Sadigh, Dorsa and Levine, Sergey and Liang, Percy and Finn, Chelsea},
  booktitle={Conference on Robot Learning},
  year={2024}
}

@inproceedings{shridhar2022peract,
  title={Perceiver-Actor: A Multi-Task Transformer for Robotic Manipulation},
  author={Shridhar, Mohit and Manuelli, Lucas and Fox, Dieter},
  booktitle={Conference on Robot Learning},
  year={2022}
}

@inproceedings{goyal2023rvt,
  title={{RVT}: Robotic View Transformer for {3D} Object Manipulation},
  author={Goyal, Ankit and Xu, Jie and Guo, Yijie and Blukis, Valts and Chao, Yu-Wei and Fox, Dieter},
  booktitle={Conference on Robot Learning},
  year={2023}
}

@inproceedings{ke2024diffuseractor,
  title={{3D} Diffuser Actor: Policy Diffusion with {3D} Scene Representations},
  author={Ke, Tsung-Wei and Gkanatsios, Nikolaos and Fragkiadaki, Katerina},
  booktitle={Conference on Robot Learning},
  year={2024}
}

@inproceedings{ze2024dp3,
  title={{3D} Diffusion Policy: Generalizable Visuomotor Policy Learning via Simple {3D} Representations},
  author={Ze, Yanjie and Zhang, Gu and Zhang, Kangning and Hu, Chenyuan and Wang, Muhan and Xu, Huazhe},
  booktitle={Proceedings of Robotics: Science and Systems},
  year={2024}
}

@inproceedings{chi2023diffusion,
  title={Diffusion Policy: Visuomotor Policy Learning via Action Diffusion},
  author={Chi, Cheng and Feng, Siyuan and Du, Yilun and Xu, Zhenjia and Cousineau, Eric and Burchfiel, Benjamin CM and Song, Shuran},
  booktitle={Proceedings of Robotics: Science and Systems},
  year={2023}
}

@article{oquab2023dinov2,
  title={{DINOv2}: Learning Robust Visual Features without Supervision},
  author={Oquab, Maxime and Darcet, Timoth{\'{e}}e and Moutakanni, Th{\'{e}}o and Vo, Huy V. and Szafraniec, Marc and Khalidov, Vasil and Fernandez, Pierre and Haziza, Daniel and Massa, Francisco and El-Nouby, Alaaeldin and Assran, Mahmoud and Ballas, Nicolas and Galuba, Wojciech and Howes, Russell and Huang, Po-Yao and Li, Shang-Wen and Misra, Ishan and Rabbat, Michael and Sharma, Vasu and Synnaeve, Gabriel and Xu, Hu and Jegou, Herv{\'{e}} and Mairal, Julien and Labatut, Patrick and Joulin, Armand and Bojanowski, Piotr},
  journal={Transactions on Machine Learning Research},
  year={2024}
}

@inproceedings{wen2024foundationpose,
  title={{FoundationPose}: Unified {6D} Pose Estimation and Tracking of Novel Objects},
  author={Wen, Bowen and Yang, Wei and Kautz, Jan and Birchfield, Stan},
  booktitle={Proceedings of the IEEE/CVF Conference on Computer Vision and Pattern Recognition},
  pages={17868--17879},
  year={2024}
}

@inproceedings{wen2025foundationstereo,
  title={{FoundationStereo}: Zero-Shot Stereo Matching},
  author={Wen, Bowen and Trepte, Matthew and Aribido, Joseph and Kautz, Jan and Gallo, Orazio and Birchfield, Stan},
  booktitle={Proceedings of the IEEE/CVF Conference on Computer Vision and Pattern Recognition},
  pages={5249--5260},
  year={2025}
}

@inproceedings{liu2025manipulation,
  title={Manipulation as in Simulation: Enabling Accurate Geometry Perception in Robots},
  author={Liu, Minghuan and Zhu, Zhengbang and Han, Xiaoshen and Hu, Peng and Lin, Haotong and Li, Xinyao and Chen, Jingxiao and Xu, Jiafeng and Yang, Yichu and Lin, Yunfeng and Li, Xinghang and Yu, Yong and Zhang, Weinan and Kong, Tao and Kang, Bingyi},
  booktitle={International Conference on Learning Representations},
  year={2026}
}

@inproceedings{mandlekar2021robomimic,
  title={What Matters in Learning from Offline Human Demonstrations for Robot Manipulation},
  author={Mandlekar, Ajay and Xu, Danfei and Wong, Josiah and Nasiriany, Soroush and Wang, Chen and Kulkarni, Rohun and Li, Fei-Fei and Savarese, Silvio and Zhu, Yuke and Mart{\'{i}}n-Mart{\'{i}}n, Roberto},
  booktitle={Conference on Robot Learning},
  year={2021}
}

@inproceedings{khazatsky2024droid,
  title={{DROID}: A Large-Scale In-The-Wild Robot Manipulation Dataset},
  author={Khazatsky, Alexander and Pertsch, Karl and Nair, Suraj and Balakrishna, Ashwin and Dasari, Sudeep and Karamcheti, Siddharth and Nasiriany, Soroush and Srirama, Mohan Kumar and Chen, Lawrence Yunliang and Ellis, Kirsty and Fagan, Peter David and Hejna, Joey and Itkina, Masha and Lepert, Marion and Ma, Yecheng Jason and Miller, Patrick Tree and Wu, Jimmy and Belkhale, Suneel and Dass, Shivin and Ha, Huy and Jain, Arhan and Lee, Abraham and Lee, Youngwoon and Memmel, Marius and Park, Sungjae and Radosavovic, Ilija and Wang, Kaiyuan and Zhan, Albert and Black, Kevin and Chi, Cheng and Hatch, Kyle Beltran and Lin, Shan and Lu, Jingpei and Mercat, Jean and Rehman, Abdul and Sanketi, Pannag R and Sharma, Archit and Simpson, Cody and Vuong, Quan and Walke, Homer Rich and Wulfe, Blake and Xiao, Ted and Yang, Jonathan Heewon and Yavary, Arefeh and Zhao, Tony Z. and Agia, Christopher and Baijal, Rohan and Castro, Mateo Guaman and Chen, Daphne and Chen, Qiuyu and Chung, Trinity and Drake, Jaimyn and Foster, Ethan Paul and Gao, Jensen and Guizilini, Vitor and Herrera, David Antonio and Heo, Minho and Hsu, Kyle and Hu, Jiaheng and Irshad, Muhammad Zubair and Jackson, Donovon and Le, Charlotte and Li, Yunshuang and Lin, Kevin and Lin, Roy and Ma, Zehan and Maddukuri, Abhiram and Mirchandani, Suvir and Morton, Daniel and Nguyen, Tony and O'Neill, Abigail and Scalise, Rosario and Seale, Derick and Son, Victor and Tian, Stephen and Tran, Emi and Wang, Andrew E. and Wu, Yilin and Xie, Annie and Yang, Jingyun and Yin, Patrick and Zhang, Yunchu and Bastani, Osbert and Berseth, Glen and Bohg, Jeannette and Goldberg, Ken and Gupta, Abhinav and Gupta, Abhishek and Jayaraman, Dinesh and Lim, Joseph J and Malik, Jitendra and Mart{\'{i}}n-Mart{\'{i}}n, Roberto and Ramamoorthy, Subramanian and Sadigh, Dorsa and Song, Shuran and Wu, Jiajun and Yip, Michael C. and Zhu, Yuke and Kollar, Thomas and Levine, Sergey and Finn, Chelsea},
  booktitle={Proceedings of Robotics: Science and Systems},
  year={2024}
}

@inproceedings{chi2024universal,
  title={Universal Manipulation Interface: In-The-Wild Robot Teaching Without In-The-Wild Robots},
  author={Chi, Cheng and Xu, Zhenjia and Pan, Chuer and Cousineau, Eric and Burchfiel, Benjamin and Feng, Siyuan and Tedrake, Russ and Song, Shuran},
  booktitle={Proceedings of Robotics: Science and Systems},
  year={2024}
}

@inproceedings{zhou2019rotation6d,
  title={On the Continuity of Rotation Representations in Neural Networks},
  author={Zhou, Yi and Barnes, Connelly and Lu, Jingwan and Yang, Jimei and Li, Hao},
  booktitle={Proceedings of the IEEE/CVF Conference on Computer Vision and Pattern Recognition},
  pages={5745--5753},
  year={2019}
}

@inproceedings{octo2024,
  title={Octo: An Open-Source Generalist Robot Policy},
  author={{Octo Model Team}},
  booktitle={Proceedings of Robotics: Science and Systems},
  year={2024}
}

@inproceedings{vosylius2024render,
  title={Render and Diffuse: Aligning Image and Action Spaces for Diffusion-based Behaviour Cloning},
  author={Vosylius, Vitalis and Seo, Younggyo and Uru{\c{c}}, Jafar and James, Stephen},
  booktitle={Proceedings of Robotics: Science and Systems},
  year={2024}
}

@inproceedings{yang2025ppi,
  title={Gripper Keypose and Object Pointflow as Interfaces for Bimanual Robotic Manipulation},
  author={Yang, Yuyin and Cai, Zetao and Tian, Yang and Zeng, Jia and Pang, Jiangmiao},
  booktitle={Proceedings of Robotics: Science and Systems},
  year={2025}
}

@inproceedings{chen2026oasis,
  title={{OASIS}: Observation-Action Space Alignment via {SE(3)} Trajectory Prediction for Robotic Manipulation},
  author={Chen, Xinzhe and Ren, Sihua and Huang, Liqi and Sun, Haowen and Li, Mingyang and Chen, Xingyu and Liu, Zeyang and Lan, Xuguang},
  booktitle={Advances in Neural Information Processing Systems},
  year={2026}
}

@article{li2026camvla,
  title={From Fixed to Free Cameras: Calibration-Free View-Robust Vision-Language-Action Model},
  author={Li, Wenhao and Jiang, Xueying and Qian, Quanhao and Zhao, Deli and Lu, Shijian and Zhang, Gongjie and Xu, Ran},
  journal={arXiv preprint arXiv:2607.05396},
  year={2026}
}

@inproceedings{rvt2,
  title={{RVT-2}: Learning Precise Manipulation from Few Demonstrations},
  author={Goyal, Ankit and Blukis, Valts and Xu, Jie and Guo, Yijie and Chao, Yu-Wei and Fox, Dieter},
  booktitle={Proceedings of Robotics: Science and Systems},
  year={2024}
}

@inproceedings{huang2024rekep,
  title={{ReKep}: Spatio-Temporal Reasoning of Relational Keypoint Constraints for Robotic Manipulation},
  author={Huang, Wenlong and Wang, Chen and Li, Yunzhu and Zhang, Ruohan and Li, Fei-Fei},
  booktitle={Conference on Robot Learning},
  year={2024}
}

@inproceedings{nair2022r3m,
  title={{R3M}: A Universal Visual Representation for Robot Manipulation},
  author={Nair, Suraj and Rajeswaran, Aravind and Kumar, Vikash and Finn, Chelsea and Gupta, Abhinav},
  booktitle={Conference on Robot Learning},
  year={2022}
}

@inproceedings{zeng2024mpi,
  title={Learning Manipulation by Predicting Interaction},
  author={Zeng, Jia and Bu, Qingwen and Wang, Bangjun and Xia, Wenke and Chen, Li and Dong, Hao and Song, Haoming and Wang, Dong and Hu, Di and Luo, Ping and Cui, Heming and Zhao, Bin and Li, Xuelong and Qiao, Yu and Li, Hongyang},
  booktitle={Proceedings of Robotics: Science and Systems},
  year={2024}
}

@inproceedings{zhou2021mir,
  title={Manipulator-Independent Representations for Visual Imitation},
  author={Zhou, Yuxiang and Aytar, Yusuf and Bousmalis, Konstantinos},
  booktitle={Proceedings of Robotics: Science and Systems},
  year={2021}
}

@IEEEtranBSTCTL{IEEErefcontrol,
  CTLuse_forced_etal = {yes},
  CTLmax_names_forced_etal = {6},
  CTLnames_show_etal = {1},
  CTLdash_repeated_names = {no}
}

@inproceedings{mandlekar2023mimicgen,
  title={{MimicGen}: A Data Generation System for Scalable Robot Learning using Human Demonstrations},
  author={Mandlekar, Ajay and Nasiriany, Soroush and Wen, Bowen and Akinola, Iretiayo and Narang, Yashraj and Fan, Linxi and Zhu, Yuke and Fox, Dieter},
  booktitle={Conference on Robot Learning},
  year={2023}
}

@inproceedings{lin2025cpgen,
  title={Constraint-Preserving Data Generation for Visuomotor Policy Learning},
  author={Lin, Kevin and Ragunath, Varun and McAlinden, Andrew and Prasad, Aaditya and Wu, Jimmy and Zhu, Yuke and Bohg, Jeannette},
  booktitle={Conference on Robot Learning},
  year={2025}
}

@inproceedings{li2024simpler,
  title={Evaluating Real-World Robot Manipulation Policies in Simulation},
  author={Li, Xuanlin and Hsu, Kyle and Gu, Jiayuan and Pertsch, Karl and Mees, Oier and Walke, Homer Rich and Fu, Chuyuan and Lunawat, Ishikaa and Sieh, Isabel and Kirmani, Sean and Levine, Sergey and Wu, Jiajun and Finn, Chelsea and Su, Hao and Vuong, Quan and Xiao, Ted},
  booktitle={Conference on Robot Learning},
  year={2024}
}

@misc{nvidiaSimReadyAssets,
  author={{NVIDIA}},
  title={{NVIDIA SimReady Assets}},
  howpublished={Hugging Face Datasets},
  url={https://huggingface.co/datasets/nvidia/simready-assets},
  note={Accessed Nov. 18, 2026}
}

@inproceedings{chen2024mirage,
  title={{Mirage}: Cross-Embodiment Zero-Shot Policy Transfer with Cross-Painting},
  author={Chen, Lawrence Yunliang and Dharmarajan, Karthik and Hari, Kush and Xu, Chenfeng and Vuong, Quan and Goldberg, Ken},
  booktitle={Proceedings of Robotics: Science and Systems},
  year={2024}
}

@inproceedings{chen2024roviaug,
  title={{RoVi-Aug}: Robot and Viewpoint Augmentation for Cross-Embodiment Robot Learning},
  author={Chen, Lawrence Yunliang and Xu, Chenfeng and Dharmarajan, Karthik and Irshad, Muhammad Zubair and Cheng, Richard and Keutzer, Kurt and Tomizuka, Masayoshi and Vuong, Quan and Goldberg, Ken},
  booktitle={Conference on Robot Learning},
  year={2024}
}

@inproceedings{lepert2024shadow,
  title={{Shadow}: Leveraging Segmentation Masks for Cross-Embodiment Policy Transfer},
  author={Lepert, Marion and Doshi, Ria and Bohg, Jeannette},
  booktitle={Conference on Robot Learning},
  year={2024}
}

@inproceedings{wang2024hpt,
  title={Scaling Proprioceptive-Visual Learning with Heterogeneous Pre-trained Transformers},
  author={Wang, Lirui and Chen, Xinlei and Zhao, Jialiang and He, Kaiming},
  booktitle={Advances in Neural Information Processing Systems},
  year={2024}
}

@inproceedings{doshi2024crossformer,
  title={Scaling Cross-Embodied Learning: One Policy for Manipulation, Navigation, Locomotion and Aviation},
  author={Doshi, Ria and Walke, Homer Rich and Mees, Oier and Dasari, Sudeep and Levine, Sergey},
  booktitle={Conference on Robot Learning},
  year={2024}
}

@inproceedings{zhao2023act,
  title={Learning Fine-Grained Bimanual Manipulation with Low-Cost Hardware},
  author={Zhao, Tony Z. and Kumar, Vikash and Levine, Sergey and Finn, Chelsea},
  booktitle={Proceedings of Robotics: Science and Systems},
  year={2023}
}

@inproceedings{lipman2023flow,
  title={Flow Matching for Generative Modeling},
  author={Lipman, Yaron and Chen, Ricky T. Q. and Ben-Hamu, Heli and Nickel, Maximilian and Le, Matthew},
  booktitle={International Conference on Learning Representations},
  year={2023}
}

@inproceedings{peebles2023dit,
  title={Scalable Diffusion Models with Transformers},
  author={Peebles, William and Xie, Saining},
  booktitle={Proceedings of the IEEE/CVF International Conference on Computer Vision},
  pages={4195--4205},
  year={2023}
}

@article{su2024roformer,
  title={{RoFormer}: Enhanced Transformer with Rotary Position Embedding},
  author={Su, Jianlin and Ahmed, Murtadha and Lu, Yu and Pan, Shengfeng and Bo, Wen and Liu, Yunfeng},
  journal={Neurocomputing},
  volume={568},
  pages={127063},
  year={2024}
}

@article{black2024pi0,
  title={$\pi_0$: A Vision-Language-Action Flow Model for General Robot Control},
  author={Black, Kevin and Brown, Noah and Driess, Danny and Esmail, Adnan and Equi, Michael and Finn, Chelsea and Fusai, Niccolo and Groom, Lachy and Hausman, Karol and Ichter, Brian and others},
  journal={arXiv preprint arXiv:2410.24164},
  year={2024}
}

@inproceedings{liu2025rdt1b,
  title={{RDT-1B}: A Diffusion Foundation Model for Bimanual Manipulation},
  author={Liu, Songming and Wu, Lingxuan and Li, Bangguo and Tan, Hengkai and Chen, Huayu and Wang, Zhengyi and Xu, Ke and Su, Hang and Zhu, Jun},
  booktitle={International Conference on Learning Representations},
  year={2025}
}

@article{bjorck2025gr00tn1,
  title={{GR00T N1}: An Open Foundation Model for Generalist Humanoid Robots},
  author={{NVIDIA} and Bjorck, Johan and Casta{\~n}eda, Fernando and Cherniadev, Nikita and Da, Xingye and Ding, Runyu and Fan, Linxi and Fang, Yu and Fox, Dieter and Hu, Fengyuan and others},
  journal={arXiv preprint arXiv:2503.14734},
  year={2025}
}

@article{qu2025spatialvla,
  title={{SpatialVLA}: Exploring Spatial Representations for Visual-Language-Action Model},
  author={Qu, Delin and Song, Haoming and Chen, Qizhi and Yao, Yuanqi and Ye, Xinyi and Ding, Yan and Wang, Zhigang and Gu, JiaYuan and Zhao, Bin and Wang, Dong and others},
  journal={arXiv preprint arXiv:2501.15830},
  year={2025}
}

@inproceedings{li2025bridgevla,
  title={{BridgeVLA}: Input-Output Alignment for Efficient {3D} Manipulation Learning with Vision-Language Models},
  author={Li, Peiyan and Chen, Yixiang and Wu, Hongtao and Ma, Xiao and Wu, Xiangnan and Huang, Yan and Wang, Liang and Kong, Tao and Tan, Tieniu},
  booktitle={Advances in Neural Information Processing Systems},
  year={2025}
}

@article{li2025pointvla,
  title={{PointVLA}: Injecting the {3D} World into Vision-Language-Action Models},
  author={Li, Chengmeng and Wen, Junjie and Peng, Yan and Peng, Yaxin and Feng, Feifei and Zhu, Yichen},
  journal={arXiv preprint arXiv:2503.07511},
  year={2025}
}

@inproceedings{gervet2023act3d,
  title={{Act3D}: {3D} Feature Field Transformers for Multi-Task Robotic Manipulation},
  author={Gervet, Theophile and Xian, Zhou and Gkanatsios, Nikolaos and Fragkiadaki, Katerina},
  booktitle={Conference on Robot Learning},
  year={2023}
}

@inproceedings{wang2024equivariant,
  title={Equivariant Diffusion Policy},
  author={Wang, Dian and Hart, Stephen and Surovik, David and Kelestemur, Tarik and Huang, Haojie and Zhao, Haibo and Yeatman, Mark and Wang, Jiuguang and Walters, Robin and Platt, Robert},
  booktitle={Conference on Robot Learning},
  year={2024}
}

@inproceedings{wen2024atm,
  title={Any-point Trajectory Modeling for Policy Learning},
  author={Wen, Chuan and Lin, Xingyu and So, John Ian Reyes and Chen, Kai and Dou, Qi and Gao, Yang and Abbeel, Pieter},
  booktitle={Proceedings of Robotics: Science and Systems},
  year={2024}
}

@inproceedings{xu2024im2flow2act,
  title={Flow as the Cross-domain Manipulation Interface},
  author={Xu, Mengda and Xu, Zhenjia and Xu, Yinghao and Chi, Cheng and Wetzstein, Gordon and Veloso, Manuela and Song, Shuran},
  booktitle={Conference on Robot Learning},
  year={2024}
}

@inproceedings{bharadhwaj2024track2act,
  title={{Track2Act}: Predicting Point Tracks from Internet Videos Enables Diverse Zero-Shot Robot Manipulation},
  author={Bharadhwaj, Homanga and Mottaghi, Roozbeh and Gupta, Abhinav and Tulsiani, Shubham},
  booktitle={European Conference on Computer Vision (ECCV)},
  year={2024}
}

@inproceedings{wang2023mimicplay,
  title={{MimicPlay}: Long-Horizon Imitation Learning by Watching Human Play},
  author={Wang, Chen and Fan, Linxi and Sun, Jiankai and Zhang, Ruohan and Fei-Fei, Li and Xu, Danfei and Zhu, Yuke and Anandkumar, Anima},
  booktitle={Conference on Robot Learning},
  year={2023}
}

@inproceedings{kareer2025egomimic,
  title={{EgoMimic}: Scaling Imitation Learning via Egocentric Video},
  author={Kareer, Simar and Patel, Dhruv and Punamiya, Ryan and Mathur, Pranay and Cheng, Shuo and Wang, Chen and Hoffman, Judy and Xu, Danfei},
  booktitle={IEEE International Conference on Robotics and Automation (ICRA)},
  pages={13226--13233},
  year={2025}
}

@inproceedings{torne2024rialto,
  title={Reconciling Reality through Simulation: A Real-to-Sim-to-Real Approach for Robust Manipulation},
  author={Torn{\'e}, Marcel and Simeonov, Anthony and Li, Zechu and Chan, April and Chen, Tao and Gupta, Abhishek and Agrawal, Pulkit},
  booktitle={Proceedings of Robotics: Science and Systems},
  year={2024}
}

@inproceedings{lu2024manigaussian,
  title={{ManiGaussian}: Dynamic Gaussian Splatting for Multi-task Robotic Manipulation},
  author={Lu, Guanxing and Zhang, Shiyi and Wang, Ziwei and Liu, Changliu and Lu, Jiwen and Tang, Yansong},
  booktitle={European Conference on Computer Vision (ECCV)},
  year={2024}
}

@article{zhu2020robosuite,
  title={{robosuite}: A Modular Simulation Framework and Benchmark for Robot Learning},
  author={Zhu, Yuke and Wong, Josiah and Mandlekar, Ajay and Mart{\'{i}}n-Mart{\'{i}}n, Roberto and Joshi, Abhishek and Lin, Kevin and Maddukuri, Abhiram and Nasiriany, Soroush and Zhu, Yifeng},
  journal={arXiv preprint arXiv:2009.12293},
  year={2020}
}

@inproceedings{todorov2012mujoco,
  title={{MuJoCo}: A Physics Engine for Model-Based Control},
  author={Todorov, Emanuel and Erez, Tom and Tassa, Yuval},
  booktitle={IEEE/RSJ International Conference on Intelligent Robots and Systems (IROS)},
  pages={5026--5033},
  year={2012}
}

@inproceedings{zhang2026ocvla,
  title={Grounding Actions in Camera Space: Observation-Centric Vision-Language-Action Policy},
  author={Zhang, Tianyi and Duan, Haonan and Hao, Haoran and Qiao, Yu and Dai, Jifeng and Hou, Zhi},
  booktitle={Proceedings of the AAAI Conference on Artificial Intelligence},
  year={2026}
}

@article{zhang2026ocvlapp,
  title={{OC-VLA++}: Monocular Geometry-Guided Cross-View Consistency for Viewpoint-Robust Robotic Manipulation},
  author={Zhang, Tianyi and Gong, Ziyang and Yang, Zhenjie and Qian, Zhe and Duan, Haonan},
  journal={arXiv preprint arXiv:2608.01066},
  year={2026}
}

@article{xie2025unify,
  title={Unify Robot Actions in Camera Frame},
  author={Xie, Sicheng and Meng, Lingchen and Diao, Zijie and Cao, Haidong and Du, Zhiying and Tu, Shuyuan and Leng, Jiaqi and Wang, Qiuyue and Li, Mingsheng and Bai, Shuai and Wu, Zuxuan and Jiang, Yu-Gang},
  journal={arXiv preprint arXiv:2511.17001},
  year={2025}
}

@article{liu2026ovoa,
  title={One View, One Action: Spatially Generalizable {VLA}s through Observation-Aligned Experts and Cross Graph Consistency},
  author={Liu, Jinxi and Zhai, Ruifeng and Liu, Hao and Wang, Guangrun},
  journal={arXiv preprint arXiv:2611.26161},
  year={2026}
}

@inproceedings{jiang2026camera,
  title={Do You Know Where Your Camera Is? View-Invariant Policy Learning with Camera Conditioning},
  author={Jiang, Tianchong and Ji, Jingtian and Tan, Xiangshan and Fang, Jiading and Bhattad, Anand and Guizilini, Vitor and Walter, Matthew R.},
  booktitle={IEEE International Conference on Robotics and Automation (ICRA)},
  year={2026}
}

@article{chen2025robotwin2,
  title={{RoboTwin} 2.0: A Scalable Data Generator and Benchmark with Strong Domain Randomization for Robust Bimanual Robotic Manipulation},
  author={Chen, Tianxing and Chen, Zanxin and Chen, Baijun and Cai, Zijian and Liu, Yibin and Li, Zixuan and Liang, Qiwei and Lin, Xianliang and Ge, Yiheng and Gu, Zhenyu and Deng, Weiliang and Guo, Yubin and Nian, Tian and Xie, Xuanbing and Chen, Qiangyu and Su, Kailun and Xu, Tianling and Liu, Guodong and Hu, Mengkang and Gao, Huan-ang and Wang, Kaixuan and Liang, Zhixuan and Qin, Yusen and Yang, Xiaokang and Luo, Ping and Mu, Yao},
  journal={arXiv preprint arXiv:2506.18088},
  year={2025}
}
